\pdfoutput=1
\documentclass[10pt,twocolumn,letterpaper]{article}

\usepackage[pagenumbers]{cvpr}

\usepackage{amsmath,amsfonts,amssymb,bm}
\usepackage{booktabs}
\usepackage{multirow}
\usepackage{adjustbox}
\usepackage[dvipsnames]{xcolor}
\usepackage{colortbl}
\usepackage{graphicx}
\usepackage{float}
\usepackage{capt-of}
\usepackage{placeins}
\usepackage{url}
\usepackage{amsmath,amsfonts,bm}

\def\eqref#1{equation~\ref{#1}}

\def\1{\mathbf{1}}

\def\vone{{\mathbf{1}}}

\def\vtheta{{\boldsymbol{\theta}}}
\def\va{{\mathbf{a}}}

\def\vh{{\mathbf{h}}}

\def\vp{{\mathbf{p}}}

\def\vr{{\mathbf{r}}}
\def\vs{{\mathbf{s}}}

\def\vv{{\mathbf{v}}}
\def\vw{{\mathbf{w}}}
\def\vx{{\mathbf{x}}}

\def\vz{{\mathbf{z}}}

\def\mA{{\mathbf{A}}}

\def\mC{{\mathbf{C}}}
\def\mD{{\mathbf{D}}}

\def\mF{{\mathbf{F}}}
\def\mG{{\mathbf{G}}}

\def\mI{{\mathbf{I}}}

\def\mM{{\mathbf{M}}}

\def\mP{{\mathbf{P}}}

\def\mR{{\mathbf{R}}}
\def\mS{{\mathbf{S}}}

\def\mU{{\mathbf{U}}}
\def\mV{{\mathbf{V}}}
\def\mW{{\mathbf{W}}}
\def\mX{{\mathbf{X}}}

\def\mZ{{\mathbf{Z}}}

\DeclareMathAlphabet{\mathsfit}{\encodingdefault}{\sfdefault}{m}{sl}
\SetMathAlphabet{\mathsfit}{bold}{\encodingdefault}{\sfdefault}{bx}{n}
\newcommand{\tens}[1]{\mathbf{#1}}

\def\sR{{\mathbb{R}}}

\newcommand{\mtau}{{\boldsymbol{\tau}}}
\newcommand{\vsigma}{{\boldsymbol{\sigma}}}

\newcommand{\calP}{{\mathcal{P}}}
\newcommand{\calS}{{\mathcal{S}}}
\newcommand{\calR}{{\mathcal{R}}}
\newcommand{\calL}{{\mathcal{L}}}

\newcommand{\methodname}{HeSIV}
\newcommand{\benchname}{HeSIV-Bench}
\newcommand{\minisection}[1]{\vspace{2pt}\noindent\textbf{#1}\ }
\definecolor{Gray}{gray}{0.9}
\newcommand{\supp}{Supp.~}
\newcolumntype{a}{>{\columncolor{Gray}}r}
\newcolumntype{Y}{rrrrrrra}

\definecolor{cvprblue}{rgb}{0.21,0.49,0.74}
\usepackage[pagebackref,breaklinks,colorlinks,allcolors=cvprblue]{hyperref}

\def\confName{CVPR}
\def\confYear{2027}

\title{\methodname{}: Heterogeneous System Identification from Videos}

\author{Zhewen Zheng \qquad Yuner Zhang \qquad Chujun Tang\\
Koichiro Niinuma \qquad Laszlo A. Jeni \qquad Yizhou Zhao}

\begin{document}

\twocolumn[{%
\renewcommand\twocolumn[1][]{#1}%
\maketitle
\begin{center}
\begin{minipage}{\linewidth}
  \centering
  \includegraphics[width=\linewidth]{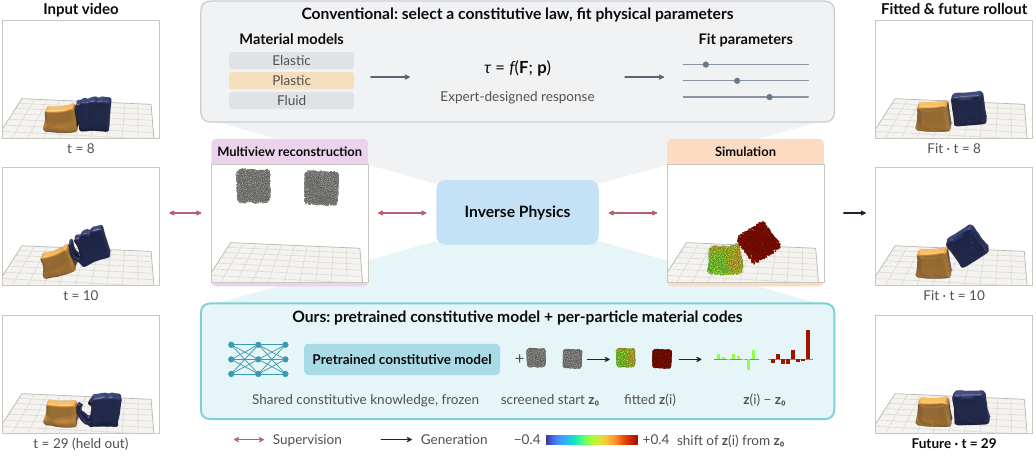}
  \captionof{figure}{\textbf{\methodname{}} fits and predicts the motion of scenes with spatially varying materials from multiview videos. Shown is the on-bank El.--Pl.\ collision of \benchname{}. Colors are shifts of the fitted codes $\vz(i)$ from the screened start $\vz_0$, not material labels. The navy body's shift reaches 3.4, beyond the color scale.}
  \label{fig:teaser}
\end{minipage}
\end{center}

}]

\begin{abstract}
Visual system identification fits a physical model to motion observed in video, but real scenes contain spatially varying materials, while learned constitutive models are fitted with one set of weights or one code per scene or object. \methodname{} instead fits one code per particle under one frozen pretrained constitutive model, through a differentiable Material Point Method, from a start screened among 32 pretrained codes, without assigning a material family to any region. We introduce \benchname{}, a synthetic multiview benchmark of seven scenes with spatially varying materials, each in two variants, for 14 trajectories. One frozen model and one fitting recipe fit all 14, across five material families, to an observed Chamfer distance of $0.073$--$0.280\times10^3\,\mathrm{mm}^2$, below an adapted OmniPhysGS on all 14. Without any family label, the fitted fields are below MOSIV, which is given each object's family, in observed and future error on seven of the fourteen trajectories, and the per-particle fit has a lower future error than both one-code fields, the screened start and a shared fit, on 13 of 14. On PAC-NeRF, without its family annotation, \methodname{} has the lowest mean Chamfer distance.
\end{abstract}

\section{Introduction}
\label{sec:intro}

Visual system identification reconstructs a scene's geometry and motion from multiview video, then seeks a constitutive model whose simulation reproduces it~\citep{li2023pac,zhong2024reconstruction,cai2024gic}. Real scenes are heterogeneous: a sand column whose stiffness and friction vary across regions is not one material, and neither is an elastic block colliding with a plasticine one. Yet learned constitutive models are fitted with one set of weights or one code per scene or object, and spatially varying parameters have been estimated within a specified law. As Fig.~\ref{fig:teaser} shows, \textbf{\methodname{}} instead fits a material code, a vector conditioning one pretrained constitutive model, to every particle, and \benchname{}, our benchmark of scenes with spatially varying materials, evaluates it.

Heterogeneity poses three challenges. First, materials respond in many ways, elastic, plastic, granular and viscous, yet prior methods fit the parameters of a chosen law~\citep{li2023pac,cai2024gic} or start network weights from a model of one family, as MASIV~\citep{zhao2025toward} does, so a response family is chosen before the video is seen. Second, local behavior is observed only through coupled motion, without region labels: UniPhy~\citep{mittal2025uniphy} infers one code per scene, MOSIV~\citep{liu2026mosiv} fits per-object parameters of a given family, and OmniPhysGS~\citep{lin2025omniphysgs} weights predefined experts under video-diffusion guidance. Third, a spatial field has many local unknowns, fitted from one short video through a non-convex objective over the whole rollout, so the fit depends on its start.

\methodname{} answers each challenge with one component. A single constitutive model is pretrained on 4{,}096 sampled materials across analytic, unified and procedural laws and then, as in UniPhy, frozen: its code space spans the response families, so none is selected for a scene, and one model and one fitting recipe fit all 14 \benchname{} trajectories, across five families, to an observed Chamfer distance of $0.073$--$0.280\times10^3\,\mathrm{mm}^2$. Every particle carries its own code, and a differentiable Material Point Method, MPM, simulates all particles jointly, so the coupling is modeled and no region or object label is needed. The per-particle fit has a lower future error than either one-code field, the screened start or our shared-code fit, on 13 of 14, and the fourteenth keeps its start. Only the codes are fitted, inside the pretrained space, from a start screened among 32 of its codes on the observed motion. This start alone, before any fitting, has lower observed and future error than an adapted OmniPhysGS on all 14.

\begin{figure*}[t]
  \centering
  \includegraphics[width=\textwidth]{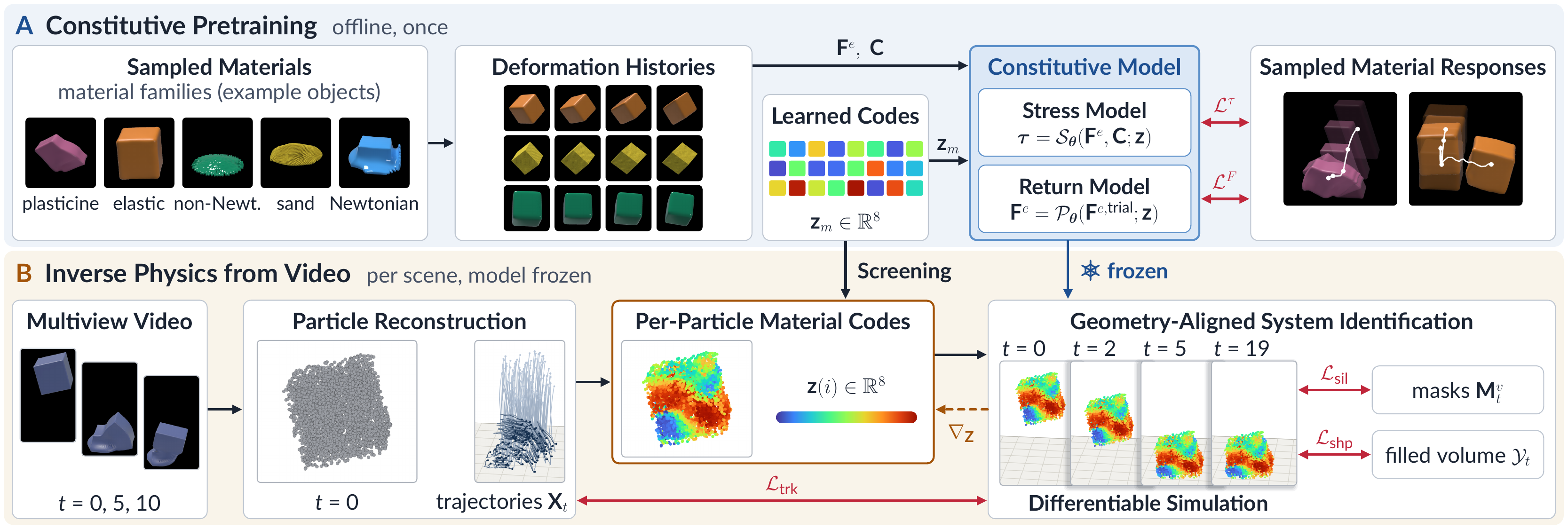}
  \caption{\textbf{Overview of \methodname{}.} (A) Constitutive Pretraining, once, in Sec.~\ref{sec:material_prior}. Material and history images are illustrative renders. (B) Inverse Physics from Video, per scene with the model frozen, in Secs.~\ref{sec:video_continuum}--\ref{sec:system_id}.}
  \label{fig:overview}
\end{figure*}

The method has two stages, shown in Fig.~\ref{fig:overview}. Offline, we train the code-conditioned model, one code per sampled material, on simulated deformation histories: its weights hold how materials respond, so a scene only searches the code space for each particle. Per scene, we reconstruct the motion with dynamic Gaussians, fill the volume with particles, and fix the initial velocity, leaving only the material codes to fit. With the model frozen, we screen the pretrained codes and fit a shared code and per-particle codes through differentiable MPM against the reconstructed trajectories and silhouettes, keeping the field closest to the reconstruction.

A learned code has no ground-truth value, so a fitted field is tested by simulating it: on the observed motion, on held-out future frames, and on replay under new initial velocities. \benchname{} has seven synthetic scenes, five heterogeneous single objects and two interacting pairs, each in two variants, for 14 trajectories. The variant with more phases outside our training range, 5 of 25 against 2, is fitted about as well as the other in mean observed error, 0.185 against 0.152. Without any family label, the fitted fields are below MOSIV, which is given each object's family, in observed and future error on seven of the fourteen trajectories. Against MASIV, \methodname{} has the lower future error on ten of its twelve trajectories, eight of them runs in which MASIV's training stopped on a non-finite gradient, and UniPhy's released checkpoint becomes non-finite on every scene it was run on. On PAC-NeRF, without its family annotation, \methodname{} has the lowest mean Chamfer distance, 0.199 against 0.210 for MASIV. On the all-elastic Spring-Gaus objects MASIV, which trains its networks anew for every scene, fits more closely.

In summary, our contributions are:
\begin{itemize}
  \item We represent different responses within one scene by a per-particle material code field under one frozen pretrained constitutive model, without selecting a material family or labeling regions.
  \item We fit this field from multiview video by screening pretrained codes and then refining shared and per-particle codes through differentiable simulation, with one recipe for every \benchname{} trajectory.
  \item We release \benchname{}, a benchmark of seven synthetic multiview scenes with spatially varying material parameters in paired variants, with particle trajectories and material annotations.
\end{itemize}

\section{Related Work}
\label{sec:related}

\minisection{Dynamic reconstruction.}
\label{sec:related_recon}
Dynamic NeRFs~\citep{pumarola2021d,park2021hypernerf,fridovich2023k} and Gaussians~\citep{wu20244d,yang2024deformable,huang2024sc,luiten2024dynamic,wang2025shape} model motion. Learned methods estimate geometry and cameras~\citep{wang2024dust3r,wang2025vggt,zhang2025monst3r,wang2025continuous,li2025megasam,zhou2026page,zhang2026efficiently} or predict dynamic representations~\citep{ren2024l4gm,yang2025storm}. We take volume geometry and particle trajectories from Gaussian-informed continuum reconstruction~\citep{cai2024gic,zhao2025toward}.

\minisection{Physical understanding.}
\label{sec:related_understanding}
Visual system identification connects reconstruction with physical inference~\citep{qiao2022neuphysics,guan2022neurofluid,li2023pac,zhong2024reconstruction,cai2024gic,chen2025vid2sim}. Among learned constitutive models, NCLaw~\citep{ma2023learning} learns laws through differentiable MPM, NeuMA~\citep{cao2024neuma} adapts a pretrained model with low-rank updates, and VisionLaw~\citep{lin2026visionlaw} evolves symbolic laws with a language model. UniPhy~\citep{mittal2025uniphy} pretrains a latent-conditioned model and infers one code per scene with frozen weights. MASIV~\citep{zhao2025toward} trains NCLaw constitutive networks per scene by backpropagation through the rollout of dense continuum trajectories, and MOSIV~\citep{liu2026mosiv} fits per-object parameters of a given family to interacting objects. MASIV's free training can match the observed motion with a non-physical material, whose state collapses or blows up, as Sec.~\ref{sec:exp_comparison} shows. We keep the pretrained model frozen and fit only its codes.
Spatially varying properties have been estimated within specified models: stiffness and density from surface vibrations~\citep{feng2022vibration}, inhomogeneous elasticity from multiview deformation~\citep{chen2022virtual}, dense spring-mass properties~\citep{jiang2025phystwin}, and per-particle parameters of selected constitutive models~\citep{yang2025physworld}. We combine the two lines: UniPhy's frozen shared prior with a per-particle code field, so no family is selected for a region.

\minisection{Physical generation.}
\label{sec:related_generation}
PhysGaussian~\citep{xie2024physgaussian} simulates reconstructed Gaussians with assigned material parameters. PhysDreamer~\citep{zhang2024physdreamer}, Physics3D~\citep{liu2024physics3d}, and DreamPhysics~\citep{huang2025dreamphysics} infer properties with video diffusion priors, OmniPhysGS~\citep{lin2025omniphysgs} mixes constitutive experts per Gaussian, and PhysGen~\citep{liu2024physgen} and PhysMotion~\citep{tan2026physmotion} guide image-to-video generation by simulation. We instead fit a latent field to observed motion.

\section{Method}
\label{sec:method}

\subsection{Overview}
\label{sec:method_overview}

Given calibrated multiview videos $\{\tens{I}_t^v\}$ and scene foreground masks $\{\mM_t^{v}\}$, we fit a spatial material field for a jointly simulated scene of one or several objects, any of which may contain heterogeneous materials. Each mask covers all objects together. We use neither per-object masks nor object identities.

Let $\bar{\vx}(i)$ be the canonical position of material point $i$ and $\vz(i)$ its material code. Given the reconstructed initial state and scene boundary conditions $\mathcal{B}$, differentiable simulation with MPM produces the rollout, the particle states
\begin{equation}
  \begin{aligned}
    &\{\hat{\vx}_n(i),\hat{\vv}_n(i),\mF_n^e(i),\mC_n(i)\}_{i=1}^{Q}\\
    &\qquad= \operatorname{MPM}\!\left(\bar{\mX},\bar{\mV},\mZ;\mathcal{B}\right)_n,
  \end{aligned}
  \label{eq:mpm_rollout}
\end{equation}
where $Q$ is the number of particles, $n$ indexes simulation steps, and $\bar{\mX}$ and $\bar{\mV}$ are the initial particle positions and velocities. Hats denote simulated positions and velocities, and unadorned positions denote reconstructed trajectories. We optimize the codes $\mZ$ so that the simulated motion agrees with the reconstructed 3D trajectories and their multiview silhouettes.

As shown in Fig.~\ref{fig:overview}, our pipeline proceeds in two stages. (A) Constitutive Pretraining, in Sec.~\ref{sec:material_prior}, learns, from the deformation histories of sampled materials and their sampled material responses, the learned codes and a constitutive model of a stress model and a return model, which the codes condition. (B) Inverse Physics from Video, in Secs.~\ref{sec:video_continuum}, \ref{sec:latent_field} and~\ref{sec:system_id}, runs per scene with that model frozen: Particle Reconstruction from the multiview video, with the reconstructed trajectories $\mX_t$, then Per-Particle Material Codes, and Geometry-Aligned System Identification, which fits the codes through differentiable simulation against the per-scene objective, from a start code found by Screening 32 medoids of the learned codes.

\subsection{Constitutive Pretraining}
\label{sec:material_prior}

Fitting the weights of a constitutive network per scene must learn the material response itself from a short video. Inspired by UniPhy~\citep{mittal2025uniphy}, we instead pretrain a material representation once and restrict per-scene inference to its code space. We sample 4{,}096 training materials from five analytic families, a unified elasto-viscoplastic law and procedural non-analytic laws, all isotropic and with sampled parameters. Running each material's generating law on single material points under sequences of random velocity gradients gives the sampled material responses.

The constitutive model consists of a stress model $\calS_{\vtheta}$ and a return model $\calP_{\vtheta}$, both conditioned on the same material code $\vz\in\sR^8$. Within one substep, the stress is evaluated on the current state, MPM transfers advance positions, velocities, and the trial deformation gradient, and the return gives the next stored deformation gradient:
\begin{align}
  \mtau_n(i) &= \calS_{\vtheta}\!\left(\mF_n^e(i),\mC_n(i);\vz(i)\right), \label{eq:constitutive_model}\\
  \mF_{n+1}^e(i) &= \calP_{\vtheta}\!\left(\mF_{n+1}^{e,\text{trial}}(i);\vz(i)\right), \label{eq:projection_model}\\
  \mF_{n+1}^{e,\text{trial}}(i) &= \left(\mI+\Delta t\,\mC_{n+1}(i)\right)\mF_n^e(i).
  \label{eq:trial_deformation}
\end{align}
Here $\mF^e$ is the stored deformation gradient, $\Delta t$ is the substep duration, at 200 per frame, and $\mC$ is the affine velocity gradient. Both models build on MASIV's two constitutive networks~\citep{zhao2025toward}, with the code entering by FiLM~\citep{perez2018film} modulation of their hidden layers. The response is zero at the rest state for every code, and the stress adds a viscous term with a bounded viscosity read from the code. The return changes shape by MASIV's small correction of the trial state, with its volume-changing part removed, and the volume follows
\begin{align}
  \det\mF_{n+1}^e &= \big(\det\mF_{n+1}^{e,\text{trial}}\big)^{1-s},
  \label{eq:volume_rule}\\
  s &= s_{\vtheta}\big(\mF_{n+1}^{e,\text{trial}};\vz\big)\in[0,1],
  \label{eq:volume_fraction}
\end{align}
so $s=0$ keeps the trial volume, $s=1$ returns to the rest volume, and the stored volume always lies between the two. The state is $\mF^e$ and the code, without a learned history variable. \supp\ref{app:pretraining} gives the architecture, features, bounds and training materials.

We jointly learn the network parameters $\vtheta$ and the learned codes, one code $\vz_m$ per training material $m$, by running the model itself through histories of these laws. A training sample is one material point over a window of 64 consecutive substeps, driven by the sequence's velocity gradients and started from the generating law's state. The model then evolves its own state through the window. The overall objective is
\begin{equation}
  \calL_{\text{const}}
  = \calL^{\tau}_{1} + \calL^{F}_{1} + \calL^{\tau}_{64} + \calL^{F}_{64}
    + 10^{-4}\,\tfrac{1}{M}\textstyle\sum_m\|\vz_m\|_2^2,
  \label{eq:const_loss}
\end{equation}
where $\calL^{\tau}_{1}$ and $\calL^{F}_{1}$ are the one-step errors of the stress and of the returned state, and $\calL^{\tau}_{64}$ and $\calL^{F}_{64}$ their errors along the freely evolved window, each normalized by the material's own response scale. Part of the windows start from states that the model itself reaches in long rollouts, and training is warm-started.
After pretraining, we freeze $\vtheta$ and optimize only the material codes of a new scene.

\subsection{Particle Reconstruction}
\label{sec:video_continuum}

We first fit a dynamic Gaussian representation~\citep{wu20244d} to the multiview video. It supplies geometry, appearance and correspondences only near the visible surfaces, so a continuum simulator cannot use it directly. Following the volume preparation of MASIV~\citep{zhao2025toward} and GIC~\citep{cai2024gic}, we define an occupancy volume from the scene masks and rendered depths, and smooth and threshold it to obtain material points. A declared material volume guides the threshold. We fit canonical particle positions and a deformation network to the per-frame filled volumes using bidirectional Chamfer distance. Advecting these particles gives the reconstructed trajectories $\mX_t$ with persistent identity. Before fitting the codes, we fit a shared initial-velocity vector to the first four observed frames, or use the declared initial velocity field on \benchname{}. Both stay fixed during material fitting. \supp\ref{app:method_details} gives the full procedure.

\subsection{Per-Particle Material Codes}
\label{sec:latent_field}

A single code per scene cannot represent variation within an object or different responses among several objects. We instead give every material point its own code $\vz(i)\in\sR^8$, attached to the particle's identity rather than to its current position, so that material is advected with each object. The codes $\mZ=[\vz(1),\ldots,\vz(Q)]^\top$ are the only unknowns of system identification, and no material label is an input. The parameterization imposes no spatial smoothness. Neighboring particles exchange momentum through the shared grid, coupling their effects on the observation loss. Unlike per-object models such as MOSIV~\citep{liu2026mosiv}, the codes may vary inside one connected body and all come from one learned prior, so no material family is chosen for any object or region. We examine two scenes that couple families in one body in Sec.~\ref{sec:exp_composite}. At every MPM substep, Eqs.~\ref{eq:constitutive_model}--\ref{eq:projection_model} are queried with each particle's own code, so gradients from any later frame reach every code through the full rollout.

\subsection{Geometry-Aligned System Identification}
\label{sec:system_id}

We align simulated particles with their reconstructed trajectories of Sec.~\ref{sec:video_continuum} by an L1 loss, which, unlike a set distance, enforces point-wise correspondence~\citep{zhao2025toward}. For observed frame $t$,
\begin{equation}
  \calL_{\text{trk},t}
  = \frac{1}{|\mathcal{N}_t|}\sum_{n\in\mathcal{N}_t}\calL_1\!\left(\hat{\mX}_n,\mX_n\right),
  \label{eq:geo_loss}
\end{equation}
where $\calL_1$ denotes the mean absolute error over particles and coordinates, $\mathcal{N}_t$ are the simulation substeps of frame $t$, and $\hat{\mX}_n$ and $\mX_n$ contain the simulated and reconstructed particle positions in matching order, the targets being interpolated to every substep. Following MASIV~\citep{zhao2025toward}, we also constrain the simulated silhouettes:
\begin{equation}
  \calL_{\text{sil},t}
  = \frac{1}{|\mathcal{V}_t|}\sum_{v\in\mathcal{V}_t}\calL_1\!\left(\hat{\mM}_t^v,\mM_t^v\right).
  \label{eq:sil_loss}
\end{equation}
Here $\mathcal{V}_t$ are the views of frame $t$, $\hat{\mM}_t^v=\calR_{\alpha}(\hat{\mX}_t;v)$ is the alpha map rendered from one isotropic Gaussian per simulated particle, and $\mM_t^v$ is the foreground mask of the input image. The loss covers the full image. The third term is an unordered shape term, the Chamfer distance to the frame's filled reconstruction volume $\mathcal{Y}_t$ of Sec.~\ref{sec:video_continuum}:
\begin{equation}
  \calL_{\text{shp},t}
  = 10^{3}\big(d(\hat{\mX}_t,\mathcal{Y}_t)+d(\mathcal{Y}_t,\hat{\mX}_t)\big),
  \label{eq:shape_loss}
\end{equation}
with $d(\mathcal{A},\mathcal{A}')$ the mean squared distance from the points of $\mathcal{A}$ to their nearest neighbors in $\mathcal{A}'$, in meters.

With $T_o$ observed frames, of which frame 0 is the reconstructed initial state, the per-scene objective is
\begin{equation}
  \min_{\mZ}\quad
  \sum_{t=1}^{T_o-1}
  \Big(\lambda_{\text{trk}}\calL_{\text{trk},t}
  + \lambda_{\text{sil}}\calL_{\text{sil},t}
  + \lambda_{\text{shp}}\calL_{\text{shp},t}\Big),
  \label{eq:system_id_objective}
\end{equation}
with $(\lambda_{\text{trk}},\lambda_{\text{sil}},\lambda_{\text{shp}})=(10,1,0)$ when one code is shared by all particles and $(1,1,0.2)$ when every particle has its own code.

\minisection{Screening.}
The fit depends on its start, so we first screen. Specifically, we assign each of the 32 screening codes, medoids of the learned codes, to every particle, roll it out once without gradients, and rank the codes by the shape term over the observed frames from first ground contact on, which we call our contact rule. The screened start $\vz_0$ is the best-ranked code whose rollout passes our stability check over 120 frames past the last data frame: all states finite, $\det\mF^e$ in the physical range $[0.1,10]$ for all but 0.1\% of particles, and the bounding box within three times its initial size. When the reconstruction has several connected components, the per-particle fit can start from one screened code per component, which we call the per-body start. From the start we run two fits of Eq.~\ref{eq:system_id_objective} with Adam on the gradient $\nabla_{\mZ}$ through differentiable MPM, the constitutive model frozen: one code shared by all particles, and one code per particle. Among the start and the two fits, the kept field is the one with the lowest shape term over the same observed frames whose rollout passes the check, walking back to an earlier update of a fit when its best one fails it. \supp\ref{app:initialization} gives the remaining details.

\section{Experiments}
\label{sec:experiments}

\begin{table*}[t]
\centering
\footnotesize
\setlength{\tabcolsep}{0.35em}
\caption{\textbf{Observable state simulation on \benchname{}.} One frozen model and one recipe fit all 14 trajectories of five families with no family selected. Even the unfitted screened start is below OmniPhysGS and UniPhy on every trajectory. MASIV's state leaves the physical range on nine of the ten single-family trajectories, although it fits elastic and plasticine closely. N/A: MASIV's particle fill is too large to fit.}
\label{tab:hesiv_bench_observable}
\begin{adjustbox}{max width=\linewidth}
\begin{tabular}{@{}llYY@{}}
    \toprule
     \multicolumn{2}{c}{} & \multicolumn{8}{c}{On-bank} & \multicolumn{8}{c}{Off-bank} \\
     & Method & Elastic & Plasticine & Sand & Newt. & Non-Newt. & El.--Pl. & El.--Water {} & Mean {} & Elastic & Plasticine & Sand & Newt. & Non-Newt. & El.--Pl. & El.--Water {} & Mean {} \\
    \midrule
 & MOSIV~\cite{liu2026mosiv} & 0.269 & 0.343 & 0.124 & 0.328 & \textbf{0.083} & \textbf{0.220} & 0.446 {} & 0.259 {} & 0.261 & 0.121 & \textbf{0.178} & \textbf{0.153} & \textbf{0.076} & \textbf{0.122} & 0.374 {} & \textbf{0.184} {} \\
 & OmniPhysGS~\cite{lin2025omniphysgs} & 0.645 & 0.873 & 0.490 & 2.265 & 0.262 & 4.956 & 1.228 {} & 1.531 {} & 0.864 & 0.204 & 2.594 & 1.554 & 0.477 & 5.854 & 0.389 {} & 1.705 {} \\
 & MASIV~\cite{zhao2025toward} & \textbf{0.070} & \textbf{0.068} & 0.173 & 11.73 & 1.835 & 3.865 & N/A {} & 2.957 {} & \textbf{0.070} & 0.086 & 3.674 & 4.454 & 2.763 & 4.908 & N/A {} & 2.659 {} \\
 & UniPhy~\cite{mittal2025uniphy} & 4.213 & 1.010 & 18.30 & 12.99 & 5.333 & 5.842 & 0.822 {} & 6.930 {} & 2.954 & 0.584 & 21.88 & 11.58 & 4.179 & 6.754 & 1.698 {} & 7.090 {} \\
 & \methodname{}, screened start & 0.243 & 0.117 & 0.257 & 0.399 & 0.206 & 1.396 & 0.162 {} & 0.397 {} & 0.214 & 0.185 & 0.456 & 0.233 & 0.180 & 1.611 & 0.194 {} & 0.439 {} \\
 \rowcolor{Gray}\cellcolor{white}\multirow{-6}{*}{\rotatebox{90}{CD~$\downarrow$}} & \methodname{} & 0.073 & 0.078 & \textbf{0.107} & \textbf{0.217} & 0.192 & 0.244 & \textbf{0.155} {} & \textbf{0.152} {} & 0.084 & \textbf{0.079} & 0.277 & 0.233 & 0.150 & 0.280 & \textbf{0.192} {} & 0.185 {} \\
    \bottomrule
\end{tabular}
\end{adjustbox}
\end{table*}

\begin{table*}[t]
\centering
\footnotesize
\setlength{\tabcolsep}{0.35em}
\caption{\textbf{Future state simulation on \benchname{}.} Fitted on the observed frames only, \methodname{} outperforms MOSIV on the held-out frames on eight of its fourteen trajectories and MASIV on ten of its twelve. MOSIV, given each object's family, leads on six. MASIV leads only where its state leaves the physical range last or never, on off-bank elastic and plasticine. UniPhy is omitted. With its official checkpoint, every rollout exceeds its simulator's CFL velocity limit and becomes non-finite between frames 13 and 24, and on 7 of the 14 trajectories none of its eight K-means starts stays finite through the observed frames. \supp Table~\ref{tab:app_uniphy} lists the frames.}
\label{tab:hesiv_bench_future}
\begin{adjustbox}{max width=\linewidth}
\begin{tabular}{@{}llYY@{}}
    \toprule
     \multicolumn{2}{c}{} & \multicolumn{8}{c}{On-bank} & \multicolumn{8}{c}{Off-bank} \\
     & Method & Elastic & Plasticine & Sand & Newt. & Non-Newt. & El.--Pl. & El.--Water {} & Mean {} & Elastic & Plasticine & Sand & Newt. & Non-Newt. & El.--Pl. & El.--Water {} & Mean {} \\
    \midrule
 & MOSIV~\cite{liu2026mosiv} & \textbf{2.101} & 0.344 & 0.198 & 0.260 & \textbf{0.102} & 0.789 & 0.617 {} & \textbf{0.630} {} & 4.018 & 0.134 & \textbf{0.341} & \textbf{0.180} & \textbf{0.091} & \textbf{0.123} & 0.472 {} & 0.766 {} \\
 & OmniPhysGS~\cite{lin2025omniphysgs} & 7.814 & 1.596 & 0.876 & 2.774 & 0.319 & 5.575 & 3.698 {} & 3.236 {} & 4.518 & 0.281 & 5.964 & 1.902 & 0.724 & 4.255 & 0.320 {} & 2.566 {} \\
 & MASIV~\cite{zhao2025toward} & 73.24 & 0.679 & 0.195 & 8.841 & 183.4 & 35.83 & N/A {} & 50.37 {} & \textbf{0.087} & \textbf{0.085} & 5.934 & 4.002 & 11.78 & 5.108 & N/A {} & 4.499 {} \\
 & \methodname{}, screened start & 6.898 & 0.154 & 0.457 & 0.152 & 0.168 & 0.281 & 0.245 {} & 1.194 {} & 0.676 & 0.247 & 1.013 & 0.238 & 0.168 & 0.758 & 0.188 {} & 0.470 {} \\
 \rowcolor{Gray}\cellcolor{white}\multirow{-5}{*}{\rotatebox{90}{CD~$\downarrow$}} & \methodname{} & 8.778 & \textbf{0.100} & \textbf{0.150} & \textbf{0.120} & 0.163 & \textbf{0.187} & \textbf{0.230} {} & 1.390 {} & 0.458 & 0.094 & 0.479 & 0.238 & 0.122 & 0.178 & \textbf{0.169} {} & \textbf{0.248} {} \\
    \bottomrule
\end{tabular}
\end{adjustbox}
\end{table*}

\subsection{Experimental Settings}
\label{sec:exp_settings}

\minisection{Datasets and evaluation protocol.}
\label{sec:dataset}
We build \textbf{\benchname{}}, which contains 14 synthetic multiview trajectories: seven scenes, each in two material variants. Specifically, five single-family scenes contain one heterogeneous object with three to five material phases of one family, and two contain interacting objects of different families: colliding elastic and plasticine slabs, El.--Pl., and an elastic cube dropped into water, El.--Water. We simulate the ground truth with MPM under analytic laws, with about 0.5 particles per grid cell, and render it from 11 calibrated cameras. Of the 30 frames, the first 20 are observed and the final 10 are held out. The two variants share geometry, phase layout, initial state and constitutive laws, and are defined against a fixed reference set of 200 analytic material instances, the bank: on-bank phases take the parameters of bank instances, and off-bank phases use values absent from it. None of our 4{,}096 training materials is a bank instance, so both variants are held out. Two of the 25 on-bank phases and five of the 25 off-bank phases lie outside the parameter ranges of our pretraining sampler. We also evaluate on PAC-NeRF~\citep{li2023pac}, with 45 sequences across five material classes, and Spring-Gaus~\citep{zhong2024reconstruction}, with 7 synthetic scenes and 5 real captures. We fit and select codes on observed frames only. \supp\ref{app:dataset_protocol} lists the scenes and their phases.

\minisection{Baselines.}
On the public benchmarks, we compare with PAC-NeRF, Spring-Gaus, NeuMA~\citep{cao2024neuma}, GIC~\citep{cai2024gic}, and MASIV~\citep{zhao2025toward}, with values quoted from MASIV. On \benchname{}, we run MASIV on all trajectories but El.--Water, for its 1{,}000 scheduled iterations or until a non-finite gradient stops it, and MOSIV~\citep{liu2026mosiv} on all fourteen, given each object's family. We adapt OmniPhysGS~\citep{lin2025omniphysgs} from diffusion-guided generation to fit the observed frames with RGB supervision, and run the released UniPhy~\citep{mittal2025uniphy} checkpoint with its own latent inference, one code per scene. \supp\ref{app:pv_provenance} gives the settings.

\minisection{Metrics.}
We report geometric and photometric measurements separately on observed and future frames. Chamfer Distance, CD, in $10^3\,\mathrm{mm}^2$, is the mean of the two directed mean squared nearest-neighbor distances between all ground-truth and all simulated particles, averaged over the frames of a segment, and PSNR and SSIM assess rendering. Observed means the fitted frames, 1--19 on \benchname{} where frame 0 is the reconstruction, and future means the held-out frames, 20--29, rolled out from the initial state without reset. A cell ``$a$ / $b$'' gives observed / future CD. On the public benchmarks, our CD follows MASIV's convention, their sum, and image metrics use MASIV's view. \supp Table~\ref{tab:app_hesiv_image} gives the image metrics on \benchname{}.

\minisection{Implementation.}
We pretrain the constitutive model, with codes $\vz\in\sR^8$, once on the 4{,}096 sampled materials. Warm-started from 38{,}000 updates, it trains for 20{,}000 more at learning rates $2\times10^{-4}$ for the networks and $2\times10^{-3}$ for the codes, which takes 13.4\,h on one A800 GPU, and is then frozen for every scene. In dynamic reconstruction, we follow MASIV and GIC to optimize the Gaussians and their deformation for 40K iterations, and then fine-tune on the filled particles for 10K. The particle fill is 6.25\,mm for the four solid scenes and 20\,mm otherwise. We run MPM on a $64^3$-cell grid on \benchname{} and $128^3$ on PAC-NeRF and Spring-Gaus, with 200 substeps per frame. Each fit runs 60 Adam updates on \benchname{}, at a learning rate of $10^{-2}$ for the shared code and $3\times10^{-3}$ for the per-particle codes. Full schedules are in \supp\ref{app:training_schedule}.

\subsection{Quantitative Results}
\label{sec:exp_comparison}

\newcommand{\oursObservableRow}{%
    \rowcolor{Gray}\cellcolor{white}\multirow{-6}{*}{\rotatebox{90}{CD~$\downarrow$}}& \methodname{} & \textbf{0.193} & \textbf{0.189} & 0.195 & \textbf{0.194} & 0.226 & \textbf{0.199} & 0.12 & 0.13 & 0.25 & 0.17 & \textbf{0.13} & 0.32 & 0.21 & 0.19 \\}
\newcommand{\oursObservableNote}{Refer to \supp\ref{app:sg_real} for evaluation details.}
\newcommand{\oursFutureCDRow}{%
    \rowcolor{Gray}\cellcolor{white}\multirow{-5}{*}{\rotatebox{90}{CD~$\downarrow$}} & \methodname{} (ours)  & 0.80 & 0.99 & 2.11 & 0.32 & 4.07 & \textbf{0.33} & 2.97 & 1.66 \\}
\newcommand{\oursFuturePSNRRow}{%
    \rowcolor{Gray}\cellcolor{white}\multirow{-5}{*}{\rotatebox{90}{PSNR~$\uparrow$}} & \methodname{} (ours)  & 17.40 & 17.49 & 15.21 & 24.51 & 15.24 & 18.97 & 20.95 & 18.54 \\}
\newcommand{\oursFutureSSIMRow}{%
    \rowcolor{Gray}\cellcolor{white}\multirow{-5}{*}{\rotatebox{90}{SSIM~$\uparrow$}} & \methodname{} (ours)  & 0.921 & 0.953 & 0.885 & 0.943 & 0.878 & 0.919 & 0.945 & 0.921 \\}
\newcommand{\oursFutureNote}{Refer to \supp\ref{app:sg_real} for evaluation details.}

\begin{table*}[t]
\centering
\footnotesize
\setlength{\tabcolsep}{0.4em}
\caption{\textbf{Observable state simulation on PAC-NeRF and Spring-Gaus Synthetic.} Without the family annotation that PAC-NeRF and GIC use, \methodname{} has the lowest mean CD on PAC-NeRF. On the all-elastic Spring-Gaus objects MASIV, which trains new constitutive networks for every scene, leads. Baselines are quoted from MASIV~\citep{zhao2025toward}. Bold: lowest.}
\label{tab:observable}
\begin{adjustbox}{max width=\linewidth}
\begin{tabular}{@{}llrrrrrarrrrrrra@{}}
    \toprule
     \multicolumn{2}{c}{} & \multicolumn{6}{c}{PAC-NeRF} & \multicolumn{8}{c}{Spring-Gaus} \\
    & Method & Newtonian & Non-Newtonian & Elasticity & Plasticine & Sand & Mean & Torus & Cross & Cream & Apple & Paste & Chess & Banana & Mean \\
    \midrule
    & PAC-NeRF~\cite{li2023pac} & 0.277 & 0.236 & 0.238 & 0.429 & \textbf{0.212} & 0.278   & 4.92 & 1.10 & 0.77 & 1.11 & 3.14 & 0.96 & 2.77 & 2.11 \\
    & Spring-Gaus~\cite{zhong2024reconstruction} & - & - & - & - & - & - & 0.17 & 0.48 & 0.36 & 0.38 & 0.19 & 1.80 & 2.60 & 0.85 \\
    & NeuMA~\cite{cao2024neuma} & - & - & - & - & - & - & 4.59 & \textbf{0.06} & \textbf{0.08} & \textbf{0.04} & 0.71 & \textbf{0.05} & \textbf{0.03} & 0.79 \\
    & GIC~\cite{cai2024gic} & 0.243 & 0.195 & \textbf{0.178} & 0.196 & 0.250 & 0.212 & 0.13 & 0.13 & 0.14 & 0.15 & 0.17 & 0.41 & \textbf{0.03} & 0.17 \\
    & MASIV~\cite{zhao2025toward} & 0.233 & 0.198 & 0.192 & 0.201 & 0.229 & 0.210 & \textbf{0.08} & 0.10 & 0.19 & 0.16 & \textbf{0.13} & 0.19 & 0.08 & \textbf{0.13} \\
    \oursObservableRow
    \bottomrule
\end{tabular}
\end{adjustbox}
\end{table*}

\begin{figure*}[t]
  \centering
  \includegraphics[width=\linewidth]{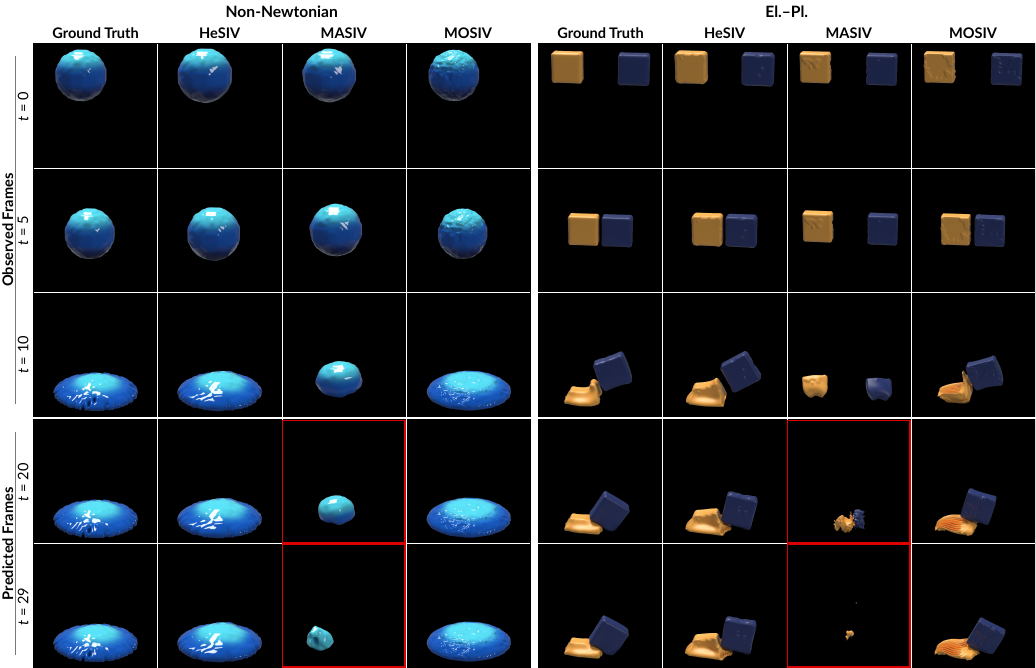}
  \caption{\textbf{Qualitative comparison on \benchname{}}: the off-bank non-Newtonian sphere and El.--Pl.\ collision, seen from dataset camera~0. \methodname{} and MOSIV, given each object's family and instance masks, spread the sphere into the ground truth's dome and reproduce the collision, where the plasticine slab squashes and the elastic slab tips onto it. MASIV's sphere shrinks to a lump and its slabs land apart. Each column is rendered by the dataset's renderer from that method's particles. Frames $t\ge 20$ are predicted. Red boxes: MASIV fails our stability check from frame 13 on both scenes. MOSIV first fails it at frame 8 of the collision, between the frames shown.}
  \label{fig:qual_strip}
\end{figure*}
\minisection{Observable state simulation.}
One frozen model and one fitting recipe fit all 14 \benchname{} trajectories across five material families, with no family selected for any object or region. As shown in Table~\ref{tab:hesiv_bench_observable}, \methodname{} has a lower observed CD than OmniPhysGS and UniPhy on every trajectory. On the elastic and plasticine scenes, \methodname{} is on par with MASIV: their gap is below the reconstructions' CD at frame 0, a floor for any fit, which \supp Table~\ref{tab:app_frame0} lists. In the Mean columns, off-bank trajectories, with more phases outside our training range, reach an observed CD only about a fifth higher than on-bank ones.

The pretrained code space is a strong prior even before fitting. The screened start, one of 32 pretrained codes, outperforms OmniPhysGS in observed and future CD on all 14.

\minisection{Future state simulation.}
Fitted on the observed frames only, the fields also predict the held-out ones. As shown in Tables~\ref{tab:hesiv_bench_observable} and~\ref{tab:hesiv_bench_future}, \methodname{} outperforms MOSIV in both observed and future CD on seven of the fourteen trajectories. In three of these seven the start alone is above MOSIV in observed CD, so there the margin comes from the fit. Given each object's family and, on the multi-object scenes, instance masks, which \methodname{} does not use, MOSIV leads in both on on-bank non-Newtonian and off-bank sand, Newtonian, non-Newtonian and El.--Pl. Against MASIV, \methodname{} has the lower future CD on ten of the twelve, eight of them runs that stopped on a non-finite gradient. Trained freely through the rollout, MASIV's networks match the observed motion with a non-physical material. Its plasticity network changes the stored volume even of elastic material, and its state leaves the physical range, with $\det\mF\notin[0.1,10]$ for over 0.1\% of particles, on nine of the ten single-family trajectories, eight within the observed frames. In contrast, neither the ground truth nor any kept field of ours leaves it over the check's 150 frames. MASIV is ahead in observed CD on the elastic scenes and on-bank plasticine, by less than the frame-0 error, and in future CD only where this failure comes last or never, on off-bank elastic and plasticine. \supp\ref{app:stability} gives the per-scene frames.

To trace this failure, we split the volume change of each substep into the grid update, MASIV's singular-value clamp and its plasticity network. On on-bank elastic, a material with no plastic flow that MASIV fits to an observed CD of 0.075 in 100 iterations, the plasticity network has removed 11\% of the stored volume of the median particle by the last observed frame and 30\% by frame 29. On on-bank sand it has multiplied the stored volume by 6.0 while the motion packs the median particle to 0.16 of its volume, so $\det\mF$ still reads near 1. MASIV's pretrained start is physical, and free fitting moves it away: on on-bank elastic the observed CD falls from 0.25 to 0.075 over 100 iterations while the share of particles outside the range rises from 0 to 13\% ten frames after the observed ones. \methodname{} therefore freezes its constitutive model after pretraining and fits only codes, so every scene selects among responses learned from simulated materials. \supp\ref{app:stability} gives the full decomposition.

\newcommand{\unphys}[1]{\textcolor{red}{#1}}
\begin{table}[t]
\centering\footnotesize
\caption{\textbf{Composite bodies.} MASIV's low CD comes with an impossible material: its learned plastic step shrinks or swells particles past what their deformation allows, which our model rules out by construction, red. Unphysical: first frame with over 0.1\% crushed or blown up, $\det\mF$ outside $[0.1,10]$, or never, and the share at frame 149. Bracket: how far the worst 1\% go past that limit by frame 19. --: not measured.}
\label{tab:composite}
\setlength{\tabcolsep}{0.25em}
\adjustbox{max width=\linewidth}{
\begin{tabular}{@{}llcccccc@{}}
\toprule
 & & \multicolumn{3}{c}{Composite 1} & \multicolumn{3}{c}{Composite 2} \\
\cmidrule(lr){3-5}\cmidrule(l){6-8}
Scene & Method & CD obs / fut & Unphysical & Bracket & CD obs / fut & Unphysical & Bracket \\
\midrule
On-bank & MASIV & \textbf{0.088} / \textbf{0.085} & \unphys{21 / 100\%} & \unphys{$\times$2.2} & \textbf{0.076} / 0.349 & \unphys{18 / 99.99\%} & \unphys{$\times$12} \\
 & MOSIV & 0.353 / 0.125 & never / 0\% & -- & 0.125 / 0.145 & never / 0\% & -- \\
 & \methodname{} & 0.180 / 0.320 & never / 0\% & by constr. & 0.138 / \textbf{0.066} & never / 0\% & by constr. \\
\midrule
Off-bank & MASIV & \textbf{0.070} / \textbf{0.069} & never / 0\% & \unphys{$\times$2.1} & \textbf{0.083} / \textbf{0.036} & \unphys{9 / 1.0\%} & \unphys{$\times$16} \\
 & MOSIV & 0.158 / 0.120 & never / 0\% & -- & 0.405 / 0.573 & never / 0\% & -- \\
 & \methodname{} & 0.125 / 0.093 & never / 0\% & by constr. & 0.289 / 0.332 & never / 0\% & by constr. \\
\bottomrule
\end{tabular}}
\end{table}

\minisection{Composite bodies.}
\label{sec:exp_composite}
On a body that couples two families, \methodname{} stays in the physical range with one recipe and no labels. In Table~\ref{tab:composite}, we report two diagnostic scenes built like \benchname{} that launch a half elastic, half plastic body onto the floor, upright and tilted. MASIV's low CD comes with a state that leaves this range in three of its four runs, on the second scene inside the observed frames, at frame 18 on-bank and frame 9 off-bank, and on the first scene on-bank two frames after them. \methodname{} stays in range over 150 frames and outperforms MOSIV in six of eight cells.

\minisection{Public benchmarks.}
In Table~\ref{tab:observable}, \methodname{} has the lowest mean CD on PAC-NeRF and on three of the five families. GIC and PAC-NeRF select their constitutive model by the family annotation and take elastic and sand. On the all-elastic Spring-Gaus objects, MASIV, which trains new networks per scene, and GIC are ahead in mean observed and future CD, as on the elastic cube. MASIV's networks also lead in PSNR on four of the five real captures and on the mean, with our dog field from a post hoc screen of 256 codes instead of 32, on this capture only. \supp\ref{app:sg_real} gives the tables and cases.

\subsection{Qualitative Results}
\label{sec:exp_qualitative}

Fig.~\ref{fig:qual_strip} compares \methodname{}, MASIV and MOSIV on two off-bank scenes. On the El.--Pl.\ collision, \methodname{} and MOSIV, given masks and each slab's family, bring the slabs together as the ground truth does. On the non-Newtonian sphere, both keep the ground truth's dome, while MASIV's shrinks to a lump. \supp\ref{app:viz} adds a composite scene and six more trajectories.

\minisection{Novel velocities.}
The fitted plasticine fields carry over to new initial velocities without refitting. \supp\ref{app:counterfactual} gives the replays.

\subsection{Ablation Studies}
\label{sec:exp_ablation}

A single code per scene cannot represent different responses inside it. In Table~\ref{tab:app_arms}, we compare the three fields that the recipe of Sec.~\ref{sec:system_id} produces on each of the 14 \benchname{} trajectories. The \emph{screened start} is one pretrained code on every particle, the \emph{shared-code fit} is one fitted code, and the \emph{per-particle fit} is one fitted code per particle. Each fit has its own loss weights and learning rate.

\begin{table}[t]
\centering\footnotesize
\setlength{\tabcolsep}{0.3em}
\caption{\textbf{Screened start, shared-code fit and per-particle fit on \benchname{}.} Per-particle codes predict best: the per-particle fit has the lowest future CD on 13 of the 14 trajectories. Bold: the kept field.}
\label{tab:app_arms}
\begin{adjustbox}{max width=\linewidth}
\begin{tabular}{@{}llccc@{}}
\toprule
Variant & Scene & Start & Shared fit & Per-particle fit \\
\midrule
On-bank & Elastic & 0.243 / 6.898 & \textbf{0.073 / 8.778} & 0.075 / 4.126 \\
 & Plasticine & 0.117 / 0.154 & 0.122 / 0.138 & \textbf{0.078 / 0.100} \\
 & Sand & 0.257 / 0.457 & 1.280 / 2.623 & \textbf{0.107 / 0.150} \\
 & Newt. & 0.399 / 0.152 & 0.918 / 0.300 & \textbf{0.217 / 0.120} \\
 & Non-Newt. & 0.206 / 0.168 & 0.198 / 0.187 & \textbf{0.192 / 0.163} \\
 & El.--Pl. & 1.396 / 0.281 & 1.185 / 0.308 & \textbf{0.244 / 0.187} \\
 & El.--Water & 0.162 / 0.245 & 0.552 / 0.875 & \textbf{0.155 / 0.230} \\
\midrule
Off-bank & Elastic & 0.214 / 0.676 & 0.114 / 0.568 & \textbf{0.084 / 0.458} \\
 & Plasticine & 0.185 / 0.247 & 0.239 / 0.351 & \textbf{0.079 / 0.094} \\
 & Sand & 0.456 / 1.013 & 3.498 / 5.992 & \textbf{0.277 / 0.479} \\
 & Newt. & \textbf{0.233 / 0.238} & 0.245 / 0.254 & = start \\
 & Non-Newt. & 0.180 / 0.168 & 0.195 / 0.194 & \textbf{0.150 / 0.122} \\
 & El.--Pl. & 1.611 / 0.758 & 1.403 / 0.708 & \textbf{0.280 / 0.178} \\
 & El.--Water & 0.194 / 0.188 & 0.429 / 0.846 & \textbf{0.192 / 0.169} \\
\bottomrule
\end{tabular}
\end{adjustbox}
\end{table}

\begin{figure}[t]
  \centering
  \includegraphics[width=\linewidth]{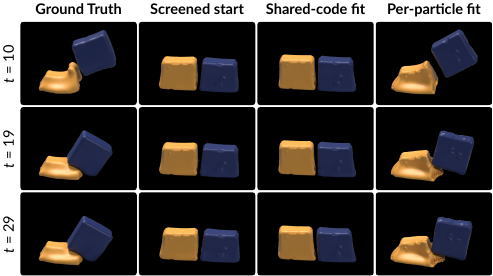}
  \caption{\textbf{Ablation of per-particle codes} on the off-bank El.--Pl.\ collision, $t=10$ and 19 observed and $t=29$ predicted. With one code for the scene the two slabs stay apart, while per-particle codes reproduce the collision as in the ground truth, squashing the plasticine slab and tipping the elastic one onto it. Every column is rendered by the dataset's renderer from its own simulated particles.}
  \label{fig:ablation_arms}
\end{figure}

\minisection{Results.}
Table~\ref{tab:app_arms} and Fig.~\ref{fig:ablation_arms} show that per-particle codes predict best: the per-particle fit has a lower future CD than both one-code fields on 13 of 14 and a lower observed CD on 12. The fourteenth, off-bank Newtonian, keeps its start, and the on-bank El.--Pl.\ future gain comes from the per-body start, one screened code per body, which the fit holds. In addition, the gain is not from fitting alone: the shared fit lowers the start's observed CD on only 5 and raises it severalfold on sand.

\section{Conclusion}
\label{sec:conclusion}

We presented \methodname{}, which fits one material code per particle under one frozen pretrained constitutive model to multiview video of heterogeneous scenes. Without selecting a material family or labeling regions, one model and one fitting recipe fit all 14 \benchname{} trajectories across five material families. The per-particle fit has a lower future error than both one-code fields on 13 of them, and on PAC-NeRF \methodname{} has the lowest mean Chamfer distance. We release \benchname{} for evaluating system identification beyond homogeneous objects.

\minisection{Limitations.}
Despite these results, our approach has several limitations. First, \methodname{} is weakest on elastic bodies after contact: MOSIV, given the elastic family, predicts the elastic cube's future better, MASIV is ahead on the all-elastic Spring-Gaus objects, a replayed collision misses the elastic slab's rebound, and MASIV also fits the two composite bodies more closely. A wider start screen, which restores the rebound on dog, the one real capture where we tried it, is a first direction. Second, past the last data frame the learned return keeps deforming fitted solids. In a controlled test, freezing the return keeps a toppling body standing, which points to a constrained return. \supp\ref{app:stability} gives both rollouts. Third, every fit, ours and the baselines', ran once. Repeated runs would sharpen the comparison. Finally, \benchname{} is synthetic, and the prior covers isotropic laws without a history variable. Real heterogeneous captures and anisotropic or history-dependent laws remain future work.

\label{sec:main_end}

\section*{LLM Usage Statement}
We used OpenAI ChatGPT and Codex and Anthropic Claude Code to assist with ideation and method feedback, code development and debugging, running and monitoring experiments, collecting metrics and producing figures from saved results, finding and checking related work, writing the scripts that generate our synthetic data, which our MPM simulator and a path tracer produce rather than a generative model, and drafting and revising the text, equations, tables and captions. The authors verified all outputs against source papers, code, logs and saved results, and take full responsibility for the paper's content.

{
    \small
    \bibliographystyle{ieeenat_fullname}
    \bibliography{main}
}

\clearpage
\setcounter{page}{1}
\renewcommand{\thepage}{S\arabic{page}}
\maketitlesupplementary
\appendix
\widowpenalty=10000\relax\clubpenalty=10000\relax\displaywidowpenalty=10000\relax\makeatletter\@clubpenalty=10000\relax\makeatother\raggedbottom
\section{Background}
\label{app:background}

This section summarizes the simulator and the analytic laws behind \methodname{}, and collects the notation.

\subsection{Material Point Method}
\label{app:mpm}

The Material Point Method, MPM, combines particles that carry material state with a background grid used to exchange momentum~\citep{jiang2016material}. This separation accommodates large deformation without maintaining a deforming simulation mesh. We summarize the quadratic-kernel, affine-transfer update used in our implementation, following MLS-MPM~\citep{hu2018moving}. Particle $i$ stores position $\vx_i^n$, velocity $\vv_i^n$, affine velocity matrix $\mC_i^n$, and elastic deformation gradient $\mF_i^{e,n}$ at substep $n$. Its mass $m_i$ and reference volume $V_i^0$ are fixed. In \methodname{}, it additionally carries the time-independent material code $\vz_i$. The initial state is the declared or reconstructed scene state, and initial velocities need not be zero.

\minisection{Stress and particle-to-grid transfer.}
Let $h$ be the grid spacing, $g$ index a grid node at $\vx_g$, $\vr_{ig}^n=\vx_g-\vx_i^n$, and $w_{ig}^n$ be the quadratic B-spline interpolation weight. We evaluate the learned stress model on the current particle state,
\begin{equation}
  \mtau_i^n=\calS_{\vtheta}(\mF_i^{e,n},\mC_i^n;\vz_i).
\end{equation}
Here $\mtau$ is the Kirchhoff stress, rather than the Cauchy stress. For an elastic energy model, the corresponding stress convention is $\mtau=\mP\mF^\top$, with $\mP$ the first Piola--Kirchhoff stress. Our network predicts the response without explicitly learning an energy function. Grid mass and momentum, including the stress impulse, are accumulated as
\begin{align}
  m_g^n &= \sum_i w_{ig}^n m_i,\\
  \vp_g^n &= \sum_i w_{ig}^n\Bigl[m_i\vv_i^n \nonumber\\
  &\qquad+\Bigl(m_i\mC_i^n-\frac{4\Delta t}{h^2}V_i^0\mtau_i^n\Bigr)\vr_{ig}^n\Bigr].
  \label{eq:supp_p2g}
\end{align}
The reference volume and stress convention in Eq.~\ref{eq:supp_p2g} must be used together: no additional factor of $\mF^\top$ is applied to the network's Kirchhoff-stress output.

\minisection{Grid update and grid-to-particle transfer.}
On active grid nodes, momentum is divided by mass, external acceleration is applied, and the declared boundary rule modifies the velocity:
\begin{equation}
  \vv_g^{n+1}=\mathcal{B}_g\!\left(\frac{\vp_g^n}{m_g^n}+\Delta t\,\va_g^n\right).
\end{equation}
Here $\va_g^n$ includes gravity and any prescribed acceleration, and $\mathcal{B}_g$ denotes the scene's grid boundary operator. Empty nodes do not contribute. Interpolating back to the particles gives
\begin{align}
  \vv_i^{n+1}&=\sum_g w_{ig}^n\vv_g^{n+1},\\
  \mC_i^{n+1}&=\frac{4}{h^2}\sum_g w_{ig}^n\vv_g^{n+1}(\vr_{ig}^n)^\top,\\
  \vx_i^{n+1}&=\vx_i^n+\Delta t\,\vv_i^{n+1},\\
  \mF_i^{e,\mathrm{trial},n+1}&=(\mI+\Delta t\,\mC_i^{n+1})\mF_i^{e,n}.
\end{align}
These expressions describe the interior update, and scene-specific particle boundary handling is applied where required.

\minisection{Constitutive projection and differentiation.}
The return model returns the stored state for the next substep,
\begin{equation}
  \mF_i^{e,n+1}=\calP_{\vtheta}(\mF_i^{e,\mathrm{trial},n+1};\vz_i).
\end{equation}
Thus the order is current-state stress, MPM transfer and motion update, then the return. The returned state is carried forward rather than reset at observation frames. The grid couples particles with different codes, whereas the constitutive model is queried locally. The tables of this supplement call the pretraining of the constitutive model Stage~1 and per-scene fitting Stage~2. During per-scene fitting, derivatives through the constitutive model and all simulated substeps connect the observation loss to the particle codes even though its parameters are frozen. This coupling does not by itself impose a smoothness constraint on the code field.

\subsection{Analytic Constitutive Laws}
\label{app:laws}
The analytic part of the pretraining corpus is 40\% of its materials, and the rest are the unified and procedural laws of \supp\ref{app:pretraining}. It covers the five material families of the PAC-NeRF benchmark~\citep{li2023pac}, on which MASIV~\citep{zhao2025toward} is also evaluated. Of the five materials of MOSIV~\citep{liu2026mosiv}, it covers all but snow. Each family is defined by an analytic Kirchhoff stress $\mtau^*(\mF^e,\mC)$ and a return map $\mathcal{Z}$ with $\mF^{e,*}=\mathcal{Z}(\mF^{e,\text{trial}})$, with the following parameters:
\begin{itemize}
  \item \textbf{Elastic solids:} shear modulus $\mu$ and Lam\'e parameter $\lambda$, with one of three energies, neo-Hookean, fixed corotated or Hencky.
  \item \textbf{Newtonian fluids:} viscosity $\eta$ and a bulk parameter $\lambda$, with one of four pressure laws.
  \item \textbf{Plasticine:} $\mu$, $\lambda$ and the yield stress $\sigma_y$ at which permanent deformation begins.
  \item \textbf{Non-Newtonian fluids:} $\mu$, $\lambda$, $\sigma_y$ and a plastic viscosity $\eta_p$ that delays the return to the yield surface.
  \item \textbf{Sand:} $\mu$, $\lambda$ and the Drucker--Prager friction coefficient $\alpha$.
\end{itemize}

These laws generate the pretraining responses and the benchmark scenes only. \methodname{} never selects a family or estimates these parameters. Per-scene fitting optimizes material codes, and the frozen constitutive model supplies the response.

Let $\mF=\mU\operatorname{diag}(\vsigma)\mV^\top$ be the singular value decomposition, $J=\det\mF$, $\mR=\mU\mV^\top$, $\boldsymbol{\varepsilon}=\log\vsigma$ the principal Hencky strain, $\operatorname{tr}\boldsymbol{\varepsilon}=\sum_k\varepsilon_k$, and $\hat{\boldsymbol{\varepsilon}}=\boldsymbol{\varepsilon}-\tfrac13(\operatorname{tr}\boldsymbol{\varepsilon})\vone$ its deviatoric part. Singular values are clamped below at 0.05 inside the return maps. All stresses are Kirchhoff stresses evaluated on the returned $\mF^e$.

\minisection{Elasticity.} The return map is the identity, $\mathcal{Z}(\mF)=\mF$, and the stress is one of
\begin{align}
  &\text{neo-Hookean:} \nonumber\\
  &\qquad\mtau=\mu\bigl(\mF\mF^\top-\mI\bigr)+\lambda\log J\,\mI,\\
  &\text{fixed corotated:} \nonumber\\
  &\qquad\mtau=2\mu(\mF-\mR)\mF^\top+\lambda J(J-1)\,\mI,\\
  &\text{Hencky:} \nonumber\\
  &\qquad\mtau=\mU\operatorname{diag}\bigl(2\mu\boldsymbol{\varepsilon}+\lambda\operatorname{tr}(\boldsymbol{\varepsilon})\vone\bigr)\mU^\top.
  \label{eq:app_hencky}
\end{align}

\minisection{Newtonian fluid.} A volumetric pressure is combined with a viscous term on the affine velocity,
\begin{equation}
  \begin{gathered}
  \mtau=p(J)\,\mI+2\eta\operatorname{dev}\bigl(\operatorname{sym}\mC\bigr),\\
  p(J)\in\bigl\{\lambda(J-J^{-k}),\;\lambda(J-1),\\
  \lambda J(J-1),\;\lambda\log J\bigr\},
  \end{gathered}
\end{equation}
with $\operatorname{sym}\mC=\tfrac12(\mC+\mC^\top)$ and $\operatorname{dev}\mA=\mA-\tfrac13\operatorname{tr}(\mA)\mI$. The four pressure laws are the power law with exponent $k$, the linear law, the law of the NCLaw water model~\citep{ma2023learning}, and the logarithmic law. The return map $\mathcal{Z}(\mF)=J^{1/3}\mR$ keeps the volume and rotation and discards shear strain.

\minisection{Plasticine and non-Newtonian fluid.} The stress is the Hencky law of Eq.~\ref{eq:app_hencky}, and the return map is a viscoplastic von~Mises projection. With the trial deviatoric stress $\vs=2\mu\hat{\boldsymbol{\varepsilon}}$ and the yield excess $\delta=\|\vs\|-\sqrt{2/3}\,\sigma_y$,
\begin{equation}
  \begin{gathered}
  \mathcal{Z}(\mF)=\mU\operatorname{diag}\bigl(\exp\boldsymbol{\varepsilon}'\bigr)\mV^\top,\qquad
  \hat\mu=\tfrac13\mu\textstyle\sum_k\sigma_k^2,\\
  \boldsymbol{\varepsilon}'=\boldsymbol{\varepsilon}-\frac{\max(\delta,0)}{2\mu\bigl(1+\eta_p/(2\hat\mu\,\Delta t)\bigr)}\,\frac{\hat{\boldsymbol{\varepsilon}}}{\|\hat{\boldsymbol{\varepsilon}}\|}.
  \end{gathered}
\end{equation}
Plasticine uses $\eta_p=0$, which returns the strain exactly to the yield surface as in MOSIV. Non-Newtonian fluids use $\eta_p>0$, so the excess strain relaxes toward the surface over several substeps.

\minisection{Sand.} The stress is the Hencky law, and the return map is the Drucker--Prager projection of~\citet{klar2016drucker} without cohesion. With
\begin{equation}
  \begin{gathered}
  \delta\gamma=\lVert\hat{\boldsymbol{\varepsilon}}\rVert+\frac{3\lambda+2\mu}{2\mu}\,\alpha\operatorname{tr}\boldsymbol{\varepsilon},\\
  \alpha=\sqrt{\tfrac23}\,\frac{2\sin\phi}{3-\sin\phi}
  \end{gathered}
\end{equation}
for friction angle $\phi$ and the deviatoric direction $\hat{\mathbf{n}}=\hat{\boldsymbol{\varepsilon}}/\lVert\hat{\boldsymbol{\varepsilon}}\rVert$, the return map is
\begin{equation}
  \mathcal{Z}(\mF)=
  \begin{cases}
    \mR, & \operatorname{tr}\boldsymbol{\varepsilon}\ge0,\\
    \mF, & \begin{array}[t]{@{}l@{}}\delta\gamma\le0\text{ and}\\ \operatorname{tr}\boldsymbol{\varepsilon}<0,\end{array}\\
    \mU\operatorname{diag}\bigl(e^{\boldsymbol{\varepsilon}-\delta\gamma\hat{\mathbf{n}}}\bigr)\mV^\top, & \text{otherwise.}
  \end{cases}
\end{equation}

\subsection{Notation}
\label{app:notation}

Bold lowercase letters are vectors and bold uppercase letters are matrices. A hat marks a simulated quantity, as in $\hat{\vx}$, and no hat marks its reconstructed counterpart $\vx$. A bar marks a canonical quantity of the initial state, as in $\bar{\vx}$. Particles are indexed by $i$, simulation substeps by $n$, observed frames by $t$ and camera views by $v$. The main text writes the particle index as an argument, $\vx_n(i)$, and Supp.~\ref{app:mpm} writes it as a subscript, $\vx_i^n$. Table~\ref{tab:notation} collects the symbols. A few symbols also have a local meaning where they appear: $\bar{\vz}_m$ is a centered pretraining code of our earlier model in \supp\ref{app:pretraining}, $k$ is the pressure exponent of a Newtonian law in Supp.~\ref{app:laws}, $\tau_{\text{occ}}$ is the occupancy threshold of the reconstruction in \supp\ref{app:sensitivity}, $V/V_0$ is the filled volume relative to the declared volume, and $\mP$ is the first Piola--Kirchhoff stress in Supp.~\ref{app:mpm}.

\begin{table*}[t]
  \centering
  \footnotesize
  \caption{\textbf{Notation.} The last column gives the equation or section where each symbol is defined.}
  \label{tab:notation}
  \begin{tabular}{@{}l p{0.62\linewidth} l@{}}
    \toprule
    Symbol & Meaning & Defined \\
    \midrule
    \multicolumn{3}{@{}l}{\textit{Observations and reconstruction}} \\
    $\tens{I}_t^v$ & image of view $v$ at frame $t$ & Sec.~\ref{sec:method_overview} \\
    $\mM_t^v$ & foreground mask of the whole scene in view $v$ at frame $t$ & Sec.~\ref{sec:method_overview} \\
    $T_o$ & number of observed frames; frame 0 is the reconstructed initial state & Eq.~\ref{eq:system_id_objective} \\
    $\mX_t$ & reconstructed particle positions at frame $t$, with persistent identity & Sec.~\ref{sec:video_continuum} \\
    $\mathcal{Y}_t$ & filled reconstruction volume at frame $t$, as unordered points & Eq.~\ref{eq:shape_loss} \\
    \midrule
    \multicolumn{3}{@{}l}{\textit{Simulation state}} \\
    $Q$ & number of simulated particles & Eq.~\ref{eq:mpm_rollout} \\
    $\bar{\vx}(i)$, $\bar{\mX}$ & canonical position of particle $i$; all canonical positions & Eq.~\ref{eq:mpm_rollout} \\
    $\bar{\mV}$ & initial particle velocities & Eq.~\ref{eq:mpm_rollout} \\
    $\hat{\vx}_n(i)$, $\hat{\vv}_n(i)$ & simulated position and velocity of particle $i$ at substep $n$ & Eq.~\ref{eq:mpm_rollout} \\
    $\mF^e$, $\mF^{e,\text{trial}}$ & stored elastic deformation gradient; its trial value before the return & Eq.~\ref{eq:projection_model} \\
    $\mC$ & affine velocity gradient of a particle & Eq.~\ref{eq:projection_model} \\
    $\mathcal{B}$, $\mathcal{B}_g$ & scene boundary conditions; their grid boundary operator & Eq.~\ref{eq:mpm_rollout}, Supp.~\ref{app:mpm} \\
    $\Delta t$ & substep duration ($1/4800$\,s at 24\,Hz) & Eq.~\ref{eq:projection_model} \\
    $h$, $g$, $w_{ig}$ & grid spacing; grid node index; quadratic B-spline weight & Supp.~\ref{app:mpm} \\
    $m_i$, $V_i^0$ & particle mass and reference volume & Supp.~\ref{app:mpm} \\
    \midrule
    \multicolumn{3}{@{}l}{\textit{Constitutive model}} \\
    $\vz(i)\in\sR^{8}$ & material code of particle $i$ & Sec.~\ref{sec:latent_field} \\
    $\mZ$ & all particle codes, $[\vz(1),\ldots,\vz(Q)]^\top$; the only unknowns of a fit & Sec.~\ref{sec:latent_field} \\
    $\vz_m$, $M$ & pretraining code of training material $m$; number of training materials & Eq.~\ref{eq:const_loss} \\
    $\vz_0$ & screened start code, one of the 32 medoids of the trained codes & Sec.~\ref{sec:system_id} \\
    $\vtheta$ & constitutive-model parameters, frozen after pretraining & Sec.~\ref{sec:material_prior} \\
    $\calS_{\vtheta}$, $\calP_{\vtheta}$ & stress model; return model & Eqs.~\ref{eq:constitutive_model}--\ref{eq:projection_model} \\
    $\mtau$ & Kirchhoff stress & Eq.~\ref{eq:constitutive_model} \\
    $\mU,\vsigma,\mV$; $\mR$ & singular value decomposition $\mF=\mU\operatorname{diag}(\vsigma)\mV^\top$; rotation $\mU\mV^\top$ & \supp\ref{app:pretraining} \\
    $\mS_e$, $\mS_p$ & outputs of the elasticity and plasticity networks & \supp\ref{app:pretraining} \\
    $\mG_l$, $\mD_l$, $\mW_l$ & FiLM scale and shift matrices and weights of hidden layer $l$ & \supp\ref{app:pretraining} \\
    $\eta(\vz)$ & learned viscosity read from the code & \supp\ref{app:pretraining} \\
    $s_{\vtheta}\in[0,1]$ & volume-return fraction & Eq.~\ref{eq:volume_fraction} \\
    \midrule
    \multicolumn{3}{@{}l}{\textit{Analytic laws (Supp.~\ref{app:laws})}} \\
    $\mtau^*$, $\mathcal{Z}$ & analytic stress and return map of a law & Supp.~\ref{app:laws} \\
    $\mu$, $\lambda$ & shear modulus and Lam\'e parameter & Supp.~\ref{app:laws} \\
    $\eta$, $\eta_p$ & Newtonian viscosity; plastic viscosity & Supp.~\ref{app:laws} \\
    $\sigma_y$ & yield stress & Supp.~\ref{app:laws} \\
    $\alpha$, $\phi$ & Drucker--Prager friction coefficient; friction angle & Supp.~\ref{app:laws} \\
    $J$, $\boldsymbol{\varepsilon}$, $\hat{\boldsymbol{\varepsilon}}$ & $\det\mF$; principal Hencky strain; its deviatoric part & Supp.~\ref{app:laws} \\
    \midrule
    \multicolumn{3}{@{}l}{\textit{Fitting objective}} \\
    $\calL_{\text{trk},t}$, $\calL_{\text{sil},t}$, $\calL_{\text{shp},t}$ & trajectory, silhouette and shape terms of frame $t$ & Eqs.~\ref{eq:geo_loss}--\ref{eq:shape_loss} \\
    $\lambda_{\text{trk}}$, $\lambda_{\text{sil}}$, $\lambda_{\text{shp}}$ & their weights & Eq.~\ref{eq:system_id_objective} \\
    $\mathcal{N}_t$, $\mathcal{V}_t$ & substeps and views of frame $t$ & Eqs.~\ref{eq:geo_loss}--\ref{eq:sil_loss} \\
    $\calR_{\alpha}$ & alpha renderer, one isotropic Gaussian per particle & Eq.~\ref{eq:sil_loss} \\
    $d(\mathcal{A},\mathcal{A}')$ & mean squared nearest-neighbor distance from $\mathcal{A}$ to $\mathcal{A}'$ & Eq.~\ref{eq:shape_loss} \\
    $\calL_{\text{const}}$ & pretraining objective & Eq.~\ref{eq:const_loss} \\
    \bottomrule
  \end{tabular}
\end{table*}

\section{More Implementation Details}
\label{app:prior}
\label{app:implementation}
\subsection{Constitutive Pretraining}
\label{app:pretraining}
This section gives the architecture, features, bounds and training materials of the constitutive model of Sec.~\ref{sec:material_prior}.

\minisection{Model.}
Every result uses this model, except the row ``\methodname{} (earlier)'' of Table~\ref{tab:ablation_head}. Its elasticity and plasticity networks are MASIV's~\citep{zhao2025toward}: linear layers without bias of widths 13, 64, 64 and 9 with GELU activations. The eight-number code enters both hidden layers by FiLM scale and shift, $\vh_l=\operatorname{GELU}\big((\mathbf{1}+\mG_l\vz)\odot\mW_l\vh_{l-1}+\mD_l\vz\big)$. With $\mF=\mU\operatorname{diag}(\vsigma)\mV^\top$, the singular values are clamped below at $0.05$, $\tilde{\mF}$ is the clamped matrix and $\mR=\mU\mV^\top$. Each network maps the 13 rotation-invariant features $\vsigma-\mathbf{1}$, $\mF^\top\mF-\mI$ and $\det\mF-1$ to a symmetric $3\times3$ matrix, $\mS_e$ for the elasticity network and $\mS_p$ for the plasticity network. The response at the rest features is subtracted and the output symmetrized. The stress is $\mtau=\mR\mS_e\tilde{\mF}^\top+2\eta(\vz)\operatorname{dev}\operatorname{sym}\mC$ with the viscosity $\eta(\vz)=10^{3}\,\mathrm{sigmoid}\big(10(\vw^\top\vz+b)\big)$. The return changes shape by the correction $10^{-3}\mR\mS_p$ of the clamped trial state, at MASIV's scale $10^{-3}$. The trace of the correction relative to the trial state is removed, and the Frobenius norm $b$ of the rest is limited smoothly to $0.5\tanh(b/0.5)$ per substep, so the correction changes shape but not volume and cannot invert the state. The volume fraction $s$ of Eq.~\ref{eq:volume_fraction} comes from a network with one hidden layer of width 32 and GELU activation. Its inputs are the 13 features, $\tanh(e/10^{-3})$ with $e=\log\det\mF^{e,\text{trial}}$, and the code, and its output is clamped to $[0,1]$. On random weights, the stress at rest is zero to $2\times10^{-5}$\,Pa, the rest state is returned to itself, and rotating the input rotates the output with errors below $2\times10^{-6}$.

\minisection{Training materials.}
The 4{,}096 training materials are the first rows of a list drawn before training from the pretraining sampler, and a separate held-out list of 2{,}304 materials is drawn the same way. We evaluate on the first 128 materials of the held-out list, without the five that the warm start of \supp\ref{app:training_schedule} trained on, so none of the 123 evaluated materials is used for training.
With one code fitted to each material's simulated response and the network fixed, the median relative stress error is 0.12--0.16 over rollouts of up to 6{,}000 steps, against 0.05--0.09 for the trained codes of 128 training materials. The sampler draws 40\% analytic families with sampled parameters, 30\% a unified elasto-viscoplastic law with sampled coordinates and 30\% procedural non-analytic laws. Of the 4{,}096 materials, 1{,}626 come from the five analytic families of \supp\ref{app:laws}, with 313--337 per family, 1{,}235 from the unified law and 1{,}235 from procedural laws. Table~\ref{tab:app_sampler} gives the parameter ranges of the analytic part. For each material, the law that generated it is run on single material points under 1{,}024 sequences of random velocity gradients from varied deformed states.

The unified law is one Hencky elasto-viscoplastic model with seven coordinates: shear and bulk moduli, yield strain, Drucker--Prager friction, plastic relaxation time, Newtonian viscosity and a volumetric tension cap. It reproduces the plasticine, non-Newtonian, sand and Hencky-elastic laws of \supp\ref{app:laws} exactly and approximates the others. A procedural law is isotropic, frame indifferent and dissipative but built from none of the analytic laws. Its stored energy adds a randomly initialized convex network of the principal log strains to a Hencky term. Its yield surface is a random smooth function of pressure and Lode angle with sampled sharpness and rate dependence, and it optionally has a tension cap and a Carreau shear-thinning or shear-thickening viscosity.

\begin{table}[t]
\centering\footnotesize
\setlength{\tabcolsep}{0.2em}
\caption{\textbf{Parameter ranges of the analytic families in the pretraining sampler.} These families make up 40\% of the training materials, and the five are equally likely. Moduli and yield stress in kPa, viscosities in Pa\,s. Draws are log-uniform, except the friction coefficient $\alpha$, which is uniform.}
\label{tab:app_sampler}
\begin{tabular}{@{}ll@{}}
\toprule
Family & Sampled parameters \\
\midrule
Elastic & $\mu$ 5--600, $\lambda/\mu$ 0.3--5; neo-Hookean, corotated or Hencky \\
Plasticine & $\mu$ 30--200, $\lambda/\mu$ 0.5--3, $\sigma_y$ 2--60 \\
Non-Newtonian & $\mu$ 2--20, $\lambda$ 40--160, $\sigma_y$ 0.2--3, $\eta_p$ 0.3--6 \\
Sand & $\mu$ 20--900, $\lambda/\mu$ 0.3--2, $\alpha$ 0.05--0.4 \\
Newtonian & $\eta$ 0 (30\%) or 1--600, $\lambda$ 5--230; one of four pressure laws \\
\bottomrule
\end{tabular}
\end{table}

\minisection{Objective.}
Each term of Eq.~\ref{eq:const_loss} is a mean squared error normalized by the material's response scale, the root-mean-square of its stress or return over mild states, so all materials count equally. For windows started from the generating law's state and for on-policy windows, the scale is the window's own, floored at the material's. The return error is measured in stress units through the material's own law, so that a volume error costs as much as the stress it causes. Every window is rotated by a random rotation of its material frame, which is exact for the isotropic generating laws. Rows whose loss is non-finite are dropped from the update. A row whose backward signal at a step exceeds 1{,}000 times the batch median is scaled down to that limit, which acts on a small share of the 655{,}360 row and step pairs of a batch.

\minisection{Earlier model.}
The row ``\methodname{} (earlier)'' of Table~\ref{tab:ablation_head} uses our earlier model, trained on the 200 instances of the reference bank of \supp\ref{app:bank}. It has two networks, a projection head for the return and a stress head, each an MLP with five hidden layers of width 256, ELU activations and a nine-dimensional matrix output. The eight-dimensional code enters by concatenation with the features. Both heads use the clamped singular values and the 13 features above, and the stress head also receives the symmetric part of $\mC$ in the rotated frame, $\mR^\top\operatorname{sym}(\mC)\mR$. The projection returns $\mF^e=\mU\operatorname{diag}(\vsigma)\mV^\top+10^{-3}\mR\mS_p$, and the stress is $\mtau=\mR\mS_e\mF^{\top}$. The heads and one code per bank instance are trained on one-step analytic responses with
\begin{equation}
  \calL^{\text{earlier}}_{\text{const}}
  = \calL_{\text{stress}} + \calL_{\text{proj}}
    + \lambda_z\calL_z + \lambda_\Sigma\calL_\Sigma,
  \label{eq:const_loss_q8}
\end{equation}
during which the stress head receives the analytic returned state as input, so the two heads are supervised independently. Both supervised terms are entrywise mean squared errors over the $3\times3$ matrices of a batch, divided by one global scale per term:
\begin{align}
  \calL_{\text{stress}} &= \frac{1}{9B\,s_{\tau}^2}\sum_{b=1}^{B}\|\hat{\mtau}_b-\mtau^{*}_b\|_{\mathrm F}^2,\\
  \calL_{\text{proj}} &= \frac{1}{9B\,s_{p}^2}\sum_{b=1}^{B}\bigl\|(\hat{\mF}^e_b-\mF^{e,\text{trial}}_b) \nonumber\\
  &\qquad-(\mF^{e,*}_b-\mF^{e,\text{trial}}_b)\bigr\|_{\mathrm F}^2,
\end{align}
where $s_{\tau}=7146.7\,\mathrm{Pa}$ and $s_p=2.69\times10^{-3}$ are the root-mean-square Frobenius norms of the stress and of the projection correction over all training rows. The code terms are
\begin{align}
  \calL_z &= \frac{1}{B}\sum_{b=1}^{B}\|\vz_{m(b)}\|_2,\\
  \calL_\Sigma &= \frac{1}{d^2}\left\|\tfrac{1}{M}\textstyle\sum_{m}\bar{\vz}_m\bar{\vz}_m^\top-0.0025\,\mI\right\|_{\mathrm F}^2,
\end{align}
with $\bar{\vz}_m$ the codes centered over the 200 instances, $\lambda_z=10^{-4}$ and $\lambda_\Sigma=10^{-3}$. The training corpus simulates every bank instance with its analytic law in four scenes: a fall and a compression on a no-slip floor, a shear with free-slip walls, and a reference cube on a no-slip floor. This gives 800 trajectories, 600 no-slip and 200 free-slip, and about 1.6 billion response rows, one per particle and substep, of which 204,800 are held out for validation. We train the codes and both heads jointly with RAdam on batches of 10,240 rows, half of each batch drawn from rows above the 75th percentile of response magnitude within their trajectory, clipping each parameter group's gradient norm at 0.1. The learning rate follows a cosine schedule from $10^{-3}$ over the first 200K updates, then three further cosine phases from $10^{-5}$, $10^{-6}$ and $10^{-7}$ to one tenth of their start, ending at 1M updates.

\subsection{Particle Reconstruction}
\label{app:method_details}
This section gives the full volume-filling and correspondence procedure summarized in Sec.~\ref{sec:video_continuum}.

We convert the Gaussian reconstruction into MPM particles with the volume preparation of MASIV~\citep{zhao2025toward}, which follows the Gaussian-Informed Continuum of GIC~\citep{cai2024gic}. Points of a regular lattice around the Gaussians are kept if, in every observed view, they project inside the object foreground and lie behind the rendered depth. Together with the Gaussian centers they define an occupancy volume, refined over several resolutions by $3\times3\times3$ smoothing. Lattice cells whose smoothed occupancy exceeds a threshold $\tau_{\text{occ}}$ become material points $\bar{\mX}=[\bar{\vx}(1),\ldots,\bar{\vx}(Q)]^\top$, and points outside the declared simulation domain are removed. The threshold sets the object boundary. A low value adds a layer of particles on every face, which at fixed mass lowers the simulated density. When the scene declares its material volume, as in our dataset, we choose $\tau_{\text{occ}}$ by comparing the filled volume with it. A single $\tau_{\text{occ}}=0.5$, at which a boundary cell needs half of its neighborhood occupied, gives $0.98$--$1.25\times$ the declared volume on all scenes except the water pool. The fill of the pool reaches the container walls and uses $\tau_{\text{occ}}=0.15$, which gives $1.00\times$. \supp\ref{app:sensitivity} varies the threshold. Each particle then receives the declared volume divided by $Q$. All objects' particles are simulated jointly so that object interactions are retained.

We fill every observed frame in the same way and, for 10K iterations, jointly fit the canonical particle positions and a deformation network so that the advected particles match the per-frame fills under the bidirectional Chamfer distance. The advected particles give target positions $\mX_t$ with persistent identity, so $\mX_t$ provides point trajectories rather than an unrelated point cloud at every time step. We estimate the initial velocity as a single vector shared by all particles, fitted by 100 RAdam updates to the trajectory loss of Sec.~\ref{sec:system_id} over the first four observed frames with a fixed starting code. When the scene declares its initial velocity field, as in our dataset, we use it directly. The reconstruction and $\bar{\mV}$ are kept fixed during code fitting.

\subsection{Material-Field Fitting}
\label{app:initialization}
\label{app:pipeline}
This section completes the screening, fitting and selection of Sec.~\ref{sec:system_id}.

\minisection{Screening.}
The 32 screening codes are the medoids of the model's 4{,}096 trained material codes, found by clustering in code space without labels. Each candidate rollout covers the observed window once without gradients, at a quarter to half of the cost of one optimization update. The ranking uses the observed frames from first ground contact on, because earlier frames are free fall, the same for every material. First contact is the first frame at which the lowest 1\% of the reconstructed points lie within one grid cell of the floor, or within 1.5 cells and lower than in the frames before and after, the low point of a rebound. All observed frames are used when there is none. The shape term uses the reconstruction only, never ground truth. The start is the best-ranked code whose rollout passes the stability check of \supp\ref{app:stability} over 120 frames past the last frame. Screening assigns no material-family label to any particle.

\minisection{Per-body start.}
When the frame-0 reconstruction falls into several connected components, which we call bodies, each body also receives its own best-ranked code by its share of the shape term. This joint field starts the per-particle fit if it passes the stability check and scores below the single-code start. This follows MOSIV's per-object objectives~\citep{liu2026mosiv}, but bodies are found from the reconstructed geometry alone, without object labels or per-object masks. It is the identity on reconstructions with one body, which include El.--Water.

\minisection{Fits.}
All particles receive the start code, and each particle has its own optimizable copy. The field thus uses a single constitutive model across the scene and no separate network per object. The trajectory term of Eq.~\ref{eq:system_id_objective} supervises particle motion through the reconstructed correspondences, the silhouette term supervises projected boundaries, and the shape term, used by the per-particle fit only, supervises the occupied volume without correspondences. If the objective becomes non-finite after an update, that update is rejected and repeated at half the learning rate, at most eight times, and the halved rate is kept. A particle whose code gradient is non-finite, or so large that its square overflows in single precision, has that gradient set to zero for the update, since it would otherwise make Adam's second-moment estimate infinite and every later update zero. The update is rejected only if no particle has a usable gradient. Fits in which no non-finite value occurs are identical with and without this safeguard.

\minisection{Selection.}
Among the start, the shared-code fit and the per-particle fit, we keep the field with the lowest observed shape error whose rollout passes the stability check over 120 frames past the last frame of the sequence. Within a fit, if its best update fails the check, the latest earlier update that passes is used. Every kept field therefore passes the check. The rule favors the per-particle fit, the only one that optimizes the shape term.

\minisection{Appearance and rollout.}
Dynamic Gaussian reconstruction and volume filling establish geometry and particle correspondences. During code fitting, the reconstructed trajectories, geometry and initial velocity are fixed, and only the particle codes are updated. After the field is selected on the observed frames, the material and the simulated trajectory are fixed and the appearance is fitted on the observed images. Ground-truth constitutive responses and phase labels never enter this path. Future prediction starts from the same initial state and continues through the observed and held-out intervals without inserting ground-truth intermediate states. Gradient checkpointing recomputes intermediate simulation states during the backward pass, which trades compute for memory and leaves the loss window and the rollout unchanged.

\subsection{Training and Fitting Schedules}
\label{app:training_schedule}
\label{app:repro}
Table~\ref{tab:app_repro_config} lists the per-dataset settings of our fits.

\minisection{Stage~1.}
Pretraining of the constitutive model is warm-started. The networks are first trained from scratch for 38{,}000 updates with a free volume output, which the volume rule then replaces, starting from $s=0$. We then train for 20{,}000 more updates, at learning rates $2\times10^{-4}$ for the networks and $2\times10^{-3}$ for the codes, with 500 warm-up updates. Each update uses 160 materials with 64 particles each and 64-step windows. To cover the states of long simulations, 30\% of the windows are on-policy: they start from states that the model itself reaches in long rollouts and are refreshed every 2{,}000 updates from 6{,}000-step rollouts.

\minisection{Stage~2.}
Per scene, we follow the dynamic reconstruction schedule of MASIV~\citep{zhao2025toward} and GIC~\citep{cai2024gic}: 40K iterations for canonical Gaussians and their deformation network, volume filling, and 10K iterations of deformation fine-tuning on the filled particles. The initial velocity is fitted by 100 RAdam updates on the first four observed frames before material fitting, except on \benchname{}, where it is given as a scene condition. Screening evaluates 32 codes. From the screened start we optimize one shared code with Adam at a learning rate of $10^{-2}$ and, separately, the per-particle codes at $3\times10^{-3}$ on \benchname{} and $10^{-2}$ on PAC-NeRF and Spring-Gaus, with the constitutive model frozen and the weights of Eq.~\ref{eq:system_id_objective}. The implementation divides the sum by the number of its terms, a constant per scene. The two fits run 60 updates each on \benchname{}, 88 and 75 on PAC-NeRF, and 213 and 38 on Spring-Gaus. The shared-code weights are dominated by the trajectory term, and the per-particle weights add the shape term. Weights and update budgets are fixed per benchmark, with the dog setting of Table~\ref{tab:app_repro_config}, and future frames are used only for evaluation. For image metrics, the fitted trajectory is then frozen and particle appearance is trained for 40K iterations on observed images.

\begin{table*}[t]
\centering\footnotesize
\setlength{\tabcolsep}{0.45em}
\caption{\textbf{Settings of our fits per dataset.} Updates and learning rates are given for the shared code / the per-particle codes.}
\label{tab:app_repro_config}
\begin{tabular}{@{}lllll@{}}
\toprule
 & \benchname{} & PAC-NeRF & Spring-Gaus synthetic & Spring-Gaus real \\
\midrule
Grid (cells, spacing) & $64^3$, 1.5625\,cm (unit cube) & $128^3$, 3.125\,cm (4\,m box) & $128^3$, 3.125\,cm (4\,m box) & $128^3$, 1.5625\,cm (2\,m box) \\
Substeps per frame, $\Delta t$ & 200, $1/4800$\,s & 200, $1/4800$\,s & 200, $1.5\times10^{-4}$\,s & 200, $1/24000$\,s \\
Particle fill spacing & 6.25\,mm (fluids, pool: 20\,mm) & 7.5\,mm & 3.1--7.5\,mm & 1.5\,mm \\
Frames, rate & 30, 24\,Hz & 14, 24\,Hz & 30, 33.3\,Hz & 20, 120\,Hz \\
Observed / future & 0--19 / 20--29 & 0--13 / -- & 0--19 / 20--29 & 0--19 / -- \\
Cameras, resolution & 11, $800\times800$ & 11, $400\times400$ & 10, $512\times512$ & 3, $1600\times900$ \\
Contact & no-slip floor, free-slip walls & sticky ground & no-slip ground & no-slip ground \\
Initial velocity & declared (Table~\ref{tab:app_init_vel}) & \multicolumn{3}{l}{estimated: one vector, 100 RAdam updates on the first four frames} \\
Screen size $K$ & 32 & 32 & 32 & 32 (dog: 256) \\
Fit updates & 60 / 60 & 88 / 75 & 213 / 38 & 213 / 38 (dog: 1 / --) \\
Learning rate & $10^{-2}$ / $3\times10^{-3}$ & $10^{-2}$ / $10^{-2}$ & $10^{-2}$ / $10^{-2}$ & $10^{-2}$ / $10^{-2}$ \\
GPU, reconstruction & A100 80GB, H100 & A100 80GB & RTX 3090 & A100 80GB \\
GPU, fitting & A100 80GB & A100 80GB, A800 80GB & A800 80GB, A100 80GB & A100 80GB \\
\bottomrule
\end{tabular}
\end{table*}

\minisection{Seeds.}
Each reported fit is one run with one seed. Both Stage~1 training runs use seed 0. Reconstruction uses seed 20260913 for every scene, and screening and fitting use seed 981921. The baselines use their codes' own seeds, listed in Table~\ref{tab:app_baseline_runs}.

\minisection{Hardware and software.}
Stage~1 ran on one A100 80GB for the 38{,}000-update run and on one A800 80GB for the 20{,}000-update run. Our fits use Python 3.12, PyTorch 2.9.1 and NVIDIA Warp 1.15.0, with NumPy 2.5.4. The composite ground truth is rendered with the ray tracer of Genesis 1.4.0 at 32 samples per pixel.

\section{More Dataset Details}
\label{app:per_material}
\subsection{Scenes and Material Phases}
\label{app:dataset_protocol}

The public visual system-identification benchmarks of PAC-NeRF~\citep{li2023pac} and Spring-Gaus~\citep{zhong2024reconstruction}, on which GIC~\citep{cai2024gic} and MASIV~\citep{zhao2025toward} are evaluated, contain predominantly homogeneous objects, and their material parameters are not related to the materials a learned constitutive prior was trained on. We therefore construct \textbf{\benchname{}}, a synthetic multiview benchmark of 14 trajectories with spatially varying materials and object interactions. Every scene is paired with an \emph{off-bank} counterpart whose parameters are absent from a 200-instance reference bank. Table~\ref{tab:dataset} summarizes the scenes.

\begin{table*}[t]
\centering\footnotesize
\caption{\textbf{\benchname{} scenes}, each in an on-bank and an off-bank variant, 14 trajectories in all. Speed: initial particle speed. The pool starts at rest.}
\label{tab:dataset}
\setlength{\tabcolsep}{0.4em}
\begin{adjustbox}{max width=\linewidth}
\begin{tabular}{@{}lrrrllr@{}}
\toprule
Scene & Objects & Particles & Phases & Material & Varied parameters & Speed (m/s) \\
\midrule
Elastic cube & 1 & 1{,}000 & 5 & elastic & $\mu$, $\lambda$ & 0.32 \\
Plasticine block & 1 & 2{,}000 & 5 & plasticine & $\mu$, $\lambda$, yield stress & 0.47 \\
Sand column & 1 & 2{,}400 & 5 & sand & $\mu$, $\lambda$, friction & 0.43 \\
Newtonian block & 1 & 10{,}000 & 3 & Newtonian & viscosity, bulk modulus & 0.20 \\
Non-Newtonian sphere & 1 & 5{,}185 & 3 & non-Newtonian & $\mu$, yield stress, viscosity & 0.53 \\
Elastic--plastic collision & 2 & 500\,+\,500 & 2 & elastic, plasticine & $\mu$, $\lambda$, yield stress & 0.54 \\
Elastic cube into water & 2 & 2{,}744\,+\,46{,}575 & 2 & elastic, Newtonian & $\mu$, $\lambda$, viscosity & 1.5 / 0 \\
\bottomrule
\end{tabular}
\end{adjustbox}
\end{table*}

\begin{figure*}[t]
  \centering
  \includegraphics[width=\linewidth]{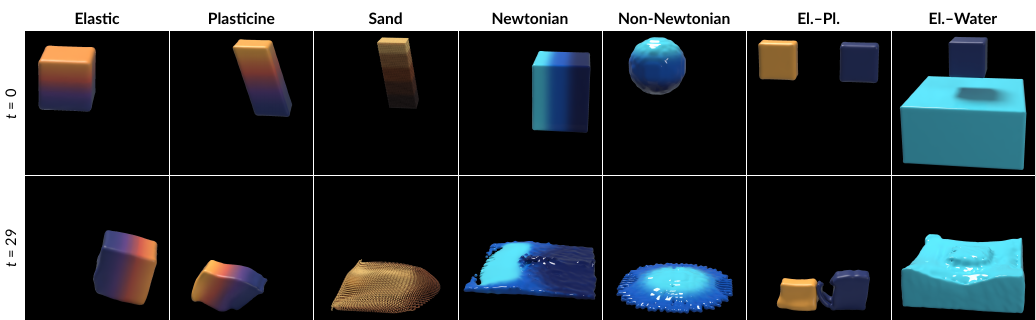}
  \caption{\textbf{The seven \benchname{} scenes}, on-bank, at frames 0 and 29 from dataset camera~0. On the solid objects, colors mark the material phases. The off-bank variant of each scene keeps its geometry, phase layout and initial state and changes the material parameters.}
  \label{fig:app_gallery}
\end{figure*}

\minisection{Scenes and materials.} Figure~\ref{fig:app_gallery} shows the seven scenes.
Five scenes contain a single heterogeneous object whose particles belong to three to five material phases of one family: an elastic cube with five stiffness phases, a plasticine block and a sand column with five phases that differ in stiffness and yield stress or friction, a Newtonian block with three phases that differ in viscosity and bulk parameter, and a non-Newtonian sphere with three phases that differ in yield stress and viscosity. On-bank, the Newtonian phases have $\eta$ of 0, 0 and 35, so two of them share the viscosity. Two scenes contain interacting objects: an elastic slab colliding with a plasticine slab, and an elastic cube dropped at 1.5\,m/s into a resting pool of water. The five material families are hyperelastic solids, plasticine with a von Mises return, Drucker--Prager sand, Newtonian fluid and viscoplastic non-Newtonian fluid, the analytic families of the pretraining corpus.

\minisection{On- and off-bank variants.}
In the on-bank variant, every phase uses the exact parameters of one of the 200 material instances of the bank of \supp\ref{app:bank}, the benchmark's reference set. The off-bank variant keeps the geometry, phase layout, initial state and all categorical laws, and changes the numeric parameters to values absent from the bank. For the single-object scenes each off-bank phase lies 0.03--2.35 natural-log units from its nearest bank instance in the varied parameters, with a median of 0.52. None of our 4{,}096 training materials is a bank instance, so both variants are held out for our model, and the pair compares parameters inside the range of its training sampler with parameters partly outside it. Two of the 25 on-bank phases and five of the 25 off-bank phases lie outside the sampler ranges of Table~\ref{tab:app_sampler}. On-bank these are plasticine phase 4, with $\lambda/\mu$ of 3.6, and sand phase 3, with $\lambda/\mu$ of 2.2, both just outside in the Lam\'e parameters. Off-bank they are plasticine phases 3 and 4, with $\sigma_y$ of 1.2 and 0.385 below the range and phase 4 also with $\mu$ of 22 and $\lambda/\mu$ of 4.3, sand phase 0, with $\alpha$ of 0.02 below the range, and non-Newtonian phases 1 and 2, with $\eta_p$ of 6.25 and 12 above the range and phase 2 also with $\mu$ of 36 and $\sigma_y$ of 6.

\minisection{Simulation and rendering.}
All 14 trajectories are simulated with MPM under the same solver settings: a $65^3$-node grid over a unit cube with a spacing of $1/64$\,m, particles at 2\,cm spacing with a volume of $8\times10^{-6}\,\mathrm{m}^3$ each and a density of $1000\,\mathrm{kg/m^3}$, gravity, free-slip container walls, a no-slip floor, and 200 substeps of $\Delta t=1/4800$\,s between consecutive saved frames. The 30 saved frames span 1.21\,s at 24\,Hz, beginning with the initial state. Constitutive stress is evaluated on the current state and the plastic return is applied after the particle-to-grid transfer, matching the pretraining corpus. Every trajectory is path-traced with 32 samples per pixel from 11 fixed calibrated cameras at $800\times800$. Solid and fluid surfaces are reconstructed from the particle positions, and sand is rendered as one sphere per particle with radius 0.45 times the particle spacing. Surface color encodes the material phase through a Gaussian-blended gradient fixed in the initial frame and advected with the particles, so appearance exposes the phase layout without supervising it. Each view has a foreground mask, and the two multi-object scenes also provide one visible, non-overlapping instance mask per object and view. Our method uses the scene foreground mask only, and \supp\ref{app:pv_provenance} gives the masks each baseline receives. Following MASIV~\citep{zhao2025toward}, the first 20 frames are observed and the final 10 are held out for future prediction.

\minisection{Annotations.}
The archives retain ground-truth particle positions with persistent identities at every frame, per-particle phase, object identity and material parameters, and the deformation gradient, velocity gradient and Kirchhoff stress at each saved step. These are used only for evaluation and analysis. Reconstruction and material fitting use the images, masks, camera calibration, timestamps, the declared initial velocity field and scene settings such as the simulation domain and material volume.

\minisection{Material phases.}
Table~\ref{tab:hesiv_bench_phases} lists the constitutive parameters of every phase in the on- and off-bank variant of each scene. The shear modulus $\mu$, the Lam\'e parameter $\lambda$ and the yield stress $\sigma_y$ are in kPa, and $\alpha$ is the Drucker--Prager friction coefficient. The Newtonian dynamic viscosity $\eta$ and the non-Newtonian plastic viscosity $\eta_p$ are in Pa\,s, and for the fluids $\lambda$ sets the pressure response. On-bank parameters are those of reference-bank instances. The last column is the Euclidean distance, in natural-log units over the parameters that vary within the family, from each off-bank phase to its nearest bank instance with the same constitutive laws. Categorical laws and the density of $1000\,\mathrm{kg/m^3}$ are shared by both variants.

\begin{table*}[t]
\centering\footnotesize
\setlength{\tabcolsep}{0.4em}
\caption{\textbf{Per-phase constitutive parameters of \benchname{}.} Moduli and yield stress in kPa, viscosities in Pa\,s. Distance: from each off-bank phase to its nearest bank instance, in natural-log parameter units.}
\label{tab:hesiv_bench_phases}
\begin{adjustbox}{max width=\linewidth}
\begin{tabular}{@{}lrllr@{}}
\toprule
Scene & Phase & On-bank & Off-bank & Distance \\
\midrule
Elastic cube & 0 & $\mu$ 58.2, $\lambda$ 188 & $\mu$ 20.1, $\lambda$ 70.9 & 0.84 \\
 & 1 & $\mu$ 58.8, $\lambda$ 169 & $\mu$ 25, $\lambda$ 87.9 & 0.68 \\
 & 2 & $\mu$ 47.4, $\lambda$ 153 & $\mu$ 29.8, $\lambda$ 105 & 0.43 \\
 & 3 & $\mu$ 47.5, $\lambda$ 150 & $\mu$ 34.6, $\lambda$ 122 & 0.21 \\
 & 4 & $\mu$ 40.2, $\lambda$ 142 & $\mu$ 39.4, $\lambda$ 139 & 0.03 \\
\midrule
Plasticine block & 0 & $\mu$ 120, $\lambda$ 180, $\sigma_y$ 35 & $\mu$ 84, $\lambda$ 144, $\sigma_y$ 10.5 & 0.19 \\
 & 1 & $\mu$ 100, $\lambda$ 150, $\sigma_y$ 12 & $\mu$ 65, $\lambda$ 112, $\sigma_y$ 3 & 0.49 \\
 & 2 & $\mu$ 100, $\lambda$ 150, $\sigma_y$ 10 & $\mu$ 60, $\lambda$ 105, $\sigma_y$ 2 & 0.67 \\
 & 3 & $\mu$ 89.4, $\lambda$ 134, $\sigma_y$ 8 & $\mu$ 49.2, $\lambda$ 87.2, $\sigma_y$ 1.2 & 1.07 \\
 & 4 & $\mu$ 44, $\lambda$ 157, $\sigma_y$ 3.85 & $\mu$ 22, $\lambda$ 94.1, $\sigma_y$ 0.385 & 2.35 \\
\midrule
Sand column & 0 & $\mu$ 359, $\lambda$ 284, $\alpha$ 0.381 & $\mu$ 130, $\lambda$ 200, $\alpha$ 0.02 & 1.35 \\
 & 1 & $\mu$ 162, $\lambda$ 126, $\alpha$ 0.297 & $\mu$ 222, $\lambda$ 238, $\alpha$ 0.055 & 0.47 \\
 & 2 & $\mu$ 457, $\lambda$ 304, $\alpha$ 0.268 & $\mu$ 315, $\lambda$ 275, $\alpha$ 0.09 & 0.52 \\
 & 3 & $\mu$ 234, $\lambda$ 518, $\alpha$ 0.296 & $\mu$ 408, $\lambda$ 312, $\alpha$ 0.125 & 0.42 \\
 & 4 & $\mu$ 718, $\lambda$ 961, $\alpha$ 0.283 & $\mu$ 500, $\lambda$ 350, $\alpha$ 0.16 & 0.28 \\
\midrule
Newtonian block & 0 & $\eta$ 0, $\lambda$ 63.3 & $\eta$ 20, $\lambda$ 50.6 & 1.05 \\
 & 1 & $\eta$ 0, $\lambda$ 68.8 & $\eta$ 60, $\lambda$ 55.1 & 0.42 \\
 & 2 & $\eta$ 35, $\lambda$ 75 & $\eta$ 150, $\lambda$ 60 & 0.67 \\
\midrule
Non-Newtonian sphere & 0 & $\mu$ 5, $\sigma_y$ 0.6, $\eta_p$ 1 & $\mu$ 10, $\sigma_y$ 1.2, $\eta_p$ 2 & 0.36 \\
 & 1 & $\mu$ 7, $\sigma_y$ 1, $\eta_p$ 2.5 & $\mu$ 17.5, $\sigma_y$ 2.5, $\eta_p$ 6.25 & 0.64 \\
 & 2 & $\mu$ 12, $\sigma_y$ 2, $\eta_p$ 4 & $\mu$ 36, $\sigma_y$ 6, $\eta_p$ 12 & 1.90 \\
\midrule
Elastic--plastic collision & 0 & $\mu$ 58.2, $\lambda$ 188 & $\mu$ 43.7, $\lambda$ 141 & 0.08 \\
 & 1 & $\mu$ 100, $\lambda$ 150, $\sigma_y$ 10 & $\mu$ 60, $\lambda$ 105, $\sigma_y$ 3 & 0.40 \\
\midrule
Elastic cube into water & 0 & $\mu$ 12.7, $\lambda$ 12.7 & $\mu$ 6.36, $\lambda$ 8.9 & 0.51 \\
 & 1 & $\eta$ 0, $\lambda$ 68.8 & $\eta$ 250, $\lambda$ 55.1 & 1.18 \\
\bottomrule
\end{tabular}
\end{adjustbox}
\end{table*}

\subsection{Reference Material Bank}
\label{app:bank}
Table~\ref{tab:app_bank} lists the 200 bank instances, 40 per family, all with density $1000\,\mathrm{kg/m^3}$. The bank is the reference set that defines the on- and off-bank variants of \benchname{}. It is also the training set of our earlier model of \supp\ref{app:pretraining}, and the model of this paper is not trained on it. The off-bank phases of Table~\ref{tab:hesiv_bench_phases} use parameters absent from the bank. Seven of the 25 off-bank phases have at least one parameter outside the ranges of Table~\ref{tab:app_bank}: plasticine phases 2--4, sand phase 0, non-Newtonian phases 1 and 2, and the elastic cube of the pool scene. These counts are relative to the bank's ranges, and \supp\ref{app:dataset_protocol} gives the counts relative to the training sampler of our model.

\begin{table*}[t]
\centering\footnotesize
\setlength{\tabcolsep}{0.4em}
\caption{\textbf{Reference material bank.} Laws with the number of instances, and parameter ranges over the 40 instances of each family. Moduli and yield stress in kPa, viscosities in Pa\,s. The sand friction coefficients correspond to friction angles of $5.2^\circ$--$34.7^\circ$.}
\label{tab:app_bank}
\begin{adjustbox}{max width=\linewidth}
\begin{tabular}{@{}llrrl@{}}
\toprule
Family & Laws (instances) & $\mu$ & $\lambda$ & Other \\
\midrule
Elastic & neo-Hookean (22), fixed corotated (9), Hencky (9) & 6.87--575 & 10.9--1810 & -- \\
Newtonian & pressure: power (12), NCLaw (10), logarithmic (9), linear (9) & -- & 5.35--228 & $\eta$ 0--548 \\
Plasticine & Hencky, von Mises (40) & 41.6--152 & 62.2--232 & $\sigma_y$ 2.81--48.8 \\
Non-Newtonian & Hencky, viscoplastic von Mises (40) & 2.01--17.3 & 40.2--154 & $\sigma_y$ 0.239--2.88, $\eta_p$ 0.301--5.59 \\
Sand & Hencky, Drucker--Prager (40) & 24.0--856 & 10.5--1250 & $\alpha$ 0.0511--0.382 \\
\bottomrule
\end{tabular}
\end{adjustbox}
\end{table*}

\subsection{Initial States and Evaluation}
\label{app:initial_states}
\minisection{Initial states.}
The on- and off-bank variants of a scene start from the same particle positions and velocities. Each body starts with a uniform velocity, listed in Table~\ref{tab:app_init_vel}. In the collision scene the two slabs move toward each other, and in the pool scene the water is at rest.

\begin{table}[t]
\centering\footnotesize
\setlength{\tabcolsep}{0.35em}
\caption{\textbf{Initial velocities on \benchname{}} (m/s), per body.}
\label{tab:app_init_vel}
\begin{tabular}{@{}lc@{}}
\toprule
Scene & Initial velocity \\
\midrule
Elastic & (0.12, $-$0.30, 0) \\
Plasticine & (0.45, $-$0.15, 0) \\
Sand & (0.35, $-$0.25, 0) \\
Newt. & (0.20, 0, 0) \\
Non-Newt. & ($-$0.35, $-$0.40, 0) \\
El.--Pl. & ($\pm$0.50, $-$0.20, 0) \\
El.--Water & cube (0, $-$1.50, 0), water 0 \\
Composite 1 & (0.12, $-$0.30, 0) \\
Composite 2 & (0.12, $-$1.00, 0) \\
\bottomrule
\end{tabular}
\end{table}

\minisection{Evaluation.}
Chamfer distance is computed over all ground-truth particles and all simulated particles at each saved frame, as the mean of the two directed mean squared nearest-neighbor distances, and reported in $10^3\,\mathrm{mm}^2$. Segment values average the per-frame Chamfer distances over frames 1--19 for the observed segment and over frames 20--29 for the future one. PSNR and SSIM compare each method's rendering with the released rendering of the same frame and camera at its native $800\times800$ pixels, whose color is kept inside the released ground-truth foreground mask and set to black outside it, while the method renders over a black background without any mask. PSNR is computed per image, SSIM uses an $11\times11$ Gaussian window with standard deviation 1.5, and both are averaged over the 11 cameras and over frames 1--19 or 20--29. Reconstructed particles do not correspond one-to-one to the ground-truth particles, so we report no indexed position errors.

\minisection{Particle density.}
The released scenes are sparse, with about 0.5 simulation particles per grid cell, and every method is scored against this sparse ground truth.

\section{Baseline Settings}
\label{app:pv_provenance}
This section gives the settings of the baselines we ran on \benchname{}. Table~\ref{tab:app_baseline_runs} lists their code versions, seeds and GPUs. Every fit, ours and the baselines', is a single run, and values quoted from published papers keep their own protocols. Each baseline runs one setup, given below, on every cell. Where an earlier run of the same baseline had the lower observed CD on a cell, that run is kept instead: the on-bank plasticine cell of OmniPhysGS and both El.--Water cells of MOSIV. The CD, image metrics, stability verdict and renders of a cell all come from the same run.

\begin{table}[t]
\centering\footnotesize
\setlength{\tabcolsep}{0.3em}
\caption{\textbf{Baseline runs on \benchname{}.} Code version, seed and GPU of each baseline. --: not recorded.}
\label{tab:app_baseline_runs}
\begin{tabular}{@{}llrl@{}}
\toprule
Baseline & Code & Seed & GPU \\
\midrule
MASIV (official) & upstream f05ff17 & 0 & A100 80GB \\
MASIV port & f05ff17, our simulator & 0 & A800 80GB \\
MOSIV & official release & 0 & A100 / A800 80GB \\
OmniPhysGS & upstream 5ab915b & 0 & A100 / A800 80GB \\
UniPhy & upstream 2bdf7a9e & 42 & A100 80GB \\
\bottomrule
\end{tabular}
\end{table}

\minisection{MASIV.}
MASIV~\citep{zhao2025toward} is the upstream code with its own reconstruction and particle fill. The single-family runs start its constitutive networks from MASIV's pretrained jelly model, as MASIV's PAC-NeRF commands do for every family, with MASIV's PAC-NeRF configuration of the scene's family. It trains its constitutive networks on each scene for its full schedule of 1{,}000 iterations, estimates one initial velocity for the scene with its own velocity stage over the first four frames, is selected by its lowest training loss and is scored on one 30-frame rollout from frame~0. Table~\ref{tab:app_masiv_runs} gives the iterations each run completed. A run that stops on MASIV's own non-finite-gradient check is scored at its lowest-loss iterate among those it completed. On El.--Water, MASIV's own particle fill has about 790{,}000 particles and is not fitted, so these cells are N/A.

\begin{table}[t]
\centering\footnotesize
\caption{\textbf{MASIV runs} of Tables~\ref{tab:hesiv_bench_observable}, \ref{tab:hesiv_bench_future} and~\ref{tab:composite}. Iterations completed of its 1{,}000-iteration schedule, and the iteration of a stop on a non-finite gradient. Refer to \supp\ref{app:composite_v2} for the composite runs.}
\label{tab:app_masiv_runs}
\begin{tabular}{@{}llcc@{}}
\toprule
Variant & Scene & Iterations & Non-finite stop \\
\midrule
On-bank & Elastic & 1{,}000 & -- \\
 & Plasticine & 1{,}000 & -- \\
 & Sand & 548 & 548 \\
 & Newt. & 46 & 46 \\
 & Non-Newt. & 81 & 81 \\
 & El.--Pl. & 245 & 245 \\
 & Composite 1 & 300 & -- \\
 & Composite 2 & 238 & 238 \\
\midrule
Off-bank & Elastic & 1{,}000 & -- \\
 & Plasticine & 1{,}000 & -- \\
 & Sand & 392 & 392 \\
 & Newt. & 46 & 46 \\
 & Non-Newt. & 84 & 84 \\
 & El.--Pl. & 261 & 261 \\
 & Composite 1 & 1{,}000 & -- \\
 & Composite 2 & 1{,}000 & -- \\
\bottomrule
\end{tabular}
\end{table}

\minisection{MASIV port.}
The MASIV port is the same upstream MASIV code with only our simulator and the dataset's boundary conditions swapped in, on its own reconstruction, scored at its own selected iterate. Its stability verdicts use a re-implementation of the same criteria. Tables~\ref{tab:app_masiv_port} and~\ref{tab:app_composite_v2} report it.

\minisection{MOSIV.}
MOSIV~\citep{liu2026mosiv} is given a constitutive family per simulated body, and on the multi-object scenes the objects' ground-truth instance masks. \methodname{} uses neither. All fourteen MOSIV trajectories of Tables~\ref{tab:hesiv_bench_observable} and~\ref{tab:hesiv_bench_future} were run by us with MOSIV's official multi-object pipeline, 300 physics iterations and seed~0, and are scored at MOSIV's own selection, its lowest training loss on the observed frames, on a rollout from frame~0. Each object receives the mean of its declared initial velocity. MOSIV uses its elastic family for both elastic cells, its sand family for both sand cells, its fluid family for both Newtonian cells, and its elastoplastic family for both plasticine cells and both non-Newtonian cells. On both El.--Pl.\ cells it is given the two objects' instance masks, the elastic family for the elastic slab and the elastoplastic family for the plasticine slab. The two El.--Water cells are the earlier runs of the same pipeline, run as one body with the union of the objects' masks, the elastoplastic family and the scene's mean initial velocity, and scored at iterations 69 and 72, the lowest training loss among the iterations completed when they were scored. All MOSIV runs render all 11 views.

\minisection{OmniPhysGS.}
OmniPhysGS~\citep{lin2025omniphysgs} fits the observed frames with a photometric loss in place of score distillation, as in MOSIV's RGB variant of it. It simulates the particles of our volume fill, is fitted on observed frames 0--19 of the rendered videos with its official 10 epochs of 30 updates per stage, over four 5-frame stages, and seed~0, and is scored at its last epoch, OmniPhysGS's own selection, on a 30-frame rollout with the metrics of our other rows. The on-bank plasticine cell is the earlier run on the Gaussian centers, scored at its best checkpoint by the baselines' evaluation script, with CD on 8{,}192-point samples and PSNR and SSIM on the held-out camera.

\minisection{UniPhy.}
UniPhy~\citep{mittal2025uniphy} runs its released UniPhy\_CVPR2025 checkpoint, code version 2bdf7a9e, with its own latent inference and simulator, one latent code per scene, on the sparse ground truth of the 14 trajectories, with the declared initial positions and velocities. The start is screened over its 8 K-means centers by its own observed loss. Inference runs 20 updates, against 2 in the official script, clears the gradients at each update and keeps the update with the lowest observed loss, the screened start included. We use one particle per 2\,cm cell of the initial state, 4\,cm for El.--Water, and score against all ground-truth particles. A rollout stops when a particle exceeds its simulator's CFL velocity limit or a value becomes non-finite, and is scored up to the frame before.

\section{More Quantitative Results}
\label{app:experiments}
\subsection{Results on \benchname{}}
\label{app:more_quant}
Tables~\ref{tab:hesiv_bench_observable} and~\ref{tab:hesiv_bench_future} report CD on \benchname{}. This section adds the frame-0 floor of the reconstructions, the image metrics and the UniPhy comparison.

\minisection{Protocol.}
The metrics are those of \supp\ref{app:initial_states}. Observed CD averages frames 1--19, the frames used for fitting, and future CD the held-out frames 20--29, predicted by continuing each fitted rollout from the initial state without any reset. Frame 0, the reconstructed initial state, is excluded. Future frames are never used for fitting, selection or appearance fitting. Mean is over the seven scenes of a variant, except that MASIV's means cover its six scenes without El.--Water. The screened-start row is the code chosen by the screen on every particle, before any fitting, and the \methodname{} row is the recipe of Sec.~\ref{sec:system_id}, one run per scene. The kept field is the per-particle fit in 12 scenes, the shared code on on-bank elastic and the start on off-bank Newtonian. On El.--Pl.\ the best update of the fit fails the stability check, and the latest earlier update that passes is kept, update 24 on-bank and 25 off-bank. Elastic, plasticine, sand and El.--Pl.\ use reconstructions refilled at 6.25\,mm spacing, and the other scenes the original fill. The appearance is fitted to the observed images and rendered on the simulated particles.

\minisection{Frame-0 floor.}
Table~\ref{tab:app_frame0} gives the frame-0 CD of the reconstructions, which bounds how closely any fit can match. On the three single-material solid scenes, our frame-0 CD is 0.055--0.058 and that of MASIV's own reconstruction 0.056--0.063. The observed CDs of MASIV and of \methodname{} on the elastic and plasticine scenes differ by less than this frame-0 error, with each method fitting its own reconstruction. On the Newtonian and non-Newtonian scenes, which keep the 20\,mm fill of \supp\ref{app:sensitivity}, MASIV's own reconstruction has the lower frame-0 CD.

\begin{table*}[t]
\centering\footnotesize
\setlength{\tabcolsep}{0.35em}
\caption{\textbf{Frame-0 CD of the reconstructions} on \benchname{}, on- / off-bank. Our row is the reconstruction used by \methodname{}, and MASIV's row is its own reconstruction and fill. Bold: better in each column. --: not measured.}
\label{tab:app_frame0}
\begin{tabular}{@{}lccccccc@{}}
\toprule
 & Elastic & Plasticine & Sand & Newt. & Non-Newt. & El.--Pl. & El.--Water \\
\midrule
Ours & \textbf{.058} / \textbf{.058} & \textbf{.056} / \textbf{.056} & \textbf{.055} / \textbf{.055} & .147 / .193 & .183 / .189 & .058 / .056 & .253 / .248 \\
MASIV & .063 / .062 & \textbf{.056} / .057 & .056 / .056 & \textbf{.120} / -- & \textbf{.170} / \textbf{.182} & -- & -- \\
\bottomrule
\end{tabular}
\end{table*}

\minisection{Image metrics.}
Table~\ref{tab:app_hesiv_image} gives the PSNR and SSIM of these fits over all 11 views, except the OmniPhysGS on-bank plasticine cell, which is on the held-out camera. MASIV's image means cover its six scenes per variant. MOSIV, given a constitutive family for each object, has a mean PSNR of 28.65 / 30.84 on the observed frames and 25.23 / 27.09 on the future frames, on- / off-bank, against 29.44 / 31.33 and 25.72 / 28.61 for \methodname{}, and the higher observed SSIM means, 0.970 / 0.977 against 0.967 / 0.975. MASIV has the higher PSNR and SSIM on both elastic scenes, where it also has the lower observed CD.

\begin{table*}[t]
\centering
\footnotesize
\setlength{\tabcolsep}{0.3em}
\caption{\textbf{Image metrics on \benchname{}} for the fits of Tables~\ref{tab:hesiv_bench_observable} and~\ref{tab:hesiv_bench_future}, on the observed frames above and the future frames below. Each baseline cell comes from the run of its CD cell, \supp\ref{app:pv_provenance}. Bold: best; underline: second best, in each column over all rows. N/A: not applicable. --: not run or not evaluated.}
\label{tab:app_hesiv_image}
\vspace{0.4em}
\begin{adjustbox}{max width=\linewidth}
\begin{tabular}{@{}l@{\hspace{3pt}}lYY@{}}
    \toprule
     \multicolumn{2}{c}{} & \multicolumn{8}{c}{On-bank} & \multicolumn{8}{c}{Off-bank} \\
     & Method & Elastic & Plast. & Sand & Newt. & \begin{tabular}[b]{@{}r@{}}Non-\\Newt.\end{tabular} & \begin{tabular}[b]{@{}r@{}}El.--\\Pl.\end{tabular} & \begin{tabular}[b]{@{}r@{}}El.--\\Water\end{tabular} {} & Mean {} & Elastic & Plast. & Sand & Newt. & \begin{tabular}[b]{@{}r@{}}Non-\\Newt.\end{tabular} & \begin{tabular}[b]{@{}r@{}}El.--\\Pl.\end{tabular} & \begin{tabular}[b]{@{}r@{}}El.--\\Water\end{tabular} {} & Mean {} \\
    \midrule
    \multicolumn{2}{@{}l}{\textit{Observed}} \\

 & MOSIV~\cite{liu2026mosiv} & 30.58 & 30.59 & \textbf{30.85} & \underline{25.03} & \textbf{31.61} & \underline{32.40} & \underline{19.51} {} & \underline{28.65} {} & 32.48 & 32.94 & \underline{27.81} & \textbf{28.38} & \textbf{33.64} & \underline{33.32} & \textbf{27.27} {} & \underline{30.84} {} \\
 & OmniPhysGS~\cite{lin2025omniphysgs} & 29.88 & 22.26 & 19.54 & 20.80 & 27.15 & 30.26 & 18.66 {} & 24.08 {} & 28.95 & 30.28 & 25.17 & 21.29 & 26.91 & 28.88 & 19.53 {} & 25.86 {} \\
 & MASIV~\cite{zhao2025toward} & \textbf{37.18} & \textbf{35.23} & 28.28 & 20.00 & 21.63 & 27.72 & N/A {} & 28.34 {} & \textbf{37.66} & \underline{34.65} & 24.68 & 22.87 & 22.87 & 26.59 & N/A {} & 28.22 {} \\
 \rowcolor{Gray}\cellcolor{white}\multirow{-4}{*}{\rotatebox{90}{PSNR~$\uparrow$}} & \methodname{} (ours) & \underline{35.70} & \underline{33.64} & \underline{29.38} & \textbf{25.22} & \underline{27.41} & \textbf{33.16} & \textbf{21.56} {} & \textbf{29.44} {} & \underline{34.58} & \textbf{36.38} & \textbf{28.05} & \underline{28.36} & \underline{31.21} & \textbf{33.61} & \underline{27.15} {} & \textbf{31.33} {} \\
    \midrule
 & MOSIV~\cite{liu2026mosiv} & 0.990 & 0.985 & \textbf{0.982} & \textbf{0.925} & \textbf{0.976} & \textbf{0.989} & \underline{0.942} {} & \textbf{0.970} {} & 0.991 & 0.990 & \underline{0.936} & \textbf{0.974} & \textbf{0.987} & \textbf{0.990} & \textbf{0.973} {} & \textbf{0.977} {} \\
 & OmniPhysGS~\cite{lin2025omniphysgs} & 0.986 & 0.973 & 0.940 & 0.890 & 0.938 & 0.974 & 0.915 {} & 0.945 {} & 0.984 & 0.978 & 0.915 & 0.911 & 0.936 & 0.970 & 0.913 {} & 0.944 {} \\
 & MASIV~\cite{zhao2025toward} & \textbf{0.995} & \textbf{0.993} & \underline{0.978} & 0.880 & 0.934 & \underline{0.978} & N/A {} & 0.960 {} & \textbf{0.995} & \underline{0.992} & 0.919 & 0.941 & 0.947 & \underline{0.977} & N/A {} & 0.962 {} \\
 \rowcolor{Gray}\cellcolor{white}\multirow{-4}{*}{\rotatebox{90}{SSIM~$\uparrow$}} & \methodname{} (ours) & \underline{0.994} & \underline{0.991} & 0.968 & \underline{0.924} & \underline{0.962} & \textbf{0.989} & \textbf{0.943} {} & \underline{0.967} {} & \underline{0.993} & \textbf{0.993} & \textbf{0.937} & \underline{0.971} & \underline{0.981} & \textbf{0.990} & \underline{0.962} {} & \underline{0.975} {} \\
    \midrule
    \multicolumn{2}{@{}l}{\textit{Future}} \\

 & MOSIV~\cite{liu2026mosiv} & \underline{25.84} & \underline{27.59} & \textbf{27.47} & \underline{22.43} & \textbf{30.04} & \underline{27.40} & \underline{15.86} {} & \underline{25.23} {} & 23.79 & 31.96 & \textbf{23.59} & \underline{25.75} & \textbf{32.66} & \underline{29.96} & \underline{21.92} {} & \underline{27.09} {} \\
 & OmniPhysGS~\cite{lin2025omniphysgs} & 22.87 & 18.79 & 17.03 & 17.15 & 21.36 & 24.87 & 13.92 {} & 19.43 {} & 22.17 & 24.49 & 18.81 & 17.11 & 20.62 & 24.02 & 18.58 {} & 20.83 {} \\
 & MASIV~\cite{zhao2025toward} & \textbf{28.06} & 27.07 & \underline{26.90} & 18.46 & 15.12 & 24.30 & N/A {} & 23.32 {} & \textbf{33.71} & \underline{34.32} & 19.98 & 22.49 & 18.48 & 23.26 & N/A {} & 25.37 {} \\
 \rowcolor{Gray}\cellcolor{white}\multirow{-4}{*}{\rotatebox{90}{PSNR~$\uparrow$}} & \methodname{} (ours) & 23.56 & \textbf{30.35} & 26.88 & \textbf{23.59} & \underline{26.54} & \textbf{30.64} & \textbf{18.50} {} & \textbf{25.72} {} & \underline{28.33} & \textbf{35.88} & \underline{22.62} & \textbf{25.80} & \underline{30.81} & \textbf{31.74} & \textbf{25.12} {} & \textbf{28.61} {} \\
    \midrule
 & MOSIV~\cite{liu2026mosiv} & \underline{0.980} & \underline{0.982} & \textbf{0.972} & \underline{0.924} & \textbf{0.968} & \underline{0.979} & \underline{0.911} {} & \textbf{0.959} {} & 0.977 & \underline{0.990} & \textbf{0.900} & \underline{0.962} & \textbf{0.985} & \underline{0.985} & \underline{0.953} {} & \underline{0.964} {} \\
 & OmniPhysGS~\cite{lin2025omniphysgs} & 0.970 & 0.958 & 0.920 & 0.887 & 0.903 & 0.961 & 0.864 {} & 0.923 {} & 0.972 & 0.968 & 0.863 & 0.877 & 0.897 & 0.960 & 0.888 {} & 0.918 {} \\
 & MASIV~\cite{zhao2025toward} & \textbf{0.981} & 0.978 & \underline{0.969} & 0.886 & 0.829 & 0.965 & N/A {} & \underline{0.935} {} & \textbf{0.992} & 0.989 & 0.870 & 0.937 & 0.928 & 0.974 & N/A {} & 0.948 {} \\
 \rowcolor{Gray}\cellcolor{white}\multirow{-4}{*}{\rotatebox{90}{SSIM~$\uparrow$}} & \methodname{} (ours) & 0.972 & \textbf{0.989} & 0.960 & \textbf{0.932} & \underline{0.951} & \textbf{0.984} & \textbf{0.927} {} & \textbf{0.959} {} & \underline{0.987} & \textbf{0.993} & \underline{0.889} & \textbf{0.964} & \underline{0.978} & \textbf{0.989} & \textbf{0.956} {} & \textbf{0.965} {} \\
    \bottomrule
\end{tabular}
\end{adjustbox}
\end{table*}

\minisection{UniPhy.}
Table~\ref{tab:app_uniphy} runs UniPhy~\citep{mittal2025uniphy} with the protocol of \supp\ref{app:pv_provenance} on the 14 \benchname{} trajectories, beside \methodname{} on the same cells. Every UniPhy rollout exceeds its simulator's CFL velocity limit and becomes non-finite between frames 13 and 24, so it has no future CD, and its observed CD is above ours on all 14. The note under the table lists the cells where no K-means center stays finite through the observed frames. The UniPhy means of Table~\ref{tab:hesiv_bench_observable} are over the cells of Table~\ref{tab:app_uniphy}.

\begin{table*}[t]
\centering\footnotesize
\setlength{\tabcolsep}{0.3em}
\caption{\textbf{UniPhy with its official checkpoint}, one latent code per scene, on the 14 \benchname{} trajectories beside \methodname{}. Every UniPhy rollout becomes non-finite between frames 13 and 24 and fails the stability check of \supp\ref{app:stability}. n.f.\ $n$: non-finite from frame $n$.}
\label{tab:app_uniphy}
\begin{tabular}{@{}llcccccc@{}}
\toprule
 & & \multicolumn{3}{c}{UniPhy (official checkpoint)} & \multicolumn{3}{c}{\methodname{}} \\
\cmidrule(lr){3-5}\cmidrule(l){6-8}
 & Scene & obs. & fut. & stability & obs. & fut. & stability \\
\midrule
On-bank & Elastic & 4.213 & n.f.\ 22 & fails at 19 & 0.073 & 8.778 & passes \\
 & Plasticine & 1.010 & n.f.\ 14 & fails at 9 & 0.078 & 0.100 & passes \\
 & Sand & 18.30 & n.f.\ 16 & fails at 16 & 0.107 & 0.150 & passes \\
 & Newt. & 12.99 & n.f.\ 13 & fails at 13 & 0.217 & 0.120 & passes \\
 & Non-Newt. & 5.333 & n.f.\ 23 & fails at 22 & 0.192 & 0.163 & passes \\
 & El.--Pl. & 5.842 & n.f.\ 20 & fails at 19 & 0.244 & 0.187 & passes \\
 & El.--Water & 0.822 & n.f.\ 22 & fails at 21 & 0.155 & 0.230 & passes \\
\midrule
Off-bank & Elastic & 2.954 & n.f.\ 24 & fails at 17 & 0.084 & 0.458 & passes \\
 & Plasticine & 0.584 & n.f.\ 14 & fails at 9 & 0.079 & 0.094 & passes \\
 & Sand & 21.88 & n.f.\ 16 & fails at 14 & 0.277 & 0.479 & passes \\
 & Newt. & 11.58 & n.f.\ 14 & fails at 14 & 0.233 & 0.238 & passes \\
 & Non-Newt. & 4.179 & n.f.\ 22 & fails at 20 & 0.150 & 0.122 & passes \\
 & El.--Pl. & 6.754 & n.f.\ 24 & fails at 17 & 0.280 & 0.178 & passes \\
 & El.--Water & 1.698 & n.f.\ 22 & fails at 21 & 0.192 & 0.169 & passes \\
\bottomrule
\end{tabular}

\vspace{0.2em}{\footnotesize Observed CD of UniPhy covers frames 1--15 on both sand scenes, 1--13 on both plasticine scenes and off-bank Newtonian, and 1--12 on on-bank Newtonian: no K-means center stays finite through the observed frames, so the center finite longest is used. On on-bank El.--Water no center passed the screen in this run, and center 2, whose rollout stays finite to frame 21, is used.}
\end{table*}

\minisection{On-bank elastic cube.}
This cube decides the on-bank mean future CD of \methodname{}. On it the selection keeps the shared code, which lies near the plasticine medoid it started from, so the field fits the observed frames as a plastic body. The fitted cube stays near its landing pose, with 18\,mm of travel by frame 29 against 226\,mm for the true cube, for a future CD of 8.778. MOSIV, given the elastic family for this cube, predicts its future more closely, with a future CD of 2.101, and OmniPhysGS, whose cube also stops while the true cube bounces, reaches 7.814. MASIV fits the observed frames with a material that leaves the physical range at frame 14, and its future CD is 73.24.

\subsection{Rollout Stability}
\label{app:stability}
Table~\ref{tab:app_stability} applies our stability check over 150 frames, 120 beyond the last ground-truth frame, to the single-family scenes of \benchname{}, five on-bank and five off-bank. A rollout passes if all states are finite, $\det\mF\in[0.1,10]$ for all but 0.1\% of particles in every frame, and the bounding box stays within three times its initial size. The determinant is that of the deformation gradient each simulator stores. For MASIV it is read from the arrays its simulator saves, with the same thresholds, and MOSIV's fluid stores only $J=\det\mF$, so the check reads $J$. The scenes use the sparse ground truth, with frames 0--19 observed, 20--29 held out and 30--149 without ground truth.

Our kept field passes the rule on all ten, and no particle of our fields leaves $[0.1,10]$ in any frame. On the ten single-family scenes and on both composite bodies of \supp\ref{app:composite_v2}, the best update of every shared-code and per-particle fit passes the check, and the selection of \supp\ref{app:initialization} changes the kept update only on the El.--Pl.\ collision.
The MASIV rollouts are the upstream code's fits of Table~\ref{tab:hesiv_bench_observable}. On-bank, MASIV fails the rule on all five scenes within the observed frames, at frames 8 to 18. Off-bank, it fails the rule on sand and Newtonian at frame 9 and on non-Newtonian at frame 13, inside the data frames, and on elastic at frame 37. Its plasticine passes. Its El.--Pl.\ runs, which the table omits, fail it inside the data frames too, at frame 13 on both variants. MOSIV's rollouts pass on all ten single-family scenes. Both of its El.--Pl.\ rollouts first fail it at frame~8, the collision. On-bank, up to 6.5\% of particles are out of range, and the rollout is back within it by frame~10.

\begin{table*}[t]
\centering
\footnotesize
\setlength{\tabcolsep}{0.3em}
\caption{\textbf{Stability check over 150 frames} on the single-family \benchname{} scenes. Every kept field of \methodname{} passes, and MASIV fails on nine of the ten trajectories, on eight of them within the observed frames. MOSIV, given an analytic family per object, passes on all ten. MASIV: the first frame failing the rule and the share of particles with $\det\mF\notin[0.1,10]$ at frame 29. MOSIV: the first frame failing the rule, the share of particles with $\det\mF\notin[0.1,10]$ at frame 29 and its largest bounding-box ratio to frame 0 over the 150 frames. \methodname{}: the kept field, its range of $\det\mF$ over all particles and all 150 frames, and its largest bounding-box ratio to frame 0.}
\label{tab:app_stability}
\begin{tabular}{@{}llcc@{\hspace{1.4em}}ccc@{\hspace{1.4em}}cccc@{}}
\toprule
 & & \multicolumn{2}{c}{MASIV} & \multicolumn{3}{c}{MOSIV} & \multicolumn{4}{c}{\methodname{}} \\
\cmidrule(lr){3-4}\cmidrule(lr){5-7}\cmidrule(l){8-11}
 & Scene & fails at & $\det\mF$ out, f29 & fails at & $\det\mF$ out, f29 & max.\ box & field & $\det\mF$ range & max.\ box & passes \\
\midrule
On-bank & Elastic & 14 & 100.0\% & passes & 0.0\% & 1.21 & shared & 0.63--1.05 & 1.67 & yes \\
 & Plasticine & 18 & 51.8\% & passes & 0.0\% & 1.13 & per-particle & 0.77--1.18 & 1.11 & yes \\
 & Sand & 8 & 5.1\% & passes & 0.0\% & 1.75 & per-particle & 0.39--1.01 & 1.70 & yes \\
 & Newt. & 8 & 12.6\% & passes & 0.0\% & 1.77 & per-particle & 0.90--1.06 & 1.77 & yes \\
 & Non-Newt. & 12 & 99.8\% & passes & 0.0\% & 1.79 & per-particle & 0.65--1.01 & 1.70 & yes \\
\midrule
Off-bank & Elastic & 37 & 0.0\% & passes & 0.0\% & 1.21 & per-particle & 0.58--1.16 & 1.32 & yes \\
 & Plasticine & passes & 0.0\% & passes & 0.0\% & 1.26 & per-particle & 0.36--1.30 & 1.24 & yes \\
 & Sand & 9 & 1.1\% & passes & 0.0\% & 2.29 & per-particle & 0.33--1.31 & 2.13 & yes \\
 & Newt. & 9 & 5.2\% & passes & 0.0\% & 1.70 & start & 0.89--1.00 & 1.52 & yes \\
 & Non-Newt. & 13 & 4.3\% & passes & 0.0\% & 1.47 & per-particle & 0.57--1.20 & 1.45 & yes \\
\bottomrule
\end{tabular}
\end{table*}

\minisection{Why MASIV's state leaves the physical range.}
Training MASIV's NCLaw networks freely by backpropagation through the rollout fits the observed motion but not a physical material. On \benchname{}, more than 0.1\% of the particles behind MASIV's rollouts leave $\det\mF\in[0.1,10]$ in nine of the ten single-family trajectories: in all six whose training stopped on a non-finite gradient and in three of the four completed fits. Eight of the nine leave it within the observed frames. Both El.--Pl.\ runs, which also stopped on a non-finite gradient, fail the check within the observed frames, at frame 13. The ground truth and our fields never leave the range. Among the single-family trajectories, MASIV has the lower observed CD on the two elastic scenes and on-bank plasticine, by less than the frame-0 error of Table~\ref{tab:app_frame0}, and the lower future CD only where the failure comes last or never: off-bank elastic, which fails at frame 37, and off-bank plasticine, which passes.

Splitting $\log\det\mF$ of each substep exactly into the grid update, the singular-value clamp and the plasticity network, in MASIV runs with a budget of 300 iterations on four on-bank scenes, shows the network changing the stored volume. On on-bank elastic, which such a run fits to an observed CD of 0.075 in 100 iterations and whose material has no plastic flow, the network has removed 11\% of the stored volume of the median particle by the last observed frame and 30\% by frame 29. On on-bank sand it has multiplied the stored volume by 6.0 while the motion packs the median particle to 0.16 of its volume, so $\det\mF$ still reads 0.99. The collapsed tails of on-bank elastic and plasticine come from the network alone, with the clamp lifting them back at each substep. On the first composite scene off-bank, where MASIV's state stays in range, the stored volume of the elastic material stays near 1 only because two large changes cancel: by frame 29 the grid update has multiplied it by 0.74 and the plasticity network by 1.33.

MASIV's pretrained start is physical: at iteration 1 its networks change the stored volume of the median particle by at most 4\% by the last observed frame, and every particle stays in range. Free fitting moves it away. On on-bank elastic, the observed CD falls from 0.25 to 0.075 over 100 iterations while the share of particles outside the range rises from 0 to 0.4\% at the last observed frame and 13\% ten frames later. In these runs, off-bank elastic and plasticine stay in range at every checkpoint, though on off-bank elastic the network still removes 8\% of the stored volume by frame 19. The collapse does not come from the reconstruction: started from the ground-truth frame-0 particles with the same material and velocity, MASIV's simulator leaves the range at frames 7--11 on the four other on-bank families and at frame 45 on elastic. MASIV's selection by training loss does not detect it either. On PAC-NeRF elastic, case 0, MASIV's training on our reconstruction keeps lowering its loss and observed CD from iteration 300 to 1{,}000 while the material swells. The median volume ratio is 1.21, the largest ratio, at frame 13, grows from 1.2 to 154, and frames 14--15 overflow from about iteration 600. We instead freeze the pretrained constitutive model and fit only the codes, so a scene selects among responses learned from simulated materials.

\minisection{MASIV with our simulator.}
Swapping our simulator and the dataset's boundary conditions into MASIV does not remove the failure. Table~\ref{tab:app_masiv_port} runs the MASIV port of \supp\ref{app:pv_provenance} for 300 iterations on the on-bank elastic cube and plasticine block. The port fails the stability check from frame 17 on plasticine, inside the observed frames, and from frame 21 on elastic. With this state it fits the observed frames better than the official run and \methodname{}. On the plasticine block its future CD is 2.329 against our 0.100. On the elastic cube, the port's plasticine-family run stays in range through the observed frames and leaves it at frame 21, and its future CD of 0.416 is below ours, as is that of the official run at iteration 100, 0.746. The official 1{,}000-iteration run of Table~\ref{tab:hesiv_bench_future} reaches 73.24.

\begin{table*}[t]
\centering\footnotesize
\setlength{\tabcolsep}{0.35em}
\caption{\textbf{MASIV port on two on-bank \benchname{} scenes}, beside official MASIV runs with the same 300-iteration budget and \methodname{}. With our simulator swapped in, MASIV still fails the stability check of \supp\ref{app:stability} on both scenes. Bold: best; underline: second best, in each column over all rows. it.: iteration scored. --: not evaluated.}
\label{tab:app_masiv_port}
\begin{tabular}{@{}llccc@{}}
\toprule
Scene & Method & CD obs.\ / fut. & PSNR obs.\ / fut. & stability \\
\midrule
Elastic & MASIV (official), it.\ 100 & 0.075 / \underline{0.746} & -- & fails at 19 \\
 & MASIV port, it.\ 297 & \textbf{0.071} / \textbf{0.416} & \textbf{36.39} / \textbf{28.63} & fails at 21 \\
 & \methodname{} & \underline{0.073} / 8.778 & 35.70 / 23.56 & passes \\
\midrule
Plasticine & MASIV (official), it.\ 300 & 0.081 / \underline{0.171} & 32.90 / \underline{28.56} & fails at 11 \\
 & MASIV port, it.\ 256 & \textbf{0.073} / 2.329 & \textbf{33.67} / 24.01 & fails at 17 \\
 & \methodname{} & \underline{0.078} / \textbf{0.100} & \underline{33.64} / \textbf{30.35} & passes \\
\bottomrule
\end{tabular}
\end{table*}

\minisection{Freezing the return.}
In the elastic--plastic collision, the elastic block of our kept fields topples after frame 29, from about frame 75 off-bank and frame 100 on-bank, while the analytic material keeps it standing. The test uses the last updates of both fits, which also topple as saved. Freezing their return after the last data frame, with codes, stress, contact and time step unchanged, keeps the block standing to frame 149, and the frozen and saved rollouts agree exactly through the data.

\subsection{Composite Bodies}
\label{app:composite_v2}
Table~\ref{tab:composite} reports two composite scenes. This section gives their settings and the full results of the second scene, in Table~\ref{tab:app_composite_v2}.

\minisection{Scenes.}
Both scenes launch a body that is half elastic and half plastic onto the floor, in on- and off-bank versions with 20 observed and 10 held-out frames, fitted from rendered video. Table~\ref{tab:app_init_vel} lists their initial velocities. The first scene has 1{,}000 ground-truth particles. In the second, both halves respond more than in the first: the same elastic--plastic body, subdivided into 27{,}000 particles, is tilted by $15^\circ$ so that the plastic corner lands first, and dropped from 0.30\,m at 1.0\,m/s.

\minisection{Protocol.}
On both scenes, frames 0--19 are observed and 20--29 held out. CD is over all ground-truth particles, on frames 1--19 and 20--29, and PSNR and SSIM are over all 11 views, for every row. Every reported row is one run, and all rows are scored by the same evaluation. MASIV~\citep{zhao2025toward} is the upstream code with its own reconstruction. MASIV starts its constitutive networks from a pretrained model of one material family. On the second scene both families present, elastic and plasticine, were run, and the row is the run whose training completed, or the one with the lower training loss when neither did, scored at its own selected iterate. On-bank, training stopped on a non-finite gradient in both families, at iteration 238 in the reported run. On the first scene MASIV is started from its pretrained elastic-family model and scored at its own selected iterate, on-bank after 300 of its 1{,}000 iterations and off-bank after its full 1{,}000-iteration run. The MASIV port of \supp\ref{app:pv_provenance} is scored at its own selected iterate, the elastic family at iteration 787 of 1{,}000 on-bank and the plasticine family at iteration 592 off-bank. MOSIV~\citep{liu2026mosiv} is its official multi-object pipeline with the elastoplastic family and one instance mask. \methodname{} is the field kept by the observed shape term, the shared code on the first scene on-bank and per-particle codes on the other three cells. Its screened start, the code chosen by the screen on every particle before any fitting, is scored in CD only.

\minisection{Results.}
MASIV has the lowest CD in all but one CD cell of Table~\ref{tab:composite}, with a state that leaves the physical range in three of its four runs. On the second scene its rollout fails our stability check of \supp\ref{app:stability} inside the observed frames on both variants. On-bank, where its training stopped on a non-finite gradient, it fails at frame 18, its bounding box exceeds three times its initial size from frame 22, and its future CD is five times ours. Off-bank it fails at frame 9 and its bounding box exceeds three times its initial size from frame 45, and with this state it fits the 30 frames best. The MASIV port fails the check at frame 10 on both variants. With this state it fits the on-bank observed frames best of all rows, at 0.050, and the off-bank frames better than ours, at 0.092 / 0.040 against 0.289 / 0.332. On the first scene, MASIV's on-bank rollout leaves the range of the check at frame 21, two frames after the observed ones, with 0.03\% of its particles outside at frame 19 and 5.4\% at frame 29. Off-bank its state stays in range, and there the stored volume of its elastic material stays near 1 only because two large changes cancel, as \supp\ref{app:stability} shows. On the composites, MASIV's plasticity network changes the median particle's stored volume by 4 to 33\% by frame 19, while the grid update changes it about as much the other way, so the stored state looks normal while the two cancel. The collapsed particles are driven down by the network on the second composite scene and by the grid update on the first scene on-bank. On every composite cell of both scenes, our kept fields keep $\det\mF$ within 0.55 to 1.30 over all 150 frames, and on the second scene our field and MOSIV pass the check to frame 149.

MOSIV is given the elastoplastic family for the body, and \methodname{} no family. MOSIV has a lower CD than ours on the on-bank observed frames of the second scene and on the on-bank future of the first scene. In the other CD cells of Table~\ref{tab:composite} our CD is below MOSIV's, and our per-particle field has the best on-bank future CD on the second scene.

\begin{table*}[t]
\centering
\footnotesize
\setlength{\tabcolsep}{0.3em}
\caption{\textbf{Second composite scene}, a tilted impact with 27{,}000 ground-truth particles. Both MASIV variants fail the stability check of \supp\ref{app:stability} inside the observed frames, while MOSIV and \methodname{} pass it. Bold: best; underline: second best, in each column over all rows. MASIV port: MASIV with our simulator. --: not evaluated.}
\label{tab:app_composite_v2}
\begin{tabular}{@{}llcccc@{}}
\toprule
 & & CD obs.\ / fut. & PSNR obs.\ / fut. & SSIM obs.\ / fut. & stability \\
\midrule
On-bank & MASIV & \underline{0.076} / 0.349 & \underline{35.56} / \underline{34.14} & \textbf{0.991} / 0.985 & fails at 18 \\
 & MASIV port & \textbf{0.050} / 0.263 & \textbf{36.30} / 31.76 & \textbf{0.991} / 0.982 & fails at 10 \\
 & MOSIV & 0.125 / \underline{0.145} & 34.19 / 33.51 & 0.989 / \underline{0.988} & passes \\
 & \methodname{} & 0.138 / \textbf{0.066} & 34.69 / \textbf{34.35} & \underline{0.990} / \textbf{0.989} & passes \\
\midrule
Off-bank & MASIV & \textbf{0.083} / \textbf{0.036} & \textbf{37.20} / \textbf{36.98} & \textbf{0.989} / \textbf{0.989} & fails at 9 \\
 & MASIV port & \underline{0.092} / \underline{0.040} & \underline{36.80} / \underline{36.45} & \textbf{0.989} / \underline{0.988} & fails at 10 \\
 & MOSIV & 0.405 / 0.573 & 32.09 / 30.60 & 0.984 / 0.981 & passes \\
 & \methodname{}, screened start & 0.568 / 0.717 & -- & -- & -- \\
 & \methodname{} & 0.289 / 0.332 & 33.91 / 34.80 & \underline{0.986} / 0.987 & passes \\
\bottomrule
\end{tabular}
\end{table*}

\minisection{Figures 1 and 2.}
Fig.~\ref{fig:teaser} shows the on-bank El.--Pl.\ collision, with frames 0--19 observed. The data are on the left. Our particles from the same camera are on the right, as a shaded surface, and in the center, as a fixed random subset of 4{,}000 particles. The colors show shifts of the fitted codes $\vz(i)$ from the screened start $\vz_0$ along their first principal axis. Row~B of Fig.~\ref{fig:overview} shows the on-bank version of the second composite scene from dataset camera~0.

\subsection{Public Benchmarks}
\label{app:sg_real}
\begin{table}[t]
\centering
\footnotesize
\setlength{\tabcolsep}{0.4em}
\caption{\textbf{Observable state simulation on Spring-Gaus Real captures.} PSNR and SSIM on the observed frames, since the captures provide no ground-truth particles. \methodname{} fits only the codes of one frozen model, without training on the capture, and its mean PSNR is 1.49\,dB below that of MASIV, which trains its constitutive networks on each capture. Baselines are quoted from MASIV~\citep{zhao2025toward}. Bold: best; underline: second best, in each column over all rows. Our dog field starts from a screen of 256 medoids of the same 4{,}096 trained material codes, with the same observation-only shape term and stability gate, which reproduces the capture's rebound, and takes one shared-code update.}
\label{tab:sg_real_observable}
\vspace{0.4em}
\adjustbox{max width=\linewidth}{
\begin{tabular}{@{}llrrrrra@{}}
\toprule
    & Method & Bun & Burger & Dog & Pig & Potato & Mean \\
    \midrule
    & Spring-Gaus~\cite{zhong2024reconstruction} & 30.69 & 34.01 & 32.10 & 34.97 & 32.72 & 32.90 \\
    & NeuMA~\cite{cao2024neuma} & 31.27 & 23.78 & 25.61 & 25.40 & -- & 26.51 \\
    & GIC~\cite{cai2024gic} & 34.68 & \underline{40.45} & 37.17 & 38.32 & 39.95 & 38.11 \\
    & MASIV~\cite{zhao2025toward} & \textbf{40.26} &\textbf{42.12} & \underline{38.97} & \textbf{40.84} & \textbf{43.40} & \textbf{41.12} \\
    \rowcolor{Gray}\cellcolor{white}\multirow{-5}{*}{\rotatebox{90}{PSNR~$\uparrow$}} & \methodname{} (ours) & \underline{38.61} & 39.40 & \textbf{39.86} & \underline{39.97} & \underline{40.30} & \underline{39.63} \\
    \midrule
    & Spring-Gaus~\cite{zhong2024reconstruction} & 0.992 & \underline{0.994} & 0.994 & 0.996 & 0.992 & 0.994 \\
    & NeuMA~\cite{cao2024neuma} & 0.994 & 0.993 & 0.995 & 0.995 & -- & 0.994 \\
    & GIC~\cite{cai2024gic} & 0.995 & \textbf{0.997} & \underline{0.997} & \underline{0.997} & 0.996 & \underline{0.996} \\
    & MASIV~\cite{zhao2025toward} & \textbf{0.998} & \textbf{0.997} & \underline{0.997} & \textbf{0.998} & \textbf{0.998} & \textbf{0.997} \\
    \rowcolor{Gray}\cellcolor{white}\multirow{-5}{*}{\rotatebox{90}{SSIM~$\uparrow$}} & \methodname{} (ours) & \underline{0.997} & \textbf{0.997} & \textbf{0.998} & \textbf{0.998} & \underline{0.997} & \textbf{0.997} \\
\bottomrule
\end{tabular}}
\vspace{-1.4em}
\end{table}

\begin{table*}[t]
\centering
\footnotesize
\setlength{\tabcolsep}{0.4em}
\caption{\textbf{Future state simulation on Spring-Gaus Synthetic.} GIC fits the parameters of its elastic model, chosen from the annotated material type, and MASIV trains its constitutive networks on each object, whereas \methodname{} fits only the codes of one frozen model. Baselines are quoted from MASIV~\citep{zhao2025toward}. Bold: best; underline: second best, in each column over all rows.}
\label{tab:spring_gaus_future}
\vspace{0.4em}
\adjustbox{max width=\linewidth}{
\begin{tabular}{@{}llrrrrrrra@{}}
\toprule
    & Method & Torus & Cross & Cream & Apple & Paste & Chess & Banana & Mean \\
    \midrule
    & PAC-NeRF~\cite{li2023pac}  & 2.47 & 3.87 & 2.21 & 4.69 & 37.70 & 8.20 & 66.43 & 17.94 \\
    & Spring-Gaus~\cite{zhong2024reconstruction}  & 2.38 & 1.57 & 2.22 & 1.87 & 7.03 & 2.59 & 18.48 & 5.16 \\
    & NeuMA~\cite{cao2024neuma} & 1.17 & \underline{0.40} & 1147.4 & \textbf{0.05} & 44.26 & \textbf{0.33} & 0.30 & 170.56 \\
    & GIC~\cite{cai2024gic} & \underline{0.75} & 1.09 & \textbf{0.94} & \underline{0.22} & \underline{2.79} & \underline{0.77} & \textbf{0.12} & \textbf{0.95} \\
    & MASIV~\cite{zhao2025toward} & \textbf{0.16} & \textbf{0.38} & \underline{1.51} & 2.64 & \textbf{1.75} & 1.70 & \underline{0.24} & \underline{1.20} \\
    \rowcolor{Gray}\cellcolor{white}\multirow{-5}{*}{\rotatebox{90}{CD~$\downarrow$}} & \methodname{} (ours)  & 0.80 & 0.99 & 2.11 & 0.32 & 4.07 & \textbf{0.33} & 2.97 & 1.66 \\
    \midrule
    & PAC-NeRF~\cite{li2023pac}  & 17.46 & 14.15 & 15.37 & 19.94 & 12.32 & 15.08 & 16.04 & 15.77 \\
    & Spring-Gaus~\cite{zhong2024reconstruction}  & 16.83 & 16.93 & 15.42 & 21.55 & 14.71 & 16.08 & 17.89 & 17.06 \\
    & NeuMA~\cite{cao2024neuma} &16.61 & 19.67 &2.32 & \underline{26.25} &13.42 & \textbf{20.85} & 23.16 & 17.47\\
    & GIC~\cite{cai2024gic}  & \underline{20.24} & \underline{30.51} & \textbf{19.15} & \textbf{26.89} & \textbf{16.31} & 18.44 & \textbf{29.29} & \textbf{22.98} \\
    & MASIV~\cite{zhao2025toward} & \textbf{22.42} & \textbf{33.73} & \underline{16.45} & 21.19 & \underline{15.73} & 17.28 & \underline{26.56} & \underline{21.91} \\
    \rowcolor{Gray}\cellcolor{white}\multirow{-5}{*}{\rotatebox{90}{PSNR~$\uparrow$}} & \methodname{} (ours)  & 17.40 & 17.49 & 15.21 & 24.51 & 15.24 & \underline{18.97} & 20.95 & 18.54 \\
    \midrule
    & PAC-NeRF~\cite{li2023pac}  & 0.919 & 0.906 & 0.858 & 0.878 & 0.819 & 0.848 & 0.886 & 0.870 \\
    & Spring-Gaus~\cite{zhong2024reconstruction}  & 0.919 & 0.940 & 0.862 & 0.902 & 0.872 & 0.881 & 0.904 & 0.897 \\
    & NeuMA~\cite{cao2024neuma} & \underline{0.942} & 0.948 & \underline{0.889} & \textbf{0.964} & 0.889 & \textbf{0.933} & \underline{0.964} & \textbf{0.933} \\
    & GIC~\cite{cai2024gic}  & \underline{0.942} & 0.939 & \textbf{0.909} & \underline{0.948} & \textbf{0.894} & 0.912 & \underline{0.964} & \underline{0.930} \\
    & MASIV~\cite{zhao2025toward} & \textbf{0.955} & \textbf{0.967} & 0.852 & 0.898 & \underline{0.891} & 0.878 & \textbf{0.965} & 0.915 \\
    \rowcolor{Gray}\cellcolor{white}\multirow{-5}{*}{\rotatebox{90}{SSIM~$\uparrow$}} & \methodname{} (ours)  & 0.921 & \underline{0.953} & 0.885 & 0.943 & 0.878 & \underline{0.919} & 0.945 & 0.921 \\
\bottomrule
\end{tabular}}
\vspace{-1.4em}
\end{table*}

PAC-NeRF and Spring-Gaus provide the public benchmark scenes described in Sec.~\ref{sec:exp_settings}. Tables~\ref{tab:sg_real_observable} and~\ref{tab:spring_gaus_future} complete the results of Table~\ref{tab:observable}, and the paragraphs after them give the evaluation details. All baseline numbers of Tables~\ref{tab:observable}, \ref{tab:sg_real_observable} and~\ref{tab:spring_gaus_future} are taken from MASIV~\citep{zhao2025toward}, Tables~1--3.

\minisection{Spring-Gaus real captures.}
The five real Spring-Gaus captures do not provide ground-truth particle trajectories, so Table~\ref{tab:sg_real_observable} reports image metrics on the observed frames rather than ground-truth geometric errors. MASIV trains its constitutive networks on each capture, whereas \methodname{} fits only the codes of one frozen model, and MASIV has the higher mean PSNR, 41.12 against 39.63\,dB. The mean SSIM is 0.997 for both.

\minisection{Spring-Gaus synthetic.}
All seven synthetic objects are elastic. GIC is given the object's material type, elastic here, and fits the parameters of its elastic model~\citep{cai2024gic}, and MASIV trains its constitutive networks on each object. Both have lower mean observed and future CD than \methodname{}, which fits only the codes of one frozen model, and GIC has the lowest mean future CD and the highest mean future PSNR of Table~\ref{tab:spring_gaus_future}.

\minisection{PAC-NeRF.}
The benchmark of \citet{li2023pac} contains 45 synthetic sequences, ten each of Newtonian fluid, non-Newtonian fluid, elastic and plasticine objects and five of sand, each rendered from 11 fixed calibrated cameras with ground-truth particles from the generating MLS-MPM simulation. We use 14 frames, $t=0$--13, at 24\,Hz, spanning 0.54\,s under gravity. As in MASIV, objects are reconstructed inside a $1.0\times0.9\times1.0$\,m region over a 4\,m box with a sticky ground plane at $y=0$ and 200 substeps per frame. We simulate on MASIV's $128^3$ grid with 3.125\,cm spacing. We fit on frames 0--13 and report the Chamfer distance over them in Table~\ref{tab:observable}, the protocol of MASIV Table~1. We run the recipe of Sec.~\ref{sec:system_id} once per sequence, and the per-particle field is kept on all 45 sequences. The material family is part of the benchmark annotation. PAC-NeRF and GIC use it to select their constitutive model, whereas \methodname{} does not receive it. At frame 0, before any fitting, our reconstruction already scores 0.17--0.18, about what two samples of the ground truth score against each other, and our family means lie 0.01--0.05 above it.

\minisection{Spring-Gaus.}
The synthetic subset of \citet{zhong2024reconstruction} has seven elastic objects, torus, cross, cream, apple, paste, chess and banana, observed by 10 cameras. Each sequence is 30 frames at $33.3$\,Hz, a frame interval of $0.03$\,s, of which the first 20 are observed and the last 10 are held out for the future-prediction table, following MASIV. Objects are reconstructed inside declared regions of 0.2--0.7\,m per side and simulated on a $128^3$ grid over a 4\,m box with cells of 3.125\,cm, and the real captures with cells of 1.5625\,cm, with a no-slip ground plane and again 200 substeps per frame. The plane height and this sticking contact match the authors' fitting configuration and MASIV's. The contact frame is the first observed frame in which the lowest 1\% of the reconstruction's volume points is at most one grid cell above the ground, or at most 1.5 cells and lower than in the frames before and after, a local minimum of a rebound. The five real captures are fitted at $1600\times900$, MASIV's loader resolution.

\minisection{Initial velocity.}
Neither public benchmark declares the initial velocity, so it is estimated from the first four observed frames as in \supp\ref{app:method_details}. A gate checks the estimate against the reconstruction it should follow. If the estimate and a free-flight fit to the centroid of the reconstruction's volume points over the same four frames move the body more than half a grid cell apart by the end of that window, the centroid velocity is used. The gate fires on 2 of the 12 Spring-Gaus scenes, chess and banana. The contact rule above and this gate are label-free and apply to every scene.

\minisection{Metrics.}
All baseline Chamfer distances on the public benchmarks are copied from MASIV, whose Chamfer distance is the \emph{sum} of the two directed mean squared nearest-neighbor distances. Our Chamfer distance elsewhere in this paper is their \emph{mean}, defined in \supp\ref{app:initial_states}, half of MASIV's value for the same point sets. Our PAC-NeRF row of Table~\ref{tab:observable} is computed as in MASIV's evaluation script: at most 8,192 points sampled without replacement per frame on each side, the sum of the two directed mean squared nearest-neighbor distances between simulated and ground-truth particles, averaged over frames 0--13 with frame 0 included, so it is comparable to the baselines. Our Spring-Gaus Synthetic rows of Tables~\ref{tab:observable} and~\ref{tab:spring_gaus_future} are computed the same way over frames 0--19 and 20--29. In all cases values are averaged over the frames of the window, in $10^3\,\mathrm{mm}^2$. The frame-0 value contains only the reconstruction error and is therefore a floor shared by all methods that fit the same reconstruction. PSNR and SSIM are computed on the held-out views against the rendered ground truth, and on Spring-Gaus Synthetic the image metrics use the MASIV evaluation view.

\subsection{New Initial Velocities}
\label{app:counterfactual}

\begin{figure*}[t]
  \centering
  \includegraphics[width=300pt]{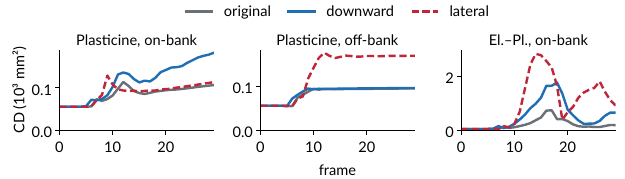}\\[3pt]
  \includegraphics[width=\linewidth]{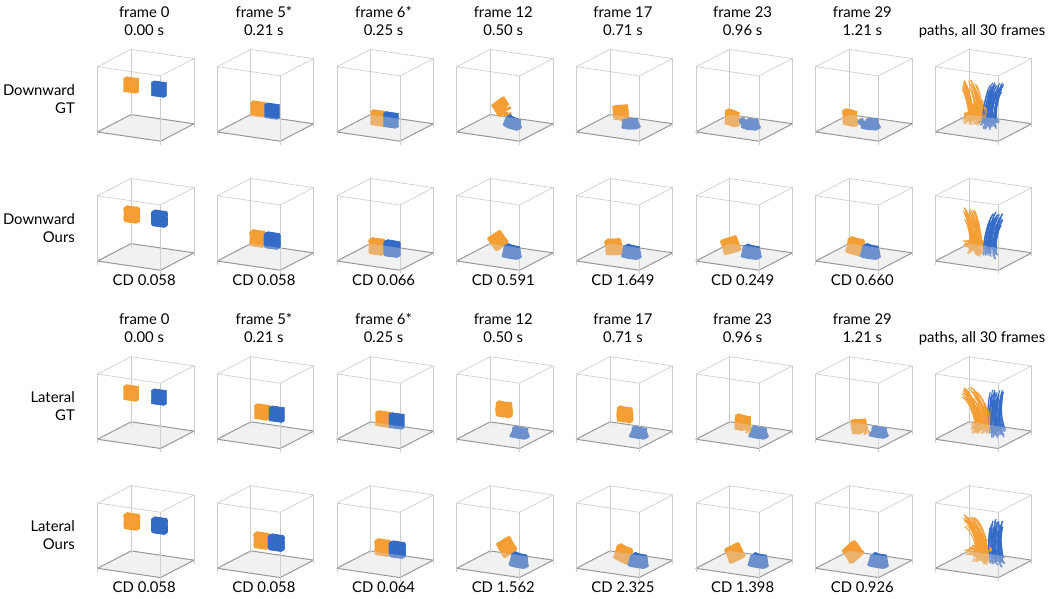}
  \caption{\textbf{New initial velocities without refitting.} On the plasticine blocks the fitted fields carry over to new initial velocities, with CD below 0.19. On the collision the CD rises, as our elastic slab rebounds lower than the ground truth. Top: per-frame CD with downward or lateral velocity added at frame 0, against re-simulated ground truth. Bottom: ground truth and ours on the elastic--plastic collision in the fixed dataset cube for each change, with the CD under each simulated frame. Frames marked * bracket the first contact.}
  \label{fig:novel_qual}
\end{figure*}

Figure~\ref{fig:novel_qual} tests whether fitted material fields remain predictive when the same scene starts differently. We replay the kept code fields of three video fits, the fields scored in Tables~\ref{tab:hesiv_bench_observable} and~\ref{tab:hesiv_bench_future}, with the constitutive model frozen and without refitting, from altered initial velocities. Either a downward velocity of $(0,-0.4,0)$\,m/s or a lateral velocity of $(0.35,0,0)$\,m/s is added to every particle, and the replays are compared with ground truth re-simulated by the analytic laws from the same altered states. No frame of a changed rollout is observed by the fit. In the figure, simulated particles take the color of the nearest ground-truth particle at frame 0, for display only. At the original velocity the replays reproduce the table cells on every frame, and all replays stay finite.

\begin{figure*}[t]
  \centering
  \includegraphics[width=\linewidth]{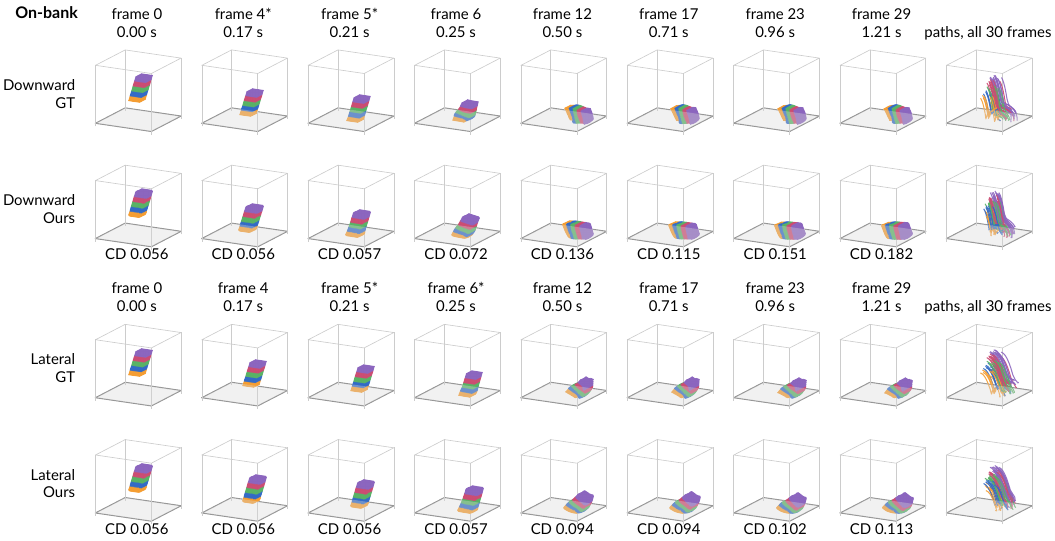}\\[3pt]
  \includegraphics[width=\linewidth]{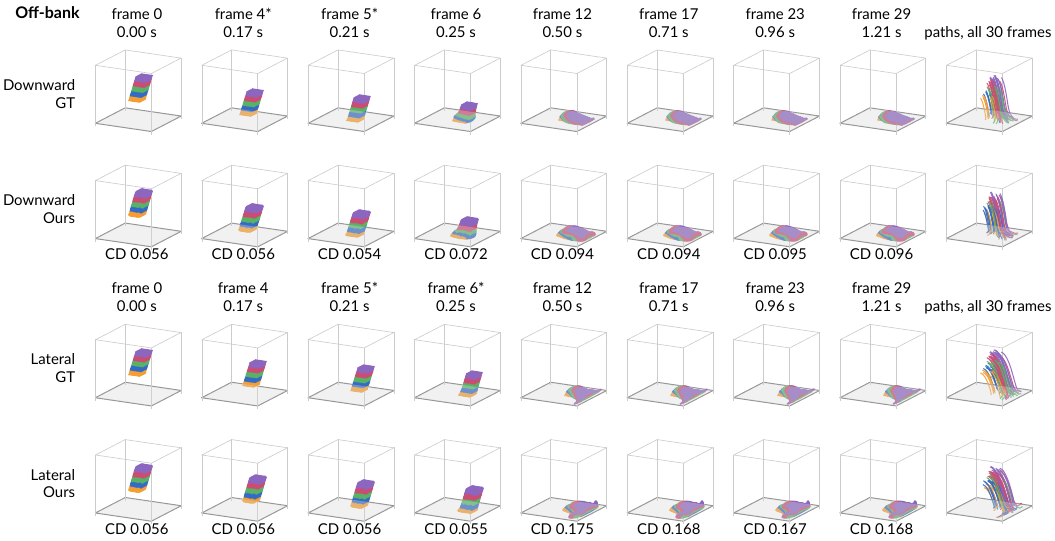}
  \caption{\textbf{New initial velocities on the plasticine blocks.} Replayed without refitting, the fitted fields reach the floor with the ground truth and settle close to it, and the off-bank lateral replay spreads further. Top: on-bank. Bottom: off-bank. In each, the rows are the ground truth and \methodname{} for the downward and the lateral change, and frames marked * bracket the first contact. The last column shows 60 particle paths over all 30 frames. Colors show the ground-truth layers, carried to our particles from the nearest ground-truth particle at frame 0, for display only.}
  \label{fig:novel_qual_plasticine}
\end{figure*}

On the plasticine block, the changed velocities stay close to the original. Averaged over frames 1--29, the Chamfer distance is 0.118 downward and 0.090 lateral on-bank, against 0.086 at the original velocity, and 0.086 and 0.135 off-bank, against 0.085. The largest final-frame value is 0.182, on-bank and downward, against 0.106 at the original velocity, and every plasticine value stays below 0.19 on every frame. Figure~\ref{fig:novel_qual_plasticine} shows the replayed particles beside the ground truth on both plasticine blocks. Under both changes the replayed block reaches the floor in the same frames as the ground truth and settles into a slab of similar footprint. The off-bank lateral replay spreads somewhat further, with a Chamfer distance of 0.168 at frame 29.

On the elastic--plastic collision, the ground-truth elastic slab rebounds high after the collision under both changes, whereas ours rebounds lower and, under the lateral change, lands tilted. The Chamfer distance peaks at 1.77 at frame 18 for the downward change and at 2.83 at frame 14 for the lateral one. It averages 0.556 and 1.057, against 0.224 at the original velocity, and at frame 29 it is 0.660 and 0.926, against 0.200. The fitted plasticine fields thus carry over to changed velocities, and on the collision the replays miss the elastic slab's rebound.

\subsection{Computation Overhead}
Table~\ref{tab:app_overhead} reports the cost of each stage. Stage~1, run once for all scenes, is the 20{,}000-update training run of our model. It takes 13\,h 22\,min on one A800, including 33\,min of data setup and the held-out evaluation and on-policy refresh every 2{,}000 updates, and not including the 38{,}000-update warm start. Measured alone, an update takes 1.84\,s and 6.6\,GB. A Stage~2 fit is the shared-code fit followed by the per-particle fit, each including the rollouts of its start and its fit, appearance fitting and the stability check, after the reconstruction. On PAC-NeRF elastic, the shared-code fit spends 19\,min on velocity warm-up and the 32-code screen and 41\,min on 88 updates of 28\,s each. The reconstruction rows are from the on-bank plasticine scene and do not depend on the constitutive model. The dog row times the 213 + 38-update fits on this capture. The dog field of Table~\ref{tab:sg_real_observable} uses one update after its 256-code screen. For comparison, MASIV trains a constitutive network per scene, and a full run of its 1{,}000-iteration schedule takes 2--4 days per scene on our hosts. MOSIV, which fits a few parameters of a given family per object, reports 5{,}021\,s and 29.8\,GB of peak memory for one 30-frame sequence of its own dataset on an RTX A6000~\citep{liu2026mosiv}. A per-particle update of ours on the El.--Pl.\ collision and the second composite body takes 19--26\,s, with at most 15.9\,GB allocated, and the learning rate never had to be halved in these four fits.

\begin{table*}[t]
\centering\footnotesize
\setlength{\tabcolsep}{0.4em}
\caption{\textbf{Computation overhead} of \methodname{}. Stage~1 is the pretraining of the constitutive model, run once. A Stage~2 fit is the shared-code and the per-particle fit of one scene, after the reconstruction.}
\label{tab:app_overhead}
\begin{adjustbox}{max width=\linewidth}
\begin{tabular}{@{}lllr@{}}
\toprule
Stage & Setting & GPU & Time \\
\midrule
Stage 1 & 20K updates, 4{,}096 materials & A800 & 13\,h 22\,min \\
\midrule
Dynamic Gaussian reconstruction & 40K iterations & A100 & 42\,min \\
Volume filling and correspondence & 10K iterations & H100 & 31\,min \\
\midrule
Stage 2 fit, PAC-NeRF (per scene) & 88 + 75 updates & A100 & 129--134\,min \\
Stage 2 fit, \benchname{} plasticine (on-bank) & 60 + 60 updates & A100 & 111\,min \\
Stage 2 fit, Spring-Gaus Real dog, shared-code and per-particle fits & 213 + 38 updates & A100 & 303\,min \\
\bottomrule
\end{tabular}
\end{adjustbox}
\end{table*}

\section{More Ablation Study}
\label{app:analysis}
\subsection{Start, Shared-Code Fit and Per-Particle Fit}
Table~\ref{tab:app_arms} lists, for every scene, the screened start and both fits from it, of which the observed shape term keeps one. Off-bank Newtonian keeps its start, which is below the shared fit, at 0.233 / 0.238 against 0.245 / 0.254. On El.--Pl.\ the start of Table~\ref{tab:app_arms} is one code for both bodies, whereas the per-particle fit starts from one code per body, at 0.645 / 0.181 on-bank and 0.530 / 0.340 off-bank. The two fits differ in learning rate and loss weights, and on El.--Pl.\ in the start, so Table~\ref{tab:app_arms} compares the recipe's fits as run. On the second composite body of \supp\ref{app:composite_v2}, a shared-code fit with the per-particle fit's loss weights, from the same start, lowers the observed shape term from 0.403 to 0.352 on-bank and from 1.260 to 1.023 off-bank, and the per-particle fit lowers it to 0.291 and 0.620. That shared-code fit keeps its learning rate of $10^{-2}$, against $3\times10^{-3}$ for the per-particle fit.

\begin{figure*}[t]
  \centering
  \includegraphics[width=300pt]{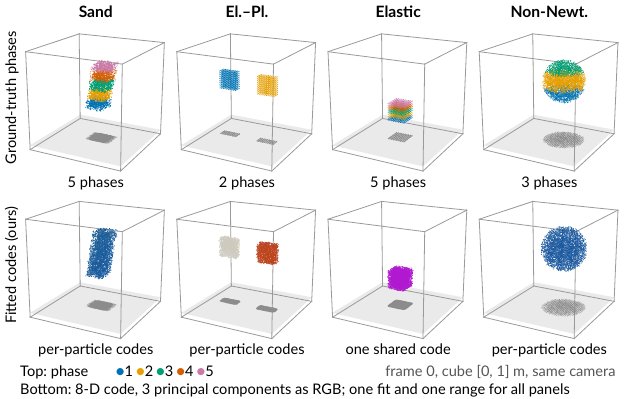}
  \caption{\textbf{Fitted code field} beside the ground-truth phases at frame~0 on four on-bank \benchname{} scenes. The two El.--Pl.\ bodies receive distinct codes without object labels, through the per-body start. Top: ground-truth phases. Bottom: first three principal components of the 8-D code as RGB, with one PCA and one color range for all panels.}
  \label{fig:app_field}
\end{figure*}

\minisection{Fitted code field.}
Fig.~\ref{fig:app_field} shows the fitted codes of the on-bank scenes beside the ground-truth phases at frame~0. The two El.--Pl.\ bodies receive distinct codes without object labels, through the per-body start, and a label-free 2-means of the codes agrees with the bodies on all particles. The elastic panel shows the kept shared-code fit, one code for all particles. The bottom-row colors share one PCA and one range and so compare across panels, and the top-row phase colors are per scene. The sand top row draws the ground-truth phases on a denser 64{,}800-particle sampling of the same layers, for display.

\subsection{Earlier and Current Pipeline}
\begin{table}[t]
\centering\footnotesize
\caption{\textbf{Earlier and current pipeline} on the 14 \benchname{} scenes. Mean CD over the seven scenes of each variant, and the number of scenes in which each pipeline has the lower CD, with one observed tie. \methodname{} (earlier): our earlier pipeline and model. Bold: better in each column.}
\label{tab:ablation_head}
\setlength{\tabcolsep}{0.4em}
\begin{adjustbox}{max width=\linewidth}
\begin{tabular}{@{}lcccccc@{}}
\toprule
 & \multicolumn{2}{c}{On-bank} & \multicolumn{2}{c}{Off-bank} & \multicolumn{2}{c}{\begin{tabular}[b]{@{}c@{}}Lower CD\\(of 14)\end{tabular}} \\
\cmidrule(lr){2-3}\cmidrule(lr){4-5}\cmidrule(lr){6-7}
Model & Obs. & Fut. & Obs. & Fut. & Obs. & Fut. \\
\midrule
\methodname{} (earlier) & 0.320 & \textbf{0.671} & 0.357 & 0.391 & 1 & 4 \\
\methodname{} & \textbf{0.152} & 1.390 & \textbf{0.185} & \textbf{0.248} & \textbf{12} & \textbf{10} \\
\bottomrule
\end{tabular}
\end{adjustbox}
\end{table}

Table~\ref{tab:ablation_head} compares the results of this paper with those of our earlier pipeline, which used the earlier model of \supp\ref{app:pretraining}, on the 14 \benchname{} scenes. The current pipeline has the lower mean observed CD on- and off-bank, 0.152 and 0.185 against 0.320 and 0.357, and the lower off-bank mean future CD, 0.248 against 0.391. The on-bank mean future CD is set by the elastic cube of \supp\ref{app:more_quant}. The earlier model is trained on the bank, so on-bank it is fitted to its own training materials.

The two pipelines differ in more than the constitutive model. The models differ in architecture, width and depth, in the training corpus, the 200 bank instances against 4{,}096 sampled materials, in the objective, one-step responses against 64-step windows, and in the volume rule. The fits differ in the weights, per-particle codes with $(10,1,0)$ against the two fits of Eq.~\ref{eq:system_id_objective}, in the selection rule, the lowest observed objective against the lowest observed shape error with the stability gate, and in the screening set, 32 evenly spaced bank rows against medoids of the trained codes. The current pipeline also refills four reconstructions at 6.25\,mm, those of elastic, plasticine, sand and El.--Pl., re-renders the off-bank sand images from the original render job, and runs 60 instead of 40 updates on El.--Water. The table compares the two pipelines as wholes.

\subsection{Sensitivity Analysis}
\label{app:sensitivity}
MOSIV measures robustness to reconstruction error by adding noise to the reconstructed Gaussians. In our pipeline, the geometry passed to the simulator is set by volume filling, described in \supp\ref{app:method_details}, where the occupancy threshold $\tau_{\text{occ}}$ decides how far the particle volume extends beyond the observed surface. Table~\ref{tab:app_fill} varies $\tau_{\text{occ}}$ on the on-bank reconstructions of \benchname{}. For each value it reports the filled volume relative to the declared material volume, and the frame-0 Chamfer distance between the filled particles and the ground-truth particles. Only the volume ratio selects $\tau_{\text{occ}}$. The Chamfer distance is a check and uses ground truth that is unavailable at inference. A low threshold adds a boundary layer on every face: at 0.05 the volume grows by up to $2.6\times$, and the Chamfer distance is 1.5--3.3 times its value at 0.5. At $\tau_{\text{occ}}=0.5$ the six scenes other than the pool fill $0.98$--$1.25\times$ their volume, and their Chamfer distance is at most $0.006\times10^3\,\mathrm{mm}^2$ above the lowest value over the five thresholds. At 0.7, all of them except the non-Newtonian sphere are under-filled, at $0.71$--$0.84\times$. The fill of the water pool reaches the container walls, and its volume changes much less with the threshold. Its ratio is 1.05, 1.02, 1.00, 0.98 and 0.94 at 0.05, 0.10, 0.15, 0.20 and 0.30, so the pool uses 0.15, with $V/V_0=1.00$ and a CD of 0.253, and every other scene uses $\tau_{\text{occ}}=0.5$.

\minisection{Fill spacing.}
For the four solid scenes, elastic, plasticine, sand and El.--Pl., the observed frames are filled at a lattice spacing of 6.25\,mm instead of 20\,mm, with the same 40K-iteration Gaussians, threshold and lattice rule. The fluid scenes and El.--Water keep the 20\,mm fill. The last column of Table~\ref{tab:app_fill} gives the refilled frame-0 CD, and its other columns use the 20\,mm lattice. The table re-runs the fill from the reconstructed Gaussians, so its Newtonian value at 0.5 is 0.148, against 0.147 for the stored reconstruction in Table~\ref{tab:app_frame0}.

\begin{table*}[t]
\centering\footnotesize
\setlength{\tabcolsep}{0.4em}
\caption{\textbf{Sensitivity of the filled geometry to the occupancy threshold} $\tau_{\text{occ}}$ on the on-bank scenes. $V/V_0$: filled volume over declared material volume. CD: frame-0 CD to the ground-truth particles, a check not used for selection. Last column: frame-0 CD after refilling the four solid scenes at 6.25\,mm. --: not refilled.}
\label{tab:app_fill}
\begin{adjustbox}{max width=\linewidth}
\begin{tabular}{@{}lrrrrrrrrrrr@{}}
\toprule
 & \multicolumn{2}{c}{0.05} & \multicolumn{2}{c}{0.3} & \multicolumn{2}{c}{0.5} & \multicolumn{2}{c}{0.7} & \multicolumn{2}{c}{0.9} & 0.5, 6.25\,mm \\
\cmidrule(lr){2-3}\cmidrule(lr){4-5}\cmidrule(lr){6-7}\cmidrule(lr){8-9}\cmidrule(lr){10-11}
Scene & $V/V_0$ & CD & $V/V_0$ & CD & $V/V_0$ & CD & $V/V_0$ & CD & $V/V_0$ & CD & CD \\
\midrule
Elastic cube & 2.16 & 0.344 & 1.73 & 0.256 & 1.22 & 0.159 & 0.76 & 0.159 & 0.70 & 0.174 & 0.058 \\
Plasticine block & 1.98 & 0.269 & 1.58 & 0.162 & 1.20 & 0.082 & 0.84 & 0.078 & 0.72 & 0.100 & 0.056 \\
Sand column & 1.92 & 0.348 & 1.61 & 0.269 & 1.19 & 0.181 & 0.80 & 0.178 & 0.74 & 0.190 & 0.055 \\
Newtonian block & 1.37 & 0.226 & 1.15 & 0.172 & 0.98 & 0.148 & 0.78 & 0.185 & 0.68 & 0.239 & -- \\
Non-Newtonian sphere & 1.64 & 0.323 & 1.33 & 0.216 & 1.18 & 0.183 & 1.01 & 0.177 & 0.85 & 0.183 & -- \\
Elastic--plastic collision & 2.60 & 0.321 & 1.82 & 0.189 & 1.25 & 0.103 & 0.71 & 0.105 & 0.58 & 0.139 & 0.058 \\
Elastic cube into water & 1.05 & 0.233 & 0.94 & 0.277 & 0.86 & 0.316 & 0.75 & 0.401 & 0.68 & 0.530 & -- \\
\bottomrule
\end{tabular}
\end{adjustbox}
\end{table*}

\section{More Qualitative Results}
\label{app:viz}
\begin{figure*}[t]
  \centering
  \includegraphics[width=\linewidth]{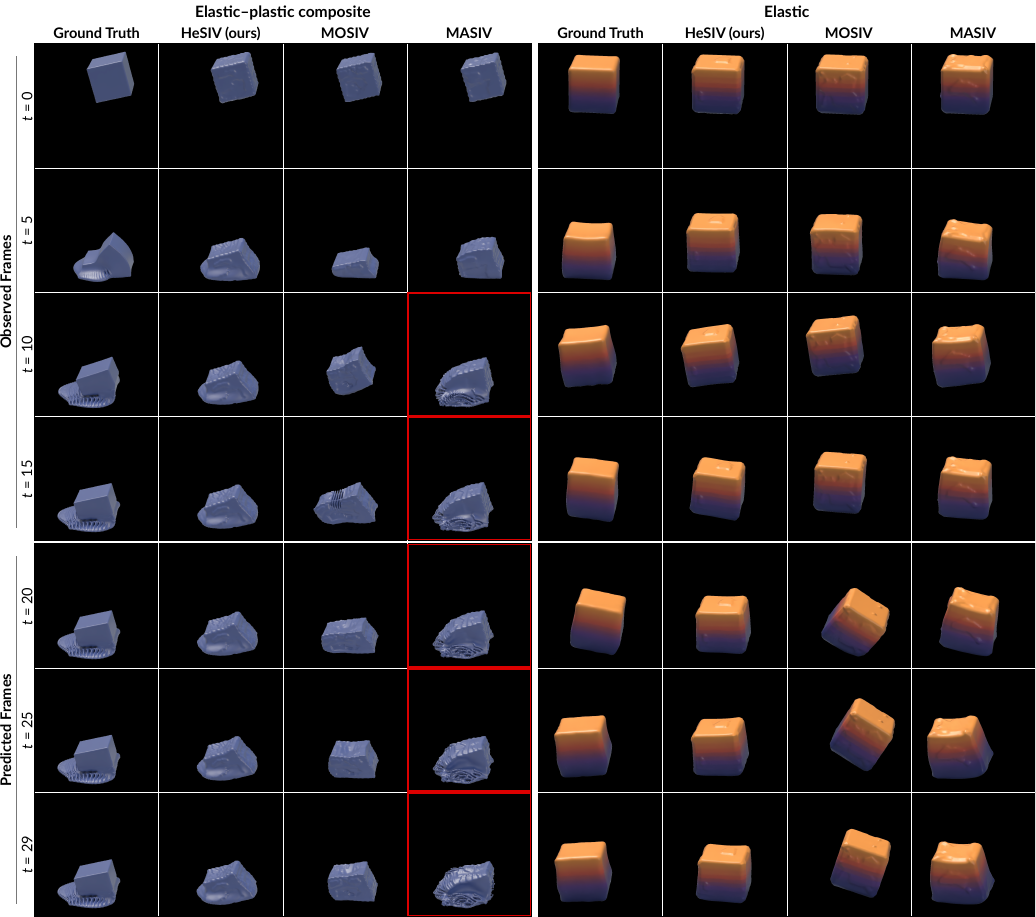}
  \caption{\textbf{Off-bank composite body of \supp\ref{app:composite_v2} and \benchname{} elastic cube}, seen from dataset camera~0. \methodname{} keeps the elastic block of the composite nearly as tall as the ground truth and follows the cube through its first contact. Every column is rendered by the dataset's renderer from its own simulated particles. Frames $t\ge 20$ are predicted. Red boxes: MASIV's rollout fails our stability check from frame 9 on the composite. On the elastic cube it fails at frame 37, past the frames shown. Composite tiles are brightened for print by the same display gamma of 0.6 in all columns.}
  \label{fig:app_viz_offbank}
\end{figure*}

Following MASIV and MOSIV, we compare observed and predicted frames with the ground truth on \benchname{}. Figure~\ref{fig:app_viz_offbank} shows two more off-bank scenes from dataset camera~0 in the layout of Fig.~\ref{fig:qual_strip}: the ground truth, then each method, every column rendered by the dataset's renderer from its own simulated particles, with color carried from the nearest ground-truth particle at frame 0. Frames 20--29 are predicted by continuing the rollout from the initial state without any reset. All tiles of a scene share one crop. A red box marks a baseline's frames from the first frame that fails our stability check of \supp\ref{app:stability}. \methodname{} is the field kept in Tables~\ref{tab:hesiv_bench_observable}, \ref{tab:hesiv_bench_future} and~\ref{tab:app_composite_v2}. The supplementary video shows \benchname{} rollouts of \methodname{}, MASIV and MOSIV in motion beside the ground truth, including rollouts past the observed frames and replays from new initial velocities.

\minisection{Off-bank composite body.}
The left half of Fig.~\ref{fig:app_viz_offbank} shows the off-bank composite of \supp\ref{app:composite_v2}. The plastic half of the ground-truth body flattens into a ridged skirt under the upright elastic block. Our per-particle field keeps the elastic block nearly as tall as the ground truth, with its top at 0.170\,m at frame 29 against 0.175\,m, and 0.139\,m for the screened start. It spreads the plastic half much less, to 0.198\,m along $x$ at frame 29 against 0.315\,m, and 0.182\,m for the screened start. MOSIV's single elastoplastic material keeps the body compact. MASIV's rollout fails our stability check from frame 9, because the stored deformation gradients of its plastic particles have a determinant below 0.1. The failure is in the stored state, so the frames in the red boxes still render intact, and with this state MASIV's images match the ground truth more closely than ours, and its CD is the lowest, as Table~\ref{tab:app_composite_v2} lists.

\minisection{Off-bank elastic cube.}
The right half of Fig.~\ref{fig:app_viz_offbank} shows the off-bank elastic cube. MASIV and \methodname{} both follow the drop, the squash at contact at frames 4--5 and the tilt at frame 10. In the predicted frames, the ground-truth cube bounces again and tilts at frame 20. MASIV reproduces this, whereas our cube lands early and stays flat. On this trajectory MASIV's state stays in the physical range through the data frames and leaves it at frame 37, so within the data MASIV predicts this scene better than ours, with a future CD of 0.087 against 0.458. MOSIV, given its elastic family, follows the cube through its first contact, then rebounds higher and tumbles from frame 20, with a future CD of 4.018. Observed / future CD is 0.070 / 0.087 for MASIV, 0.261 / 4.018 for MOSIV and 0.084 / 0.458 for \methodname{}, and PSNR is 37.66 / 33.71, 32.48 / 23.79 and 34.58 / 28.33\,dB. MOSIV and ours pass the check to frame 149.

\minisection{Off-bank non-Newtonian sphere.}
Fig.~\ref{fig:qual_strip} compares the off-bank non-Newtonian sphere on dataset camera~0. MOSIV is given its elastoplastic family for this sphere, and \methodname{} no family. Both spread the ball into the ground truth's dome at the contact frame and keep its extent through frame 29, and MOSIV is closer on both splits. MASIV's training stopped on a non-finite gradient at iteration 84. Its sphere does not spread: it is a lump at frame 10 and shrinks to a small crumpled body by frame 29, and its rollout fails our stability check from frame 13, marked by the red boxes. Observed / future CD is 2.763 / 11.78 for MASIV, 0.076 / 0.091 for MOSIV and 0.150 / 0.122 for \methodname{}, and PSNR is 22.87 / 18.48, 33.64 / 32.66 and 31.21 / 30.81\,dB. MOSIV and ours pass our stability check to frame 149.

\minisection{Off-bank El.--Pl.\ collision.}
On the collision of Fig.~\ref{fig:qual_strip}, MOSIV is given the two slabs' instance masks and families, the elastic family for the elastic slab and the elastoplastic family for the plasticine slab, and \methodname{} neither. Both bring the slabs together at frame 5: the plasticine slab squashes and the elastic slab tips onto it, close to the ground truth through frame 29, and MOSIV's plasticine slab shows ridges in the predicted frames. MOSIV has the lower CD. Its rollout first fails our stability check at the collision, frame 8, between the frames shown, so no frame shown is boxed. MASIV's slabs land apart, do not meet as slabs and shrink to one small lump by frame 20, and its rollout fails the check from frame 13. Observed / future CD is 4.908 / 5.108 for MASIV, 0.122 / 0.123 for MOSIV and 0.280 / 0.178 for \methodname{}, and PSNR is 26.59 / 23.26, 33.32 / 29.96 and 33.61 / 31.74\,dB. Ours passes the check to frame 149.

\begin{figure*}[tp]
  \centering
\includegraphics[width=254.975pt]{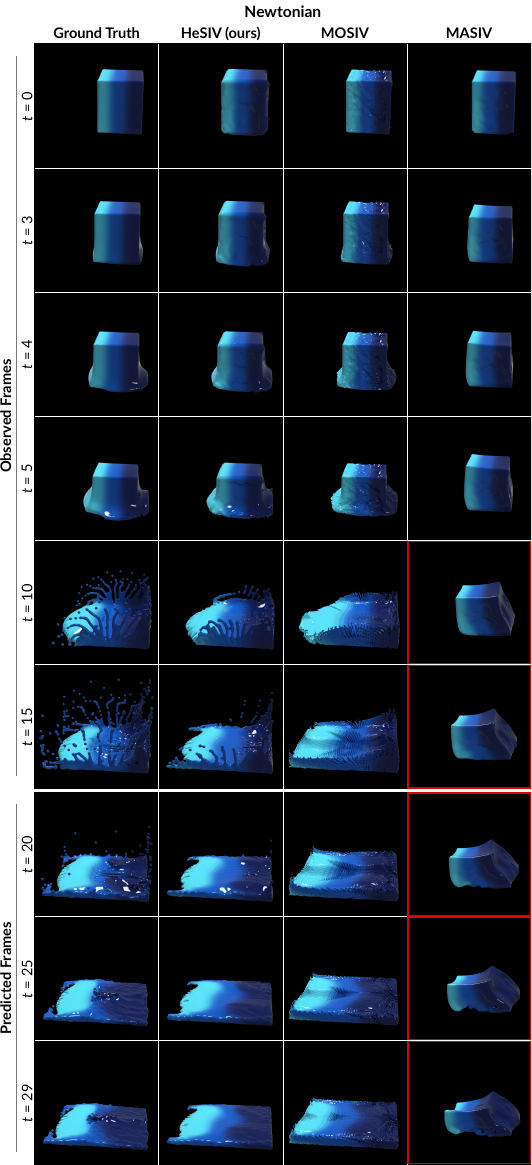}
  \caption{\textbf{On-bank Newtonian column on \benchname{}}, seen from dataset camera~0. \methodname{} reproduces the splash and the pooled sheet of the column. MOSIV, given the fluid family, pools into a sheet without the ground truth's droplets, and MASIV's rollout stays a block that tilts. Every column is rendered by the dataset's renderer from its own simulated particles. Frames $t\ge 20$ are predicted. Red boxes: MASIV's rollout has failed our stability check of \supp\ref{app:stability} by that frame.}
  \label{fig:app_viz_strips_a}
\end{figure*}

\begin{figure*}[tp]
  \centering
  \includegraphics[width=\linewidth]{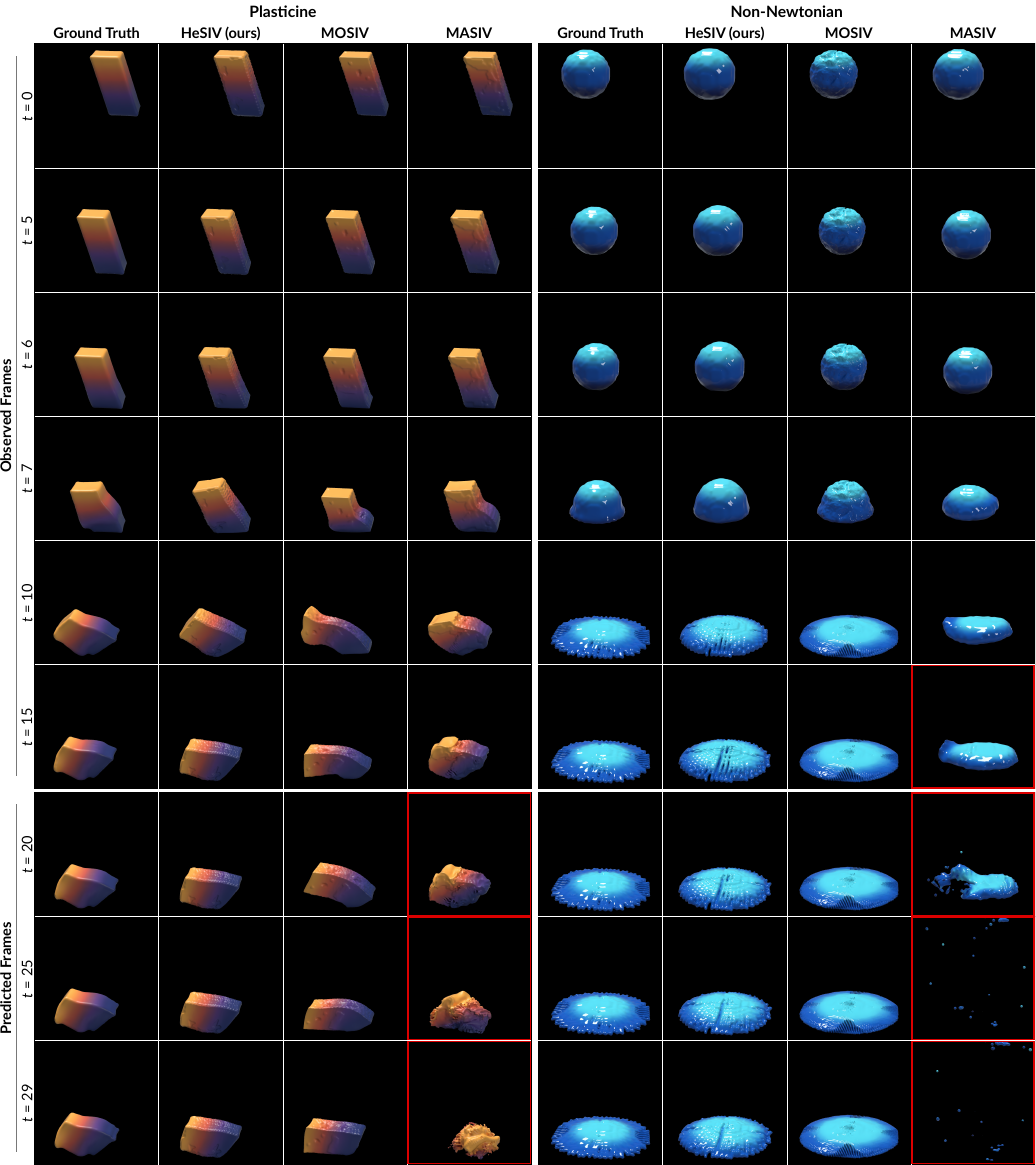}
  \caption{\textbf{On-bank plasticine block and non-Newtonian sphere on \benchname{}}, seen from dataset camera~0. \methodname{} folds the block and spreads the sphere as the ground truth does. MOSIV, given the elastoplastic family, does so as well. MASIV's block crumples into a lump and its sphere breaks up into scattered particles. Layout, rendering and red boxes as in Fig.~\ref{fig:app_viz_strips_a}.}
  \label{fig:app_viz_strips_b}
\end{figure*}

\begin{figure*}[tp]
  \centering
  \includegraphics[width=\linewidth]{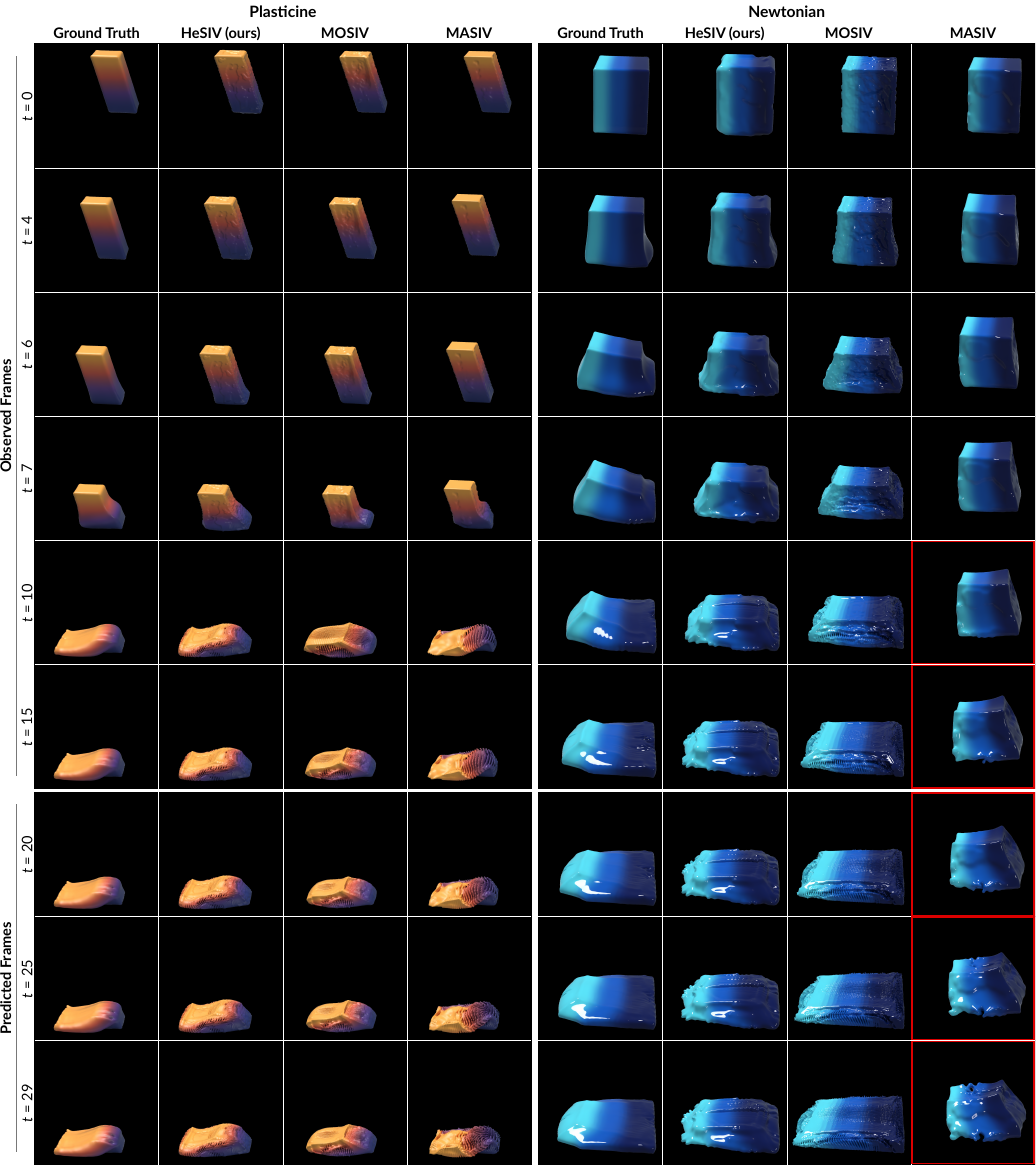}
  \caption{\textbf{Off-bank plasticine block and Newtonian column on \benchname{}}, seen from dataset camera~0. All three methods flatten the block into a slab, and MASIV's passes our stability check. On the column, MOSIV, given the fluid family, matches the ground-truth sheet most closely, our screened start spreads to a similar footprint, and MASIV stays a block that sags. Layout, rendering and red boxes as in Fig.~\ref{fig:app_viz_strips_a}.}
  \label{fig:app_viz_strips_c}
\end{figure*}

\minisection{More on-bank and off-bank scenes.}
Figures~\ref{fig:app_viz_strips_a}, \ref{fig:app_viz_strips_b} and~\ref{fig:app_viz_strips_c} show five more trajectories, with the columns ground truth, \methodname{}, MOSIV and MASIV, every column rendered by the dataset's renderer from that method's simulated particles: the on-bank Newtonian column, plasticine block and non-Newtonian sphere, and the off-bank plasticine block and Newtonian column. On the on-bank Newtonian column, plasticine block and non-Newtonian sphere, our fields follow the ground truth through the predicted frames: the column splashes and pools, the block folds onto the floor, and the sphere spreads into the ground-truth disc. MOSIV, given the fluid family for the column and the elastoplastic family for the block and the sphere, also follows them: its column pools into a sheet without the ground truth's droplets, its block ends a little flatter, and its sphere spreads flat, with a lower CD than ours. MASIV keeps the Newtonian column a block that tilts, its plasticine block follows the ground truth through frame~15 and crumples into a lump by frame~29, and its sphere breaks up at frame~20 into scattered particles. These MASIV rollouts fail our stability check within the observed frames, at frames 8, 18 and~12.

On the off-bank plasticine block, all three reach a slab like the ground truth. MASIV, which trains its constitutive networks on this scene and passes our stability check on it, has the lower future CD, 0.085 against our 0.094, and ours has the lower observed CD, 0.079 against 0.086. On the off-bank Newtonian column, MOSIV, given the fluid family, has the lowest CD, 0.153 / 0.180 against our 0.233 / 0.238, and our kept field is the screened start, which spreads to the ground-truth footprint with a ridged top. MASIV's column stays a block that sags and fails the check from frame~9.

\section*{Reproducibility}

The method is described in Sec.~\ref{sec:method}. The constitutive families are defined in \supp\ref{app:laws}, and the reference material bank and constitutive pretraining in \supp\ref{app:bank} and~\ref{app:pretraining}. The continuum reconstruction, material-field initialization and rollout evaluation are detailed in \supp\ref{app:method_details} and~\ref{app:initialization}, and all training and fitting schedules in \supp\ref{app:training_schedule}. The generation of \benchname{}, including material phases, simulation, rendering, initial states and the observed and future split, is specified in Sec.~\ref{sec:dataset} and \supp\ref{app:per_material}. The public benchmarks, metrics and evaluation protocols are given in Sec.~\ref{sec:exp_settings} and \supp\ref{app:sg_real}.

\end{document}